\documentclass[10pt,twocolumn,letterpaper]{article}

\usepackage[pagenumbers]{cvpr}

\newcommand{\projectname}{DancingThings\xspace}
\newcommand{\method}{SPD\xspace}
\newcommand{\datasetsize}{7128\xspace}
\usepackage{pifont}
\newcommand{\cmark}{\ding{51}}
\newcommand{\xmark}{\ding{55}}
\usepackage{float}
\usepackage{amsthm}
\usepackage{wrapfig}

\newtheorem{theorem}{Theorem}
\newtheorem*{theorem*}{Theorem}

\newtheorem*{corollary*}{Corollary}

\newtheorem*{lemma*}{Lemma}
\newcommand{\norm}[1]{\left\lVert#1\right\rVert}

\newtheorem*{thm1restated}{Theorem ~\ref{theorem1}}
\newtheorem*{thm2restated}{Theorem ~\ref{theorem2} }

\definecolor{cvprblue}{rgb}{0.21,0.49,0.74}
\usepackage[pagebackref,breaklinks,colorlinks,allcolors=cvprblue]{hyperref}

\title{DancingThings: Procedural Data Generation for
Optical Flow with Spline-Based Deformation}

\author{Stamatis Alexandropoulos, Karhan Kayan,  Jia Deng\\
Princeton University\\
{\tt\small \{sa6924, karhan, jiadeng\}@princeton.edu}}

\begin{document}

\maketitle
\begin{abstract}
 Existing optical flow methods do not perform well on non-rigid movement. We remedy this problem by introducing a procedural data generator focusing on non-rigid motion that can generate unlimited data for optical flow. Our generator takes a scene mesh as input and outputs an animated version of the scene where objects are deformed with a novel spline-based deformation method called \method. \method works by creating free-form deformation fields around the assets and animating them with 4D NURBS, where there is an extra time curve that controls how the control points move. We prove two theoretical results showing that our deformation method is expressive and general, making methods trained on our data robust to a wide range of real-world motion. We use our procedural generator to generate and render a sample-efficient optical flow dataset called \projectname. To our knowledge, \projectname is the first optical flow dataset that focuses on general non-rigid motion in contrast to previous works, which include only specific types of deformations such as human motion, cloth simulation, and soft-body dynamics. We show that optical flow methods trained on \projectname achieve significantly higher accuracy on non-rigid motion compared to methods trained on standard datasets. In particular, \projectname achieves higher accuracy on non-rigid benchmarks than FlyingThings3D, FlyingChairs and TartanAir combined while using approximately \textbf{50$\times$ fewer image pairs}. Furthermore, \projectname surprisingly improves performance on rigid-motion benchmarks as well, even outperforming rigid training datasets. Please visit 
 \href{ https://dancingthings.cs.princeton.edu/ }{dancingthings.cs.princeton.edu} for data and code. 
\end{abstract}

\section{Introduction}
\label{sec:intro}
Optical flow estimation is a fundamental 3D vision task where the input is a pair of successive frames and the output is a per-pixel 2D vector field that shows where each pixel at time t goes to at t+1. It is widely used in tasks like visual odometry/SLAM~\citep{dpvo, teed2021droid, princeton365, wimbauer2025anycam}, scene flow estimation ~\citep{teed2021raft3d}, stereo depth estimation ~\citep{raftstereo}, frame interpolation ~\citep{huang2022rife}, video inpainting ~\citep{zhang2022flow}, and video depth estimation ~\citep{NVDS, mamo}.

Despite the demand, it is difficult to collect real-world data for optical flow since it is cumbersome to annotate dense correspondences and since we lack the hardware that would provide high-quality ground-truth. Luckily, previous research suggests that optical flow generalizes well from synthetic data to real data ~\citep{raftstereo, searaft, FlyingThings3D, teed_raft_2020}. 

However, current methods do not work well on non-rigid objects ~\citep{Kiefhaber:2025:recover} even though this is a common case in everyday life. For instance, humans, soft materials such as cloth and plastic, hair-like objects (hair, foliage), and fluids all move in a non-rigid manner and are better modeled by deformations. 

\begin{table*}[t]
\centering
\caption{A comparison of \projectname to existing optical flow datasets. \projectname is the only dataset that contains a large amount and diversity of non-rigid motion. Despite being significantly smaller than popular optical flow datasets like FlyingChairs, FlyingThings, and TartanAir, it outperforms these datasets. \projectname also includes rigid motion in contrast to existing work. Some figures are taken from the Spring ~\citep{Mehl2023_Spring} paper.}
\resizebox{\textwidth}{!}{
    \begin{tabular}{ccccccc}
    \toprule
    Dataset & \# Image Pairs & Photorealism & Source & Rigid Motion & Non-Rigid Motion & Occlusion Masks \\ 
    \midrule
      MPI Sintel~\citep{Butler:ECCV:2012} & 1593 & high & synthetic & med &  med & \cmark \\
      Spring~\citep{Mehl2023_Spring} & 5953 & high & synthetic & med &  med & \cmark \\
      FlyingThings3D~\citep{FlyingThings3D} & 24084 & low & synthetic & med & none & \xmark \\
     FlyingChairs~\citep{flyingchairs} & 22872 & low & synthetic  & med &  none & \xmark \\
     TartanAir\cite{9341801} & 306268 & high & synthetic & low & low & \cmark \\
     KITTI 2012~\citep{kitti_2012} & 389 & N/A & real & none & none & \xmark \\
     KITTI 2015~\citep{kitti_2015} & 400 & N/A & real & low & low & \xmark\\
     VIPER~\citep{viper} & 186285 & high & synthetic & med & low & \xmark \\
     Middlebury-OF~\citep{middlebury} & 16 & high & syn/real & low & low & \xmark \\
     VKITTI~\citep{vkitti} & 21210 & low & synthetic & low & none & \xmark\\
     VKITTI 2~\citep{cabon2020virtualkitti2} & 21210 & med & synthetic & low & low & \xmark\\
     HD1K~\citep{hd1k} & 1074 & N/A & real & none & none & \xmark\\
     Human OF~\citep{humanOF} & 238900 & med & synthetic & low & low  & \xmark\\
     DeepDeform~\citep{bozic2020deepdeform} &5533&N/A&real&med&high&\cmark\\
     DeformingThings4D\cite{li20214dcomplete}  & 122365 &med&synthetic&low&high&\xmark\\
     AutoFlow~\citep{sun2021autoflow} & 40000 & low & synthetic & high & med & \xmark\\
     
    \textbf{\projectname} & \textbf{\datasetsize} & \textbf{high} & synthetic & \textbf{high} & \textbf{high} & \cmark \\
    \bottomrule
    \end{tabular}
}
\label{tab:related_work}
\end{table*}

We hypothesize that the reason why these methods fail on such common cases is the lack of data that contains general non-rigid motion. For instance, the most commonly used optical flow datasets FlyingChairs ~\citep{flyingchairs} and FlyingThings3D ~\citep{FlyingThings3D} do not contain any non-rigid motion. Sintel ~\citep{Butler:ECCV:2012} and Spring ~\citep{Mehl2023_Spring} contain some non-rigid motion, but they are limited in terms of the amount and the diversity of the motion, which is limited to animated characters, movement of hair, and articulations.    

To overcome this problem, we introduce a procedural data generator for optical flow that can generate general non-rigid motion. Our generator starts with a pre-existing scene, such as one 
from Infinigen Indoors ~\citep{infinigen2023infinite, infinigen2024indoors} (an indoor scene generator), animates the objects with an RRT*-based path planning algorithm ~\citep{karaman_sampling-based_2011, procfunc}, and deforms them randomly and procedurally with a novel algorithm that we call \emph{Spline-based Procedural Deformation (\method)}. The generator then renders a video from each scene and provides the successive frames with ground-truth optical flow as training data. It also provides occlusion masks that show which pixels have valid flow. 

\method first takes an object mesh as input and creates a free-form deformation (FFD) lattice ~\citep{ffd} around it. These constitute the control points for the \emph{space-time deformation field} instantiated by a 4D Non-Uniform Rational B-Splines (NURBS) that control the FFD lattice. At a given time slice, the deformation field corresponds to a volume specified by three spatial parameters. This volume is morphed across time by making each control point follow a NURBS trajectory over time. The input mesh is deformed by mapping each vertex to the NURBS parameters, and tracking them across time. In other words, we generate a procedural 4D NURBS model and track each vertex of the original mesh along its time dimension to generate procedural deformations.

Our deformations are expressive and can be thought of as a generalization of physically-plausible deformations. We provide some theoretical results showing why this is the case. Specifically, we prove in \cref{theorem1} that any continuous physically-plausible deformation, like soft-body dynamics, can be approximated arbitrarily well by \method deformations. We prove another result in \cref{theorem2} showing that \method can also approximate deformations that are continuous almost everywhere in the measure-theoretic sense, which includes cases like cutting food with a knife or tearing along a plane. 

Our approach of creating synthetic training data is novel, especially the use of procedural non-rigid deformation. Previous work either did not involve procedural generation, or involved only randomized rigid motion. Because our approach is procedural, it can be applied to animate arbitrary 3D scenes, including existing ones, to create unlimited additional optical flow training data. 

\begin{figure*}[t]
  \centering

  \begin{minipage}[b]{0.499\textwidth}
    \centering
    \includegraphics[width=\linewidth]{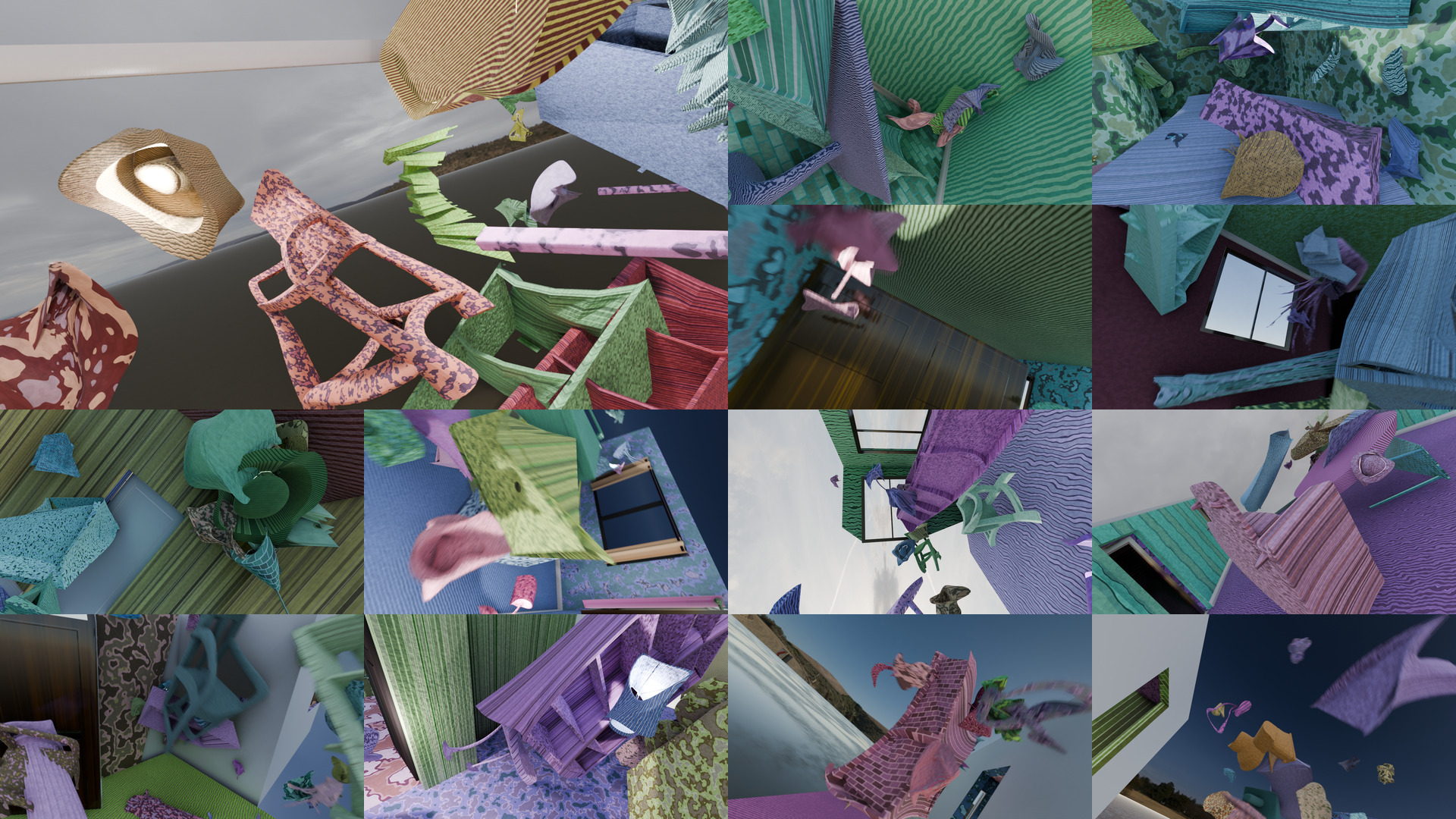}
  \end{minipage}\hfill
  \begin{minipage}[b]{0.499\textwidth}
    \centering
    \includegraphics[width=\linewidth]{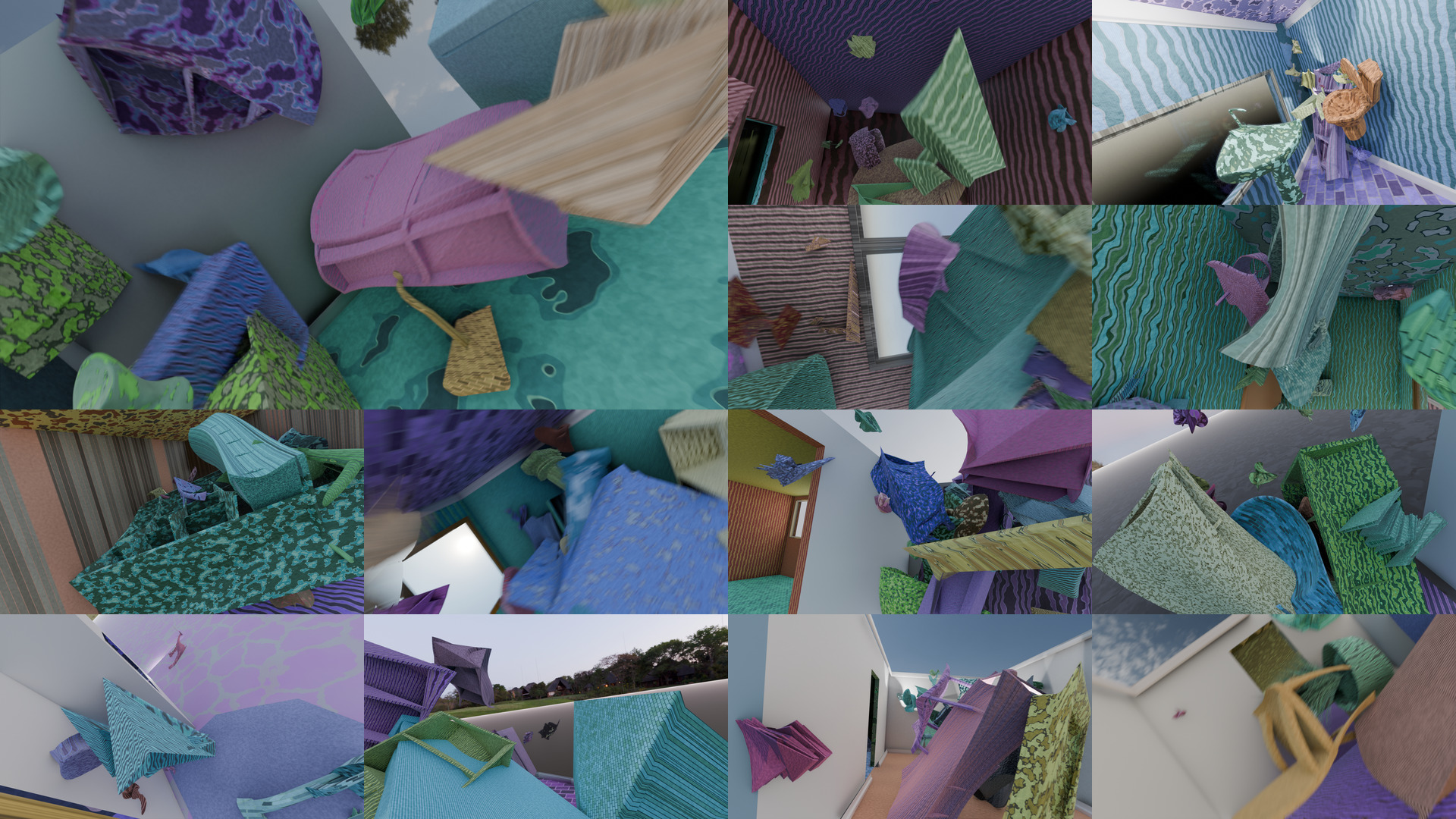}
  \end{minipage}

  \caption{Randomly chosen images from \projectname. The objects undergo both rigid motion and non-rigid motion induced by our \method method. Objects are chosen with some probability to be deformed. Note that the background walls, floor, and ceiling are also deformed.}
  \label{fig:random_sample_images}
\end{figure*}

We use our procedural data generator to make \projectname, a sample-efficient optical flow dataset that focuses on non-rigid motion. To our knowledge, \projectname is the first optical flow dataset that includes general non-rigid motion and is not restricted to specific types of motion like soft-body dynamics, cloth simulation, etc. Fig. \ref{fig:random_sample_images} shows a random sample of images from our dataset. 

We show that \projectname is much more sample-efficient than standard optical flow training sets like FlyingChairs~\citep{flyingchairs} , FlyingThings ~\citep{FlyingThings3D}, and TartanAir ~\citep{9341801}; or deformation-based training sets like Autoflow ~\citep{sun2021autoflow} and DeformingThings4D ~\citep{li20214dcomplete}. \projectname outperforms existing training sets while being significantly smaller (see \cref{tab:related_work}). Furthermore, \projectname does not hurt performance on rigid benchmarks either. On the contrary, it performs better than even rigid-motion training datasets when evaluated on KITTI ~\citep{kitti_2015} and Spring Rigid ~\citep{Mehl2023_Spring}. 

Our contributions are as follows:
\begin{itemize}
    \item A novel method called \method that generates procedural deformations from arbitrary meshes.  
    \item Theoretical results showing that \method deformations are general and expressive. 
    \item A procedural data generator for optical flow based on \method deformations.    
    \item A sample-efficient dataset called \projectname, being the first dataset to focus on general non-rigid motion. 
\end{itemize}

\section{Related Work}
\label{sec:related_work}

\noindent \textbf{Optical Flow Methods.} Classical optical flow estimation methods ~\citep{zach_duality_2007, tvl1, horn_determining_1981, lucaskanade} were based on optimization and the brightness constancy assumption. Nowadays, optical flow methods use neural networks ~\citep{searaft, teed_raft_2020, wang2025waft, 10376633, flyingchairs, jahedi_ms-raft_2024, jahedi2024ccmr, ilg_flownet_2016, hui18liteflownet, Leroy2023WinWinTH, 10.5555/3666122.3667835, Luo2023GAFlowIG, shi2023flowformer++, craft, Sun2018PWC-Net, xu2022gmflow} and train on synthetic datasets. As demonstrated in previous work ~\citep{Kiefhaber:2025:recover, 10684001} and in experiments, current methods do not work well in non-rigid settings. The main reason for this drop in performance is the lack of training datasets that contain non-rigid motion and the lack of diversity in the datasets that do contain it. \projectname remedies this issue by providing a sample-efficient dataset that contains objects deformed with \method.   

\noindent \textbf{Optical Flow Datasets.} Real-world datasets such as KITTI 2012 ~\citep{kitti_2012}, KITTI 2015 ~\citep{kitti_2015}, HD1K ~\citep{hd1k}, and Middlebury ~\citep{middlebury} are small and generally used as benchmarks. Furthermore, they include negligible non-rigid motion. FlyingChairs ~\citep{flyingchairs} and FlyingThings3D ~\citep{FlyingThings3D} are the most commonly used datasets that are used to train optical flow networks. However, the objects in these datasets only undergo only rigid motion where they fly around in the scene. Sintel ~\citep{Butler:ECCV:2012} and Spring ~\citep{Mehl2023_Spring} contain some non-rigid motion such as the movement of animated characters, simulations of plant growth, and hair simulations. However, the types of non-rigid motion are limited in these datasets. In contrast, \projectname covers a wide range of non-rigid motion by using a spline-based deformation process. It includes scenes where every object is deformed including the background walls, floor, and the ceiling as shown in Fig. \ref{fig:random_sample_images}. 

A related line of work are ones that propose non-rigid data for optical flow. AutoFlow ~\citep{sun2021autoflow} generates synthetic data by layering 2D images and warping them in 2D. Thus, it does not have an underlying 3D scene and cannot handle parallax as well as cases where the appearance of a point is view-dependent such as non-Lambertian objects. DeepDeform ~\citep{bozic2020deepdeform} relies on human annotations and cannot produce unlimited data. DeformingThings4D ~\citep{li20214dcomplete} only includes animal and humanoid animations and does not have general deformations like DancingThings. It is also bottlenecked by data collection and thus not an unlimited data generator. In contrast, Infinigen Indoors ~\citep{infinigen2024indoors} is an unlimited data generator for 3D vision. However, it only provides static scenes and does not animate objects rigidly or non-rigidly, whereas DancingThings animates scenes and produces a dataset.

\begin{figure*}[t]
  \centering
  \setlength{\tabcolsep}{1pt}     
  \renewcommand{\arraystretch}{0} 
  \begin{tabular}{cccc}
    \includegraphics[width=0.49\textwidth]{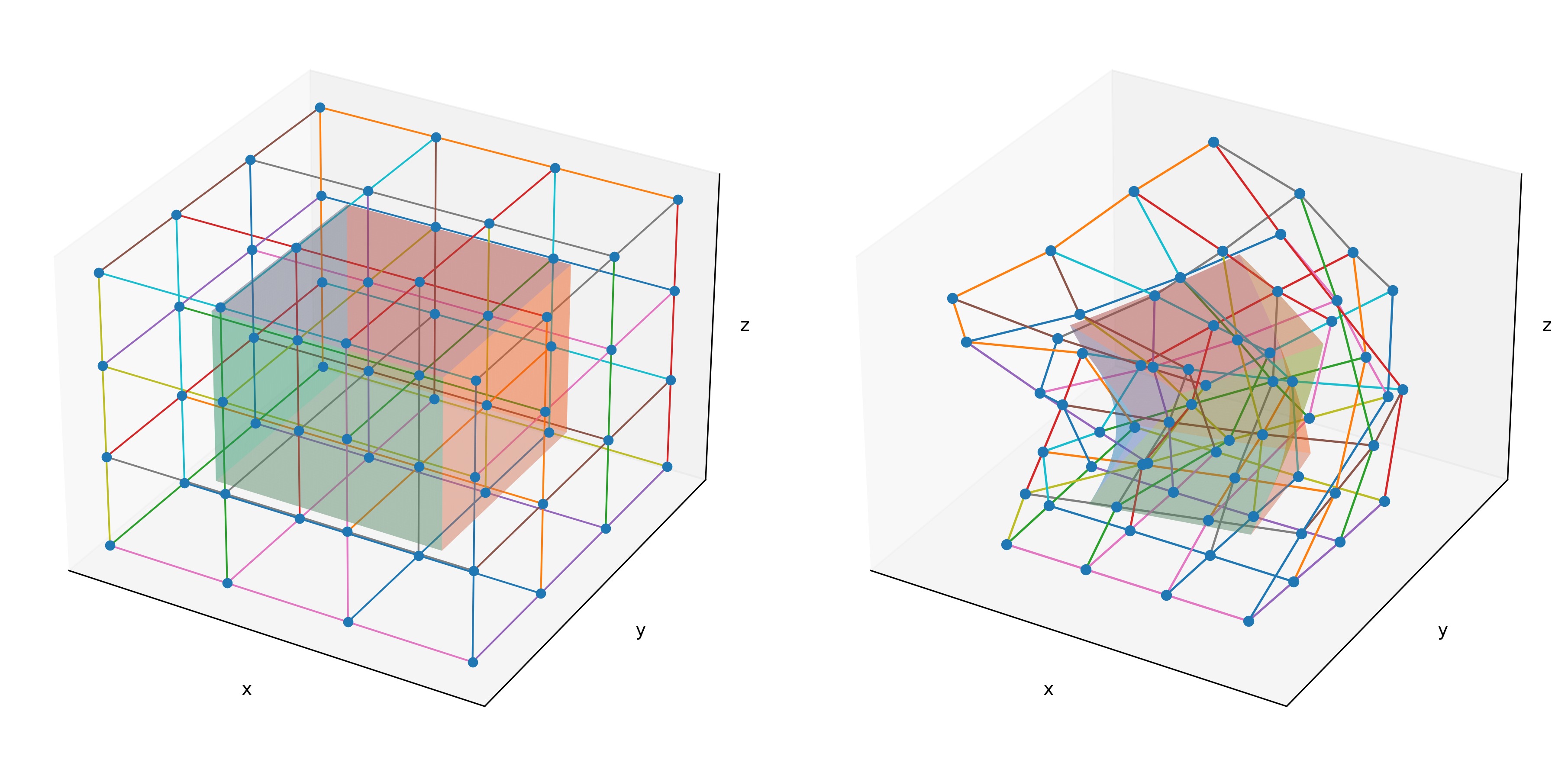} &
    \includegraphics[width=0.49\textwidth]{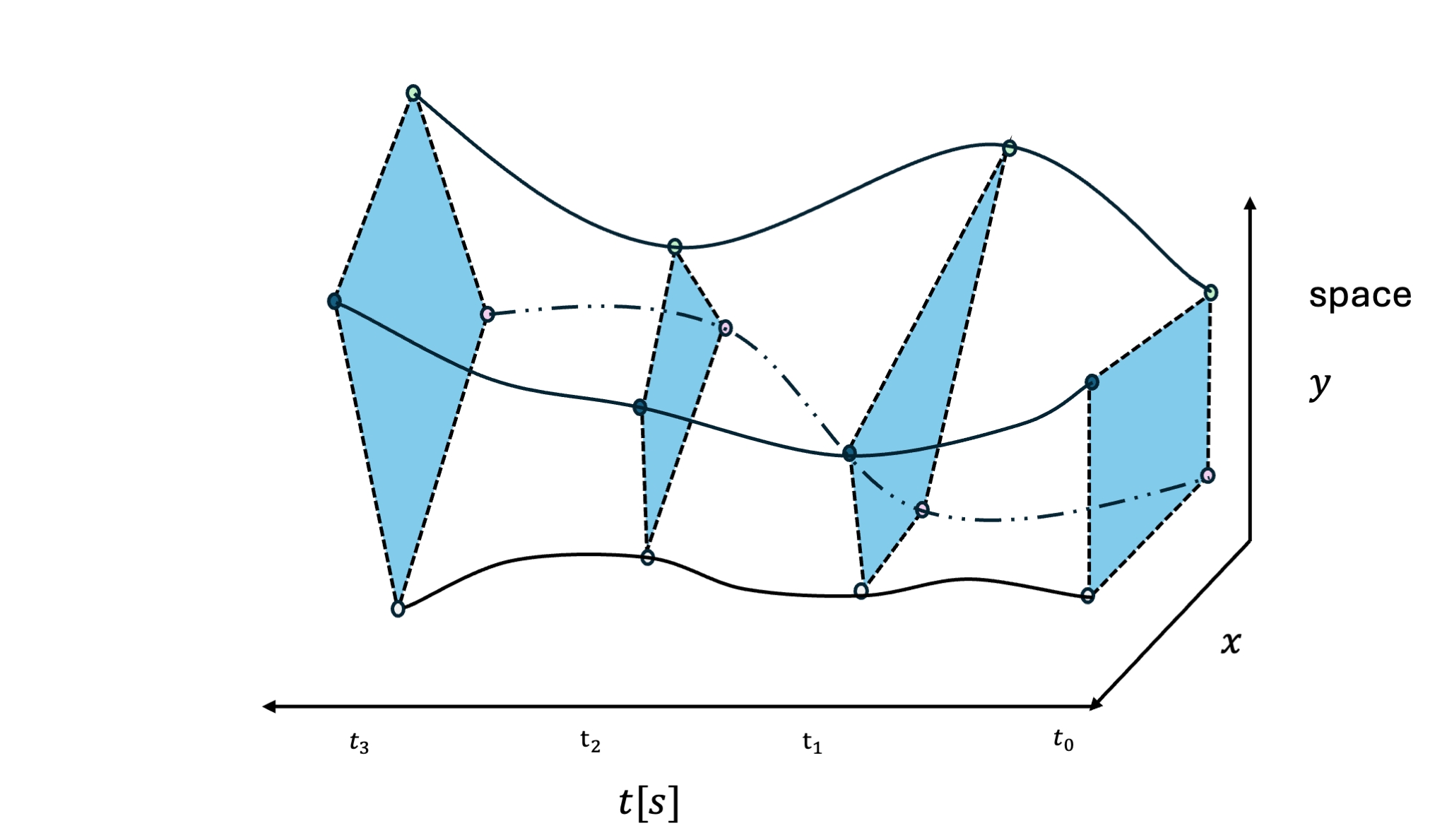} \\
    \small (a) & \small (b)
  \end{tabular}
  \caption{An illustration of \method. As shown in (a), we initialize an FFD lattice around the bounding box of the input mesh. The FFD lattice consists of control points whose B-spline weighted combination gives the position of the mesh vertices across time. Thus, by moving the control points we gradually deform the mesh. Figure (b) shows how the control points move through time. Each control point has a trajectory determined by a time-indexed B-spline. We only show the x,y,t dimensions, although normally there would be a third spatial dimension. }
  
  \label{fig:spd_illustration}
\end{figure*}

\noindent \textbf{Mesh Deformation Methods.}
There has been a lot of interest in the graphics community for mesh deformation methods. For instance, deformation transfer methods ~\citep{10.1145/1015706.1015736} take a source and target mesh as input and map the deformation of the source mesh onto the target mesh. Similarly, spacetime constraints ~\citep{spacetime_constraints} takes a source mesh with a target deformation, and outputs the intermediate deformations that transform the source mesh into the target mesh. These methods are not ideal for procedural data generation since the range of deformations that can be generated is bottlenecked by the deformations that have already been generated. In contrast, our \method can generate arbitrary deformations and its range is not limited by a library of deformations. 

As-Rigid-As-Possible Surface Modeling ~\citep{ARAP_modeling:2007} has been proposed as a way of deforming a mesh while preserving its local rigidity. It moves a subset of initial vertices while making sure the rest of the mesh conforms to the constraints. In a similar vein, Free-Form Deformation (FFD) ~\citep{ffd} was proposed as a way of deforming a mesh through a set of control points arranged in a lattice form. Our work also uses FFD lattices; However, our control points move in time through trajectories generated by a time-indexed B-spline, whereas the original FFD paper proposes moving the control points manually and also uses Bernstein polynomials instead. 

D-NURBS ~\citep{dnurbs} and Triangular NURBS ~\citep{qin_triangular_1997} have been proposed as methods for creating trajectories for control points as well. However, the range of deformations that can be created by these methods is limited since they use dynamic physics simulations to move the control points. We show in \cref{sec:physically_plausible} that \method is strictly more general than these formulations and not limited in the same way.

\section{Background}
\label{sec:background}

Non-Uniform Rational B-Splines (NURBS) are a representation of curves and surfaces commonly used in computer graphics ~\citep{nurbs_book}. A NURBS curve or surface is expressed as a weighted sum of control points, where the weights are B-spline basis functions defined over a knot vector, whose knots specify where the polynomial pieces meet.

\noindent A NURBS curve is defined as:
\begin{equation}
\begin{gathered}
\displaystyle
\mathbf{C}(u)=\sum_{i=1}^{k} R_i(u)\,\mathbf{P}_i, \quad R_i(u)=\frac{N_{i,m}(u)\,w_i}{\sum_{j=1}^{k} N_{j,m}(u)\,w_j},\\ U=\left\{\underbrace{a,\ldots,a}_{m+1},\,u_{m+1},\ldots,u_{p-m-1},\,\underbrace{b,\ldots,b}_{m+1}\right\}
\label{eq:curve}
\end{gathered}
\end{equation}

\noindent where $k$ is the number of control points $\mathbf{P}_i$,
$w_i$ are the weights, $R_i$ are the rational basis functions, and  $N_{i,m}$ is a B\mbox{-}spline of degree $m$ defined on the nonperiodic knot vector $U$ ~\citep{nurbs_book}. By default, we let $a=0, b=1$ and $w_i>0$ for every $i$.

A NURBS surface is a generalization of the 1D case and is defined by taking the tensor product of two 1D NURBS curves. Let $u$ and $v$ be independent parameters, then the surface is defined as $\mathbf{S}(u,v) = \sum_{i=1}^{k}\sum_{j=1}^{\ell} R_{i,j}(u,v)\,\mathbf{P}_{i,j}$ where $R_{i,j}(u,v)
= \frac{N_{i,n}(u)\,N_{j,m}(v)\,w_{i,j}}
{\sum_{p=1}^{k}\sum_{q=1}^{\ell} N_{p,n}(u)\,N_{q,m}(v)\,w_{p,q}} 
$.

\section{Method}
Our Spline-based Procedural Deformation (\method) method takes a mesh as input and returns a gradual deformation of it, where the output is a deformed mesh for each timestep. We do this by generalizing the above discussion and using a three-parameter NURBS model for every time slice. This means that every time slice is modeled as a NURBS volume. We then add an additional B-Spline controlled by a time parameter, giving us a 4D NURBS model that we call \emph{space-time deformation field}. Every point in the volume at $t_0$ can be tracked across time. This means that we can warp the vertices of the input mesh by tracking their transformation across time along the space-time deformation field. 

\begin{figure*}[t]
  \centering
  \setlength{\tabcolsep}{1pt}     
  \renewcommand{\arraystretch}{0} 

  \begin{tabular}{cccc}
    \includegraphics[width=0.24\textwidth]{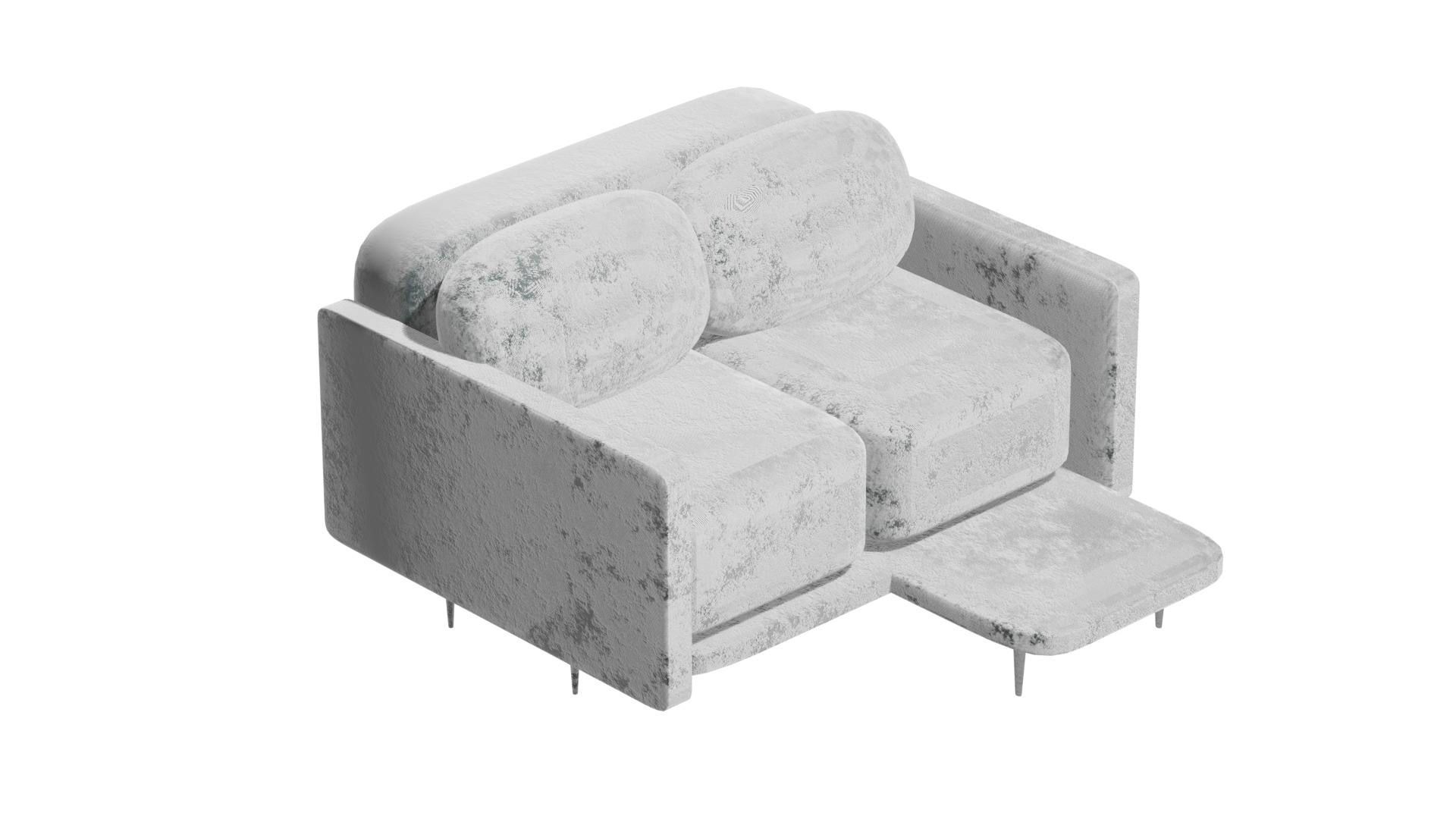} &
    \includegraphics[width=0.24\textwidth]{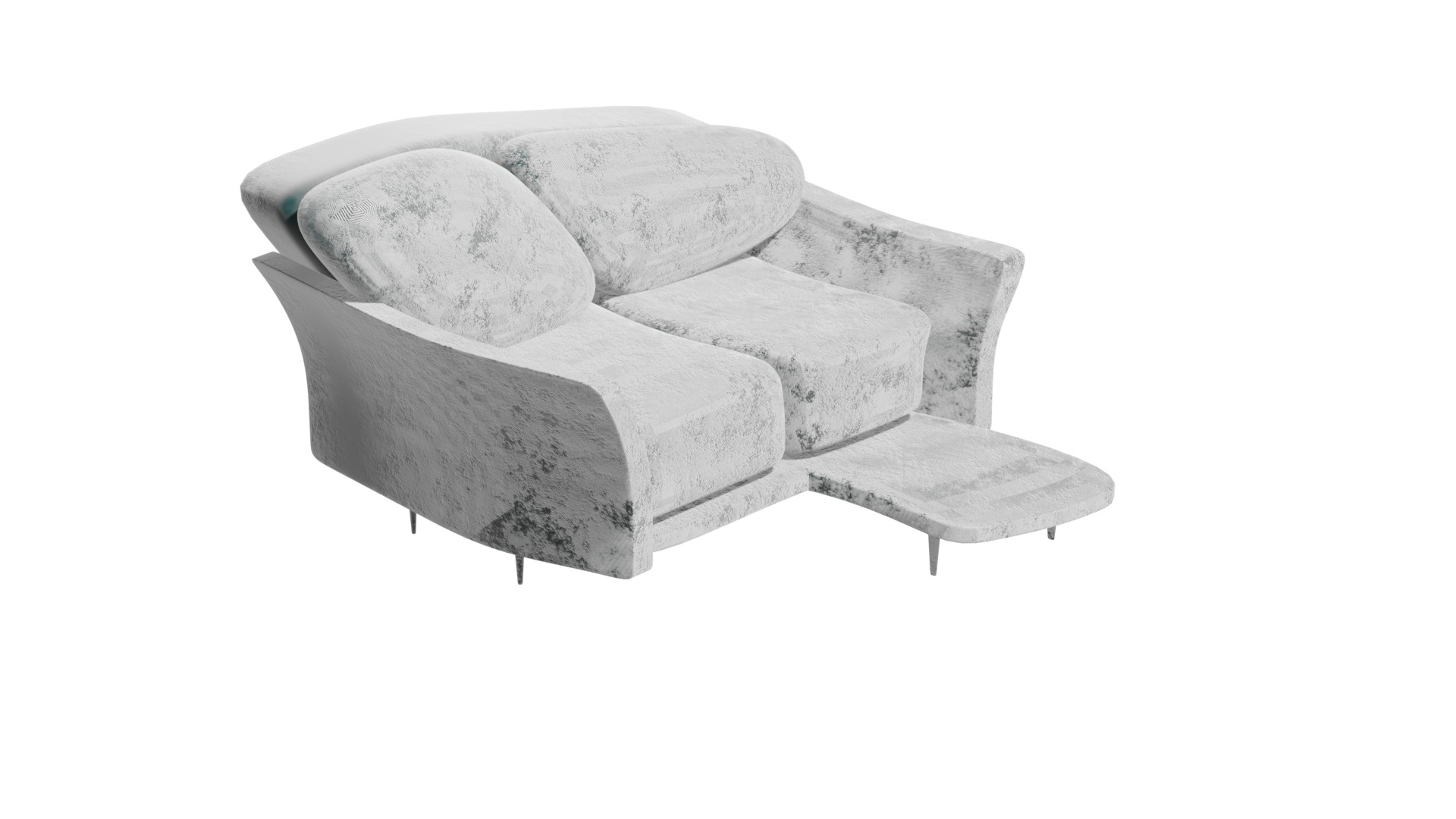} &
    \includegraphics[width=0.24\textwidth]{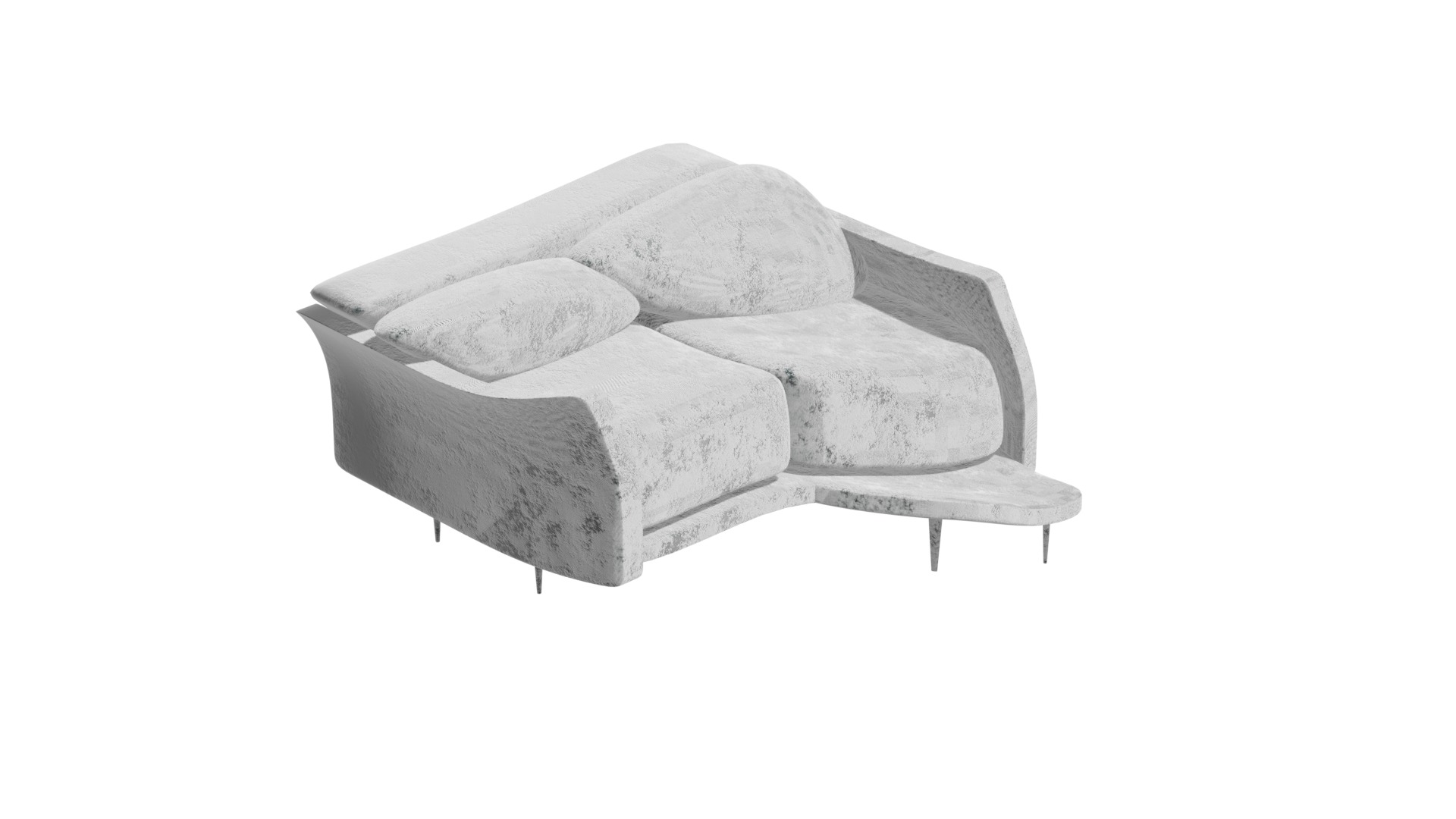} &
    \includegraphics[width=0.24\textwidth]{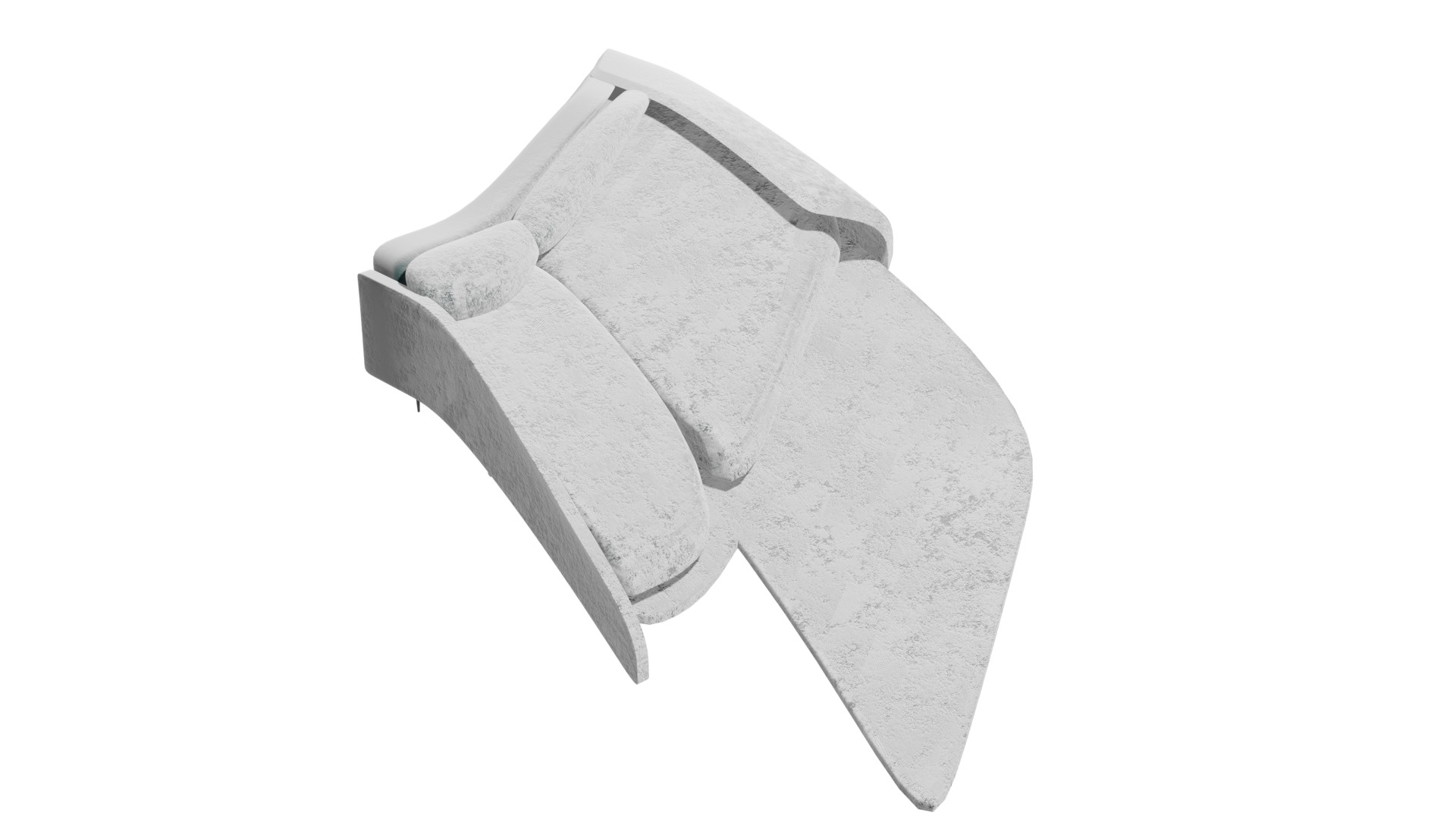} \\
  \end{tabular}

  \caption{Gradual deformation of an asset by \method. Each row: rest pose at $t_0$ $\rightarrow$ deformation at $t_1$ $\rightarrow$ deformation at $t_2$ $\rightarrow$ deformation at $t_3$.}
  \label{fig:gradual_deform}
\end{figure*}

An illustration of our method is given in \cref{fig:spd_illustration}, which shows how the mesh is deformed via the NURBS control points. A gradual deformation on real assets is shown in \cref{fig:gradual_deform}.

\subsection{FFD Lattice}

Let $\mathbf{M} = \{\mathbf{x}_i\}_{i = 1}^n$ be the vertices of an input mesh. We first compute the axis-aligned bounding box $\mathrm{\Omega} \subset \mathbb{R}^3$ of the mesh. We then generate a lattice of control points $\mathbf{P}_{ijk} \in \mathbb{R}^3$ on this bounding box, where $i = 1, \ldots, n_u$, $j = 1, \ldots, n_v, k = 1, \ldots, n_w$. The ranges $n_u,n_v,n_w$ are the numbers of control points per axis and determine the resolution of the lattice ~\citep{ffd}. Since we want the mesh vertices to be influenced by the control points, we need to work in lattice coordinates. We map each vertex $\mathbf{x} \in M$ from the bounding box to lattice coordinates by defining the coordinate transformation 
$\psi : \mathrm{\Omega} \to [0,1]^3$ with $
\psi(\mathbf{x}) = (u,v,w).$ Here, $\psi$ is the unique affine function that maps the corners of the box $\mathrm{\Omega}$ to the corresponding corners of the unit cube $[0,1]^3$. An illustration of the FFD lattice is given in \cref{fig:spd_illustration}.

\subsection{Spatial FFD}
Sederberg and Parry ~\citep{ffd} introduced Free-Form Deformation (FFD) lattices as a way of deforming solid geometric models. In the original paper, the lattice is used to define a tensor product trivariate Bernstein polynomial, where the original shape is deformed by manually moving the control points.

In our formulation, the FFD lattice induces a NURBS volume characterized by three parameters in lattice coordinates. Every vertex $\mathbf{x} \in \mathbf{M}$ corresponds to three coordinates $\psi(\mathbf{x}) = (u,v,w)$. Then, the position of the vertex is given by evaluating the NURBS volume 

\begin{equation}
\label{eq:ffd-spatial}
\begin{gathered}
\mathbf{F}(\mathbf{x})
=
\sum_{i=1}^{n_u}
\sum_{j=1}^{n_v}
\sum_{k=1}^{n_w}
R_{i,j,k}(u,v,w)\,\mathbf{P}_{ijk},\\
R_{i,j,k}
:=
\frac{N_{i}(u)\,N_{j}(v)\,N_{k}(w)\, w_{i,j,k}}
{\sum_{p=1}^{n_u}\sum_{q=1}^{n_v}\sum_{r=1}^{n_w}
N_{p}(u)\,N_{q}(v)\,N_{r}(w)\, w_{p,q,r}} .
\end{gathered}
\end{equation}

\noindent where $\mathbf{F}(\mathbf{x})$ is the spatial FFD, $R_{i,j,k}$ are the rational basis functions, and $N_i, N_j, N_k$ are B\mbox{-}spline basis functions. Note that when control points are at their initial position, we have $\mathbf{F}(\mathbf{x}) = \mathbf{x}$, meaning that $\mathbf{F}$ is just identity. If the control points $\mathbf{P}_{ijk}$ are moved to a new position and $\mathbf{F}(\mathbf{x})$ is re-evaluated with the updated control points, then $\mathbf{F}(\mathbf{x}) = \mathbf{x}'$ gives the deformed position of the vertex $\mathbf{x}$.

\subsection{Space-time deformation field}
We define the trajectory of each control point as a B-spline with a time parameter. Mathematically, 
\begin{equation}
\label{eq:ctrl-time}
\hfill
\mathbf{P}_{ijk}(t)
=
\mathbf{P}_{ijk}^{\mathrm{init}}
+
\sum_{s=0}^{n_t-1}
N_{s}(t)\,\mathbf{Q}_{ijks},
\hfill
\end{equation}
where $\mathbf{P}_{ijk}^{\mathrm{init}}$ is the initial position of the lattice control points, $\mathbf{P}_{ijk}(t)$ is the position at time $t$, and $N_{s}(t)$ are B-spline basis functions with time parameter. $\mathbf{Q}_{ijks} \in \mathbb{R}^3$ are displacement control points which are sampled uniformly in a range $[-A,A]^3$, where $A$ is an amplitude hyperparameter that controls the amount of deformation applied to the object. 

Now that we have described the trajectory of lattice control points in time, we can re-evaluate the spatial FFD in \cref{eq:ffd-spatial} at every timestep to get the trajectory of a vertex $\mathbf{x} \in \mathbf{M}$. Thus, the trajectory of the vertex is given by the \emph{space-time deformation field}:

\begin{equation}
\label{eq:ffd-spacetime}
\mathbf{F}(\mathbf{x},t)
=
\sum_{i,j,k}
R_{i,j,k}(u,v,w)\,\mathbf{P}_{ijk}(t),
\quad
(u,v,w)=\psi(\mathbf{x}) .
\end{equation}

\noindent In other words, the position of vertex $\mathbf{x}$ at time $t$ is given by $\mathbf{x}(t) = \mathbf{F}(\mathbf{x},t)$. \cref{eq:ffd-spacetime} just replaces the static lattice control points in \cref{eq:ffd-spatial} with their positions at time $t$ given by \cref{eq:ctrl-time}. 

Applying $\mathbf{F}(\mathbf{x},t)$ to every vertex in the mesh gives us the deformed mesh at time $t$. Note that because the trajectories of the control points are smooth and geometrically continuous, the deformation of the mesh is also smooth and geometrically continuous. 

One can alternatively formulate the space-time deformation field as a 4D-NURBS for properly defined control points $\widetilde{\mathbf{Q}}_{ijks}$:

\begin{equation}
\label{eq:ffd-4d-basis}
\begin{gathered}
\mathbf{F}(\mathbf{x},t)
=
\sum_{i,j,k,s}
R_{i,j,k,s}\,\widetilde{\mathbf{Q}}_{ijks},\\
\qquad 
R_{i,j,k,s}
:=
\frac{
N_i(u)N_j(v)N_k(w)N_s(t)w_{i,j,k,s}
}{
\sum_{p,q,r,b}
N_p(u)N_q(v)N_r(w)N_b(t)w_{p,q,r,b}
}.
\end{gathered}
\end{equation}

\subsection{Expressivity and Generality of SPD}
\label{sec:physically_plausible}
We make minimal assumptions when designing SPD in order to include any type of motion that human vision can handle. This is because physically unrealistic motion that human vision can handle provides a useful signal to the models and makes them robust against outliers. For instance, humans are able to perceive a chair being squished like dough or falling up against gravity. 

Even though our deformations are not guaranteed to be physically realistic, they can approximate any physically realistic deformation arbitrarily well, which means that they can be thought of as a generalization of physically realistic deformations. We prove the following theorem showing this is the case where we characterize physically plausible deformations as continuous functions $f: \mathbf{K} \to \mathbb{R}^3$, where $\mathbf{K} = I_1 \times I_2 \times I_3 \times I_4$ is a product of closed intervals in $\mathbb{R}^4$. We discuss this characterization in \cref{supp:proof_spd} in more detail.

\begin{theorem}
\label{theorem1}
Let $\mathbf{K} = I_x \times I_y \times I_z \times I_t$ be a product of closed intervals in $\mathbb{R}^4$. Given any continuous function $f: \mathbf{K} \to \mathbb{R}^3$ and any $\varepsilon > 0$, there exists an SPD
$\mathbf{S} : \mathbf{K} \to \mathbb{R}^3$
such that $\|f - S\|_\infty < \varepsilon$.
\end{theorem}
\begin{proof}[Proof Sketch]
We write $f = (f_1, f_2, f_3)$ in terms of its continuous components. Since $\mathbf{K}$ is compact, we can apply the Stone-Weierstrass approximation theorem and approximate each component with a polynomial $P_i$ such that $\norm{f_i - P_i}_\infty < \varepsilon/\sqrt3$. Defining $P = (P_1, P_2, P_3)$, it can be shown that $\norm{f - P}_\infty < \varepsilon$, meaning that we can estimate our target deformation with a polynomial map. Intuitively, the rest of the proof follows from the property that polynomials are a special case of B-Splines, which are a special case of NURBS. The SPD $\mathbf{S} $ can be explicitly contructed by writing $P_i(x,y,z,t) = \sum_{jkls} w^i_{jkls}N_j(x)N_k(y)N_l(z)N_s(t)$ in a B-Spline basis and using \cref{eq:ffd-4d-basis} with the control points constructed from the weights $w^i_{jkls}$. See \cref{supp:proof_spd} for the full proof. 
\end{proof}

Informally, \cref{theorem1} means that given any physically plausible deformation $f$, we can find an SPD $\mathbf{S}$ arbitrarily close to it in the supremum-norm. Note that this SPD can have arbitrary hyperparameters, such as spline degree, number of control points, etc.

Now, as we discuss in \cref{supp:proof_spd}, \cref{theorem1} assumes that physically plausible deformations do not contain tearing or other non-topology preserving operations. The following theorem says that if $f$ is an otherwise physically plausible deformation that contains tearing, \method can still approximate it arbitrarily well, albeit in a weaker norm. The assumption we make is that the space along which tearing takes place has measure zero, which is the case, for instance, when cutting food with a knife. 

\begin{theorem}
\label{theorem2}
    Let $\mathbf{K} = I_x \times I_y \times I_z \times I_t$ be a product of closed intervals in $\mathbb{R}^4$ and $1 \leq p < \infty$. Suppose $f: \mathbf{K} \to \mathbb{R}^3$ is bounded and continuous almost everywhere. Then, for any $\varepsilon > 0$, there exists an \method
$S : \mathbf{K} \to \mathbb{R}^3$
such that $\|f - S\|_p < \varepsilon$ holds.
\end{theorem}
\begin{proof}[Proof Sketch]
It can be shown using measure theory that there exists a continuous function $g: \mathbf{K} \to \mathbb{R}^3$ that is arbitrarily close to $f$, i.e. $\norm{f - g}_p$ can be made arbitrarily small. By \cref{theorem1}, it also follows that there exists an SPD $S$ such that $\norm{g - S}_\infty$ is arbitrarily small. We can then write $ \norm{f-S}_p \leq \norm{f-g}_p + \norm{g-S}_p$ using triangle inequality and make the right hand side arbitrarily small. This implies that $\norm{f-S}_p$ can be made arbitrarily small. See \cref{supp:proof_spd} for the full proof. 
\end{proof}

\section{Dataset}
\projectname starts from a pre-existing scene generated from Infinigen Indoors~\citep{infinigen2024indoors}, then animates and procedurally deforms its objects. After generating a scene, we apply procedural materials based on SimpleProc\cite{ma2026simpleprocfullyproceduralsynthetic} to the walls, floors, ceiling and objects. We animate the 
objects with the RRT*-based path planning algorithm ~\citep{procfunc} and deform them using our \method method. In \cref{supp:more_details}, we show that \method leaves materials consistent through the deformation process. 

\begin{figure*}[t]
    \centering

    \begin{subfigure}[b]{0.24\textwidth}
        \centering
        \includegraphics[width=\linewidth]{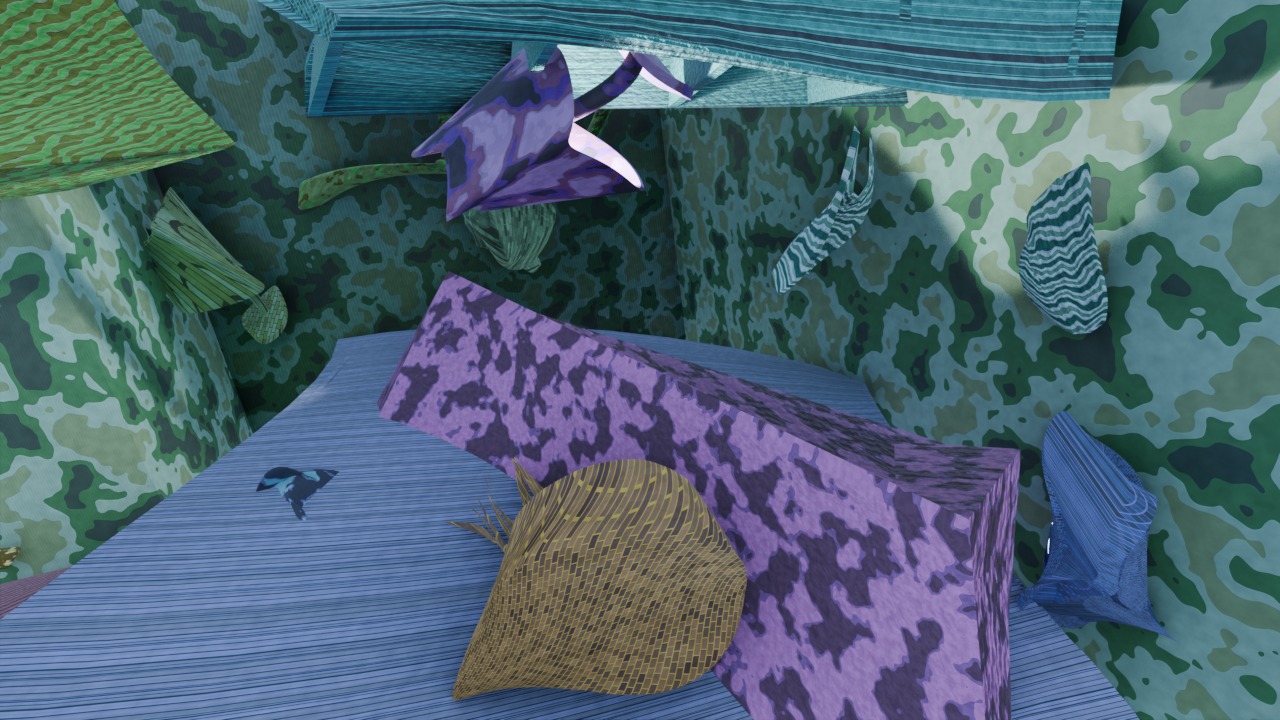}
    \end{subfigure}
    \begin{subfigure}[b]{0.24\textwidth}
        \centering
        \includegraphics[width=\linewidth]{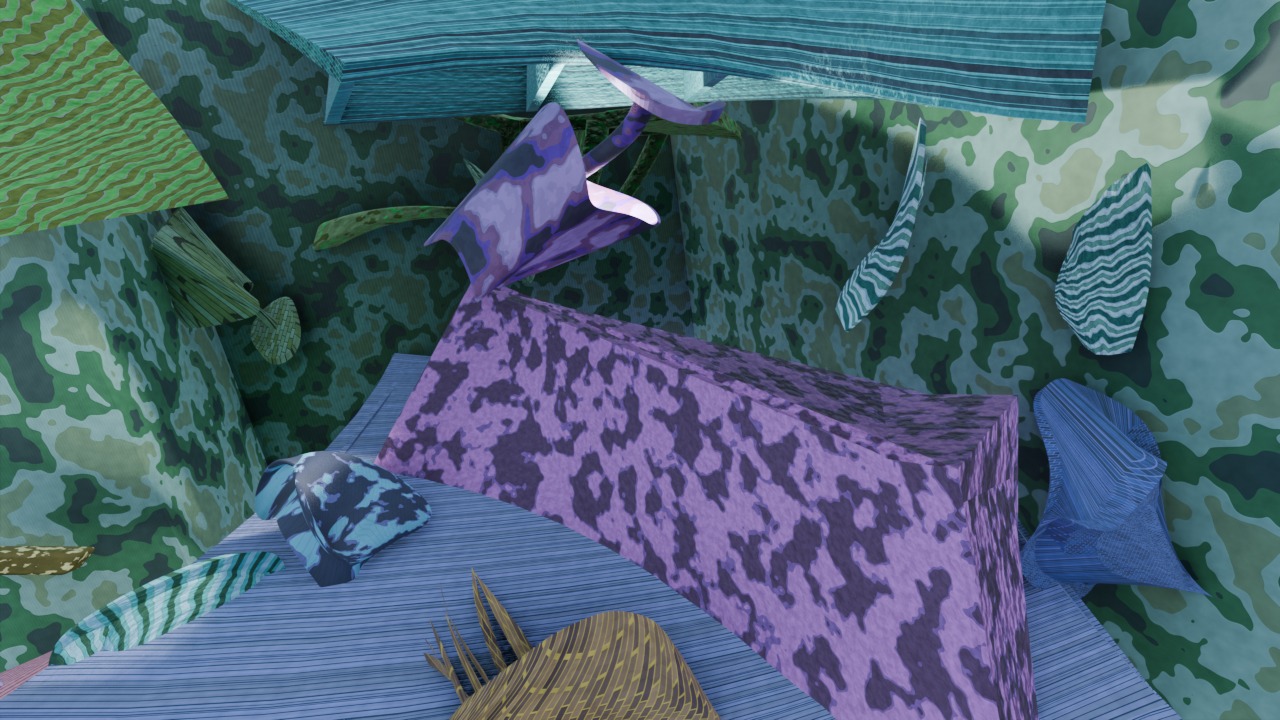}
    \end{subfigure}
    \begin{subfigure}[b]{0.24\textwidth}
        \centering
        \includegraphics[width=\linewidth]{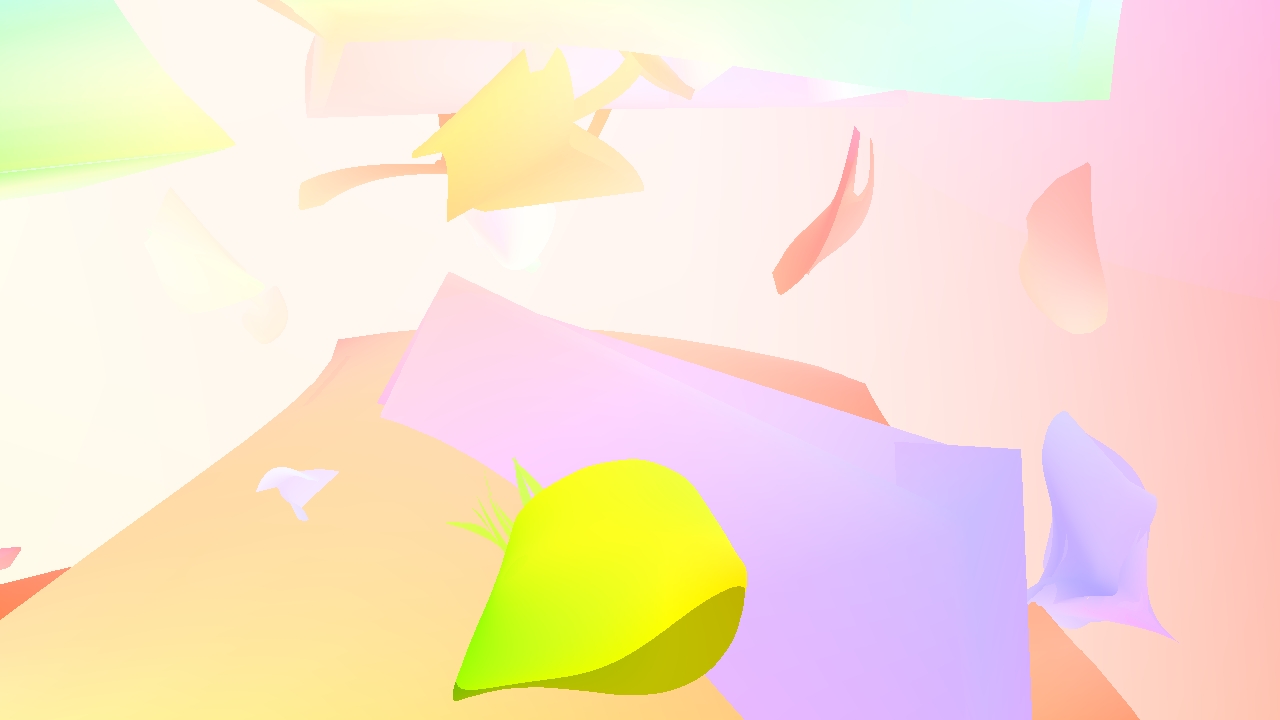}
    \end{subfigure}
    \begin{subfigure}[b]{0.24\textwidth}
        \centering
        \includegraphics[width=\linewidth]{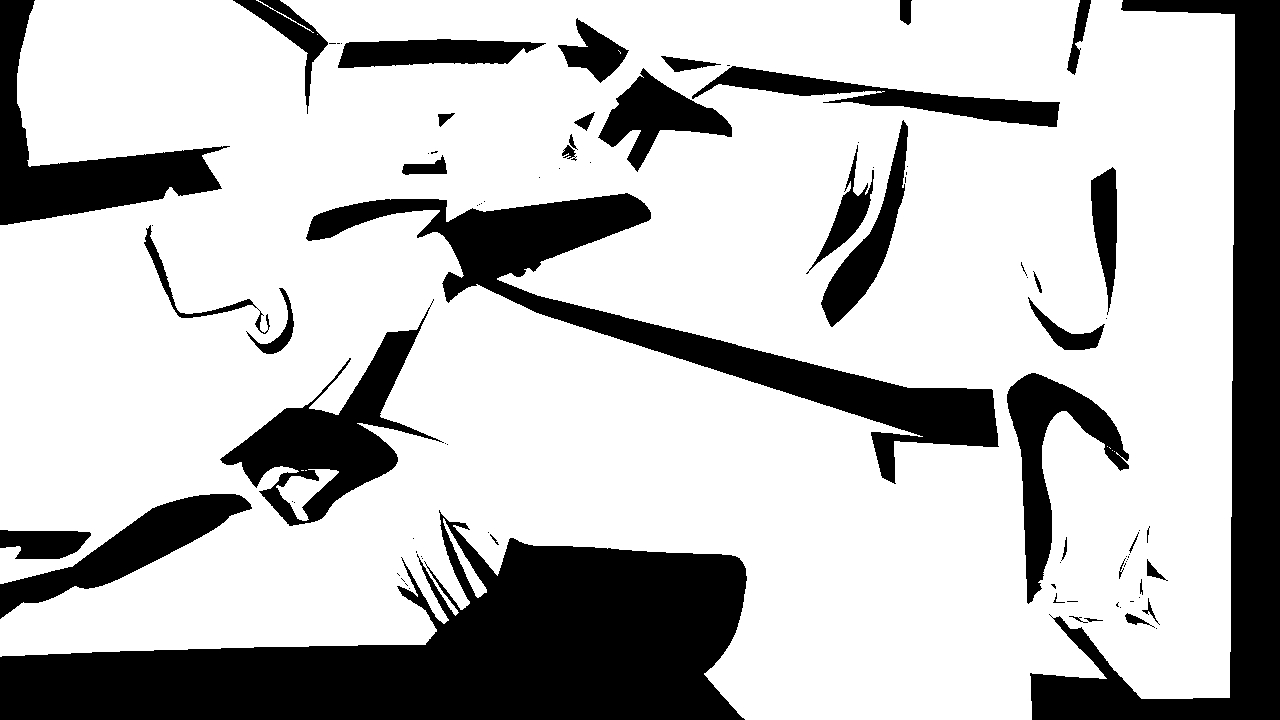}
    \end{subfigure}

    \caption{An illustration of our ground truth. Each row from left to right shows: image at frame $t$, image at frame $t+1$, optical flow for all the pixels, and occlusion masks. Note that the occlusion masks include pixels that appear from $t$ to $t+1$ and disappear from $t$ to $t+1$. Both pixels that move in and out of the field-of-view as well as pixels that go behind an object are masked. }
    \label{fig:occlusions}
\end{figure*}

For each generated and rendered scene, we export  the ground truth optical flow and combine the 3D flow and depth to get the occlusion masks for the invalid pixels. Fig. \ref{fig:occlusions} shows an example of successive frames with the ground-truth annotations. 

For the \method parameters in our dataset, we use spline degree 3,  $n_u=n_v=n_w=4$ along the three spatial axes, amplitude $A=0.3$ and uniform basis weights $w_i,j,k=1$ $\forall i,j,k$ in \ref{eq:ffd-spatial}. For the space-time deformation field we use $n_t =40$ temporal control points. 

\projectname consists of 72 scenes, each with 100 frames per scene, resulting in a total of \datasetsize pairs. Each video is generated in 24 fps in the Eevee rendering engine using the default settings, and has a resolution of $1280 \times 720$.  See \cref{supp:more_details} for extra dataset statistics.

\paragraph{Occlusion Masks} In addition to the ground truth optical flow for all pixels, we also provide occlusion masks  that indicate which pixels have valid flow. Specifically, in optical flow between two consecutive frames, occlusions are simply the pixels that don't have a valid matching point in the next frame because they disappear or reappear from occlusions. See \cref{supp:occlusion} for details.

\begin{table*}[t]
\centering
\caption{ Results of SEA-RAFT~\citep{searaft} and WAFT~\citep{wang2025waft} on the Spring Non-Rigid test set~\citep{Mehl2023_Spring} and Sintel (train) ~\citep{Butler:ECCV:2012}. C in the ``Trained" column denotes FlyingChairs ~\citep{flyingchairs}. Sintel has two rendering passes of the same scenes. Clean is the simpler render while final adds realistic blur, atmosphere, and lighting effects. Sintel results are reported as clean/final.}

\begin{tabular}{c c c c c c c c c}
\toprule
Model & Trained & \# Image Pairs & \multicolumn{4}{c}{Spring Non Rigid} & \multicolumn{2}{c}{Sintel} \\
\cmidrule(lr){4-7} \cmidrule(lr){8-9}
 &  & & EPE $\downarrow$ & 1 px $\downarrow$ & 3 px $\downarrow$ & 5 px $\downarrow$ & (clean) EPE $\downarrow$ & (final) EPE $\downarrow$  \\
\midrule
SEA-RAFT  & TartanAir  &       306268                                                      & 6.83 & 38.64 & 22.68 & 18.48  & 1.41 & 3.74  \\
SEA-RAFT  & FlyingChairs & 22872& 4.37 & 44.83 & 14.47 & 9.46  & 1.87 & 2.68 \\    
SEA-RAFT  & FlyingThings3D & 24084 & 2.71 & 26.17 & 9.92 & 6.73  & \textbf{0.76} & 2.02 \\    
SEA-RAFT  & TartanAir   + C                     &            329140                   & 5.04 & 56.08 & 16.13 & 10.51  & 1.38  & 3.32 \\
SEA-RAFT   & \textbf{\projectname} &  \textbf{7128} & \textbf{2.67} & \textbf{25.79}  & \textbf{9.56} & \textbf{6.49} & \underline{0.81}  & \textbf{1.49} \\
\multicolumn{9}{c}{\dotfill} \\
WAFT & TartanAir  & 306268 & 8.87    & 53.55 & 32.64 & 26.42  & 5.80 & 6.25  \\
WAFT & FlyingChairs  & 22872&  5.44 & 65.67 & 23.98 & 16.33  &2.80  & 3.43\\
WAFT & FlyingThings3D  & 24084 & 2.47  &  27.65&   10.31  & 7.04  & \textbf{0.73} & 1.28 \\
WAFT & TartanAir  + C   &  329140 & 6.59 & 63.70 & 22.21 & 16.06  & 2.34 & 3.84\\
WAFT & \textbf{\projectname} & \textbf{7128} & \textbf{2.42} & \textbf{25.74} & \textbf{9.47} & \textbf{6.46}  & \underline{0.80} & \textbf{1.24}  \\
\bottomrule
\end{tabular}
\label{tab:spring_flow_results}
\end{table*}

\section{Experiments}
\label{sec:experiments}

\paragraph{Performance on Non-Rigid Benchmarks}
We conduct a series of experiments in order to show that baseline methods achieve higher accuracy on standard benchmarks with non-rigid motion when trained on \projectname. Specifically, we evaluate SEA-RAFT~\citep{searaft} and WAFT~\citep{wang2025waft} on the Spring non rigid test set ~\citep{Mehl2023_Spring}, on Sintel train set~\citep{Butler:ECCV:2012} and on the Deformable Object Tracking Dataset (DOT)~\citep{10684001} train set. As evaluation metrics, we use the the average end-point-error (EPE), which measures the L2 distance between predicted and ground truth optical flow. On the Spring dataset, we also report 1px, 3px, and 5px error in line with standard evaluations \cite{Mehl2023_Spring, searaft}. More details about the datasets and their splits can be found in \cref{supp:additional_experiments}.

On the Spring Non-rigid and Sintel, we evaluate SEA-RAFT~\citep{searaft}  trained on TartanAir~\citep{9341801}, FlyingChairs~\citep{flyingchairs}, FlyingThings3D~\citep{FlyingThings3D} and TartanAir~\citep{9341801} + FlyingChairs~\citep{flyingchairs}, and compare these models with SEA-RAFT trained only on \projectname. As we can see from Table \ref{tab:spring_flow_results}, even though our dataset is significantly smaller in size (7128 pairs) compared to Tartanair (306268 pairs), FlyingChairs (22872 pairs) and FlyingThings3D~\citep{FlyingThings3D} (24084), training on our dataset yields consistently better performance  across most of the metrics, with a significant reduction in EPE.  Next, we also test WAFT's~\citep{wang2025waft}  performance when trained on TartainAir, FlyingChairs, FlyingThings3D and TartainAir + FlyingChairs versus WAFT trained on \projectname and we see that the latter is consistenly better.

\begin{table}[h]
\centering
\caption{EPE on DOT (train)~\citep{10684001} by deformation category. T and C in the ``Trained'' column denote FlyingThings3D~\citep{FlyingThings3D} and FlyingChairs~\citep{flyingchairs} respectively.}
\resizebox{\linewidth}{!}{
\begin{tabular}{cccccc|c}
\hline
Model & Trained & \# Image Pairs & Cloth & Paper & Rope & All \\
\hline
SEA-RAFT & FlyingChairs & 22872&0.55 & 0.64 & 1.44 & 1.10 \\
SEA-RAFT & FlyingThings3D & 24084&0.54 & 0.83 & \underline{0.71} & 0.70 \\
SEA-RAFT & TartanAir + C  & 329140 & 0.55 & 0.63 & 1.19 & 0.95 \\
SEA-RAFT & TartanAir + C + T  & 353224 & 0.54 & 0.94 & \textbf{0.69} & 0.71 \\
SEA-RAFT & \textbf{DancingThings}  & 7128& \textbf{0.53} & \textbf{0.53} & 0.73 & \textbf{0.65} \\
\multicolumn{7}{c}{\dotfill} \\

WAFT & FlyingChairs & 22872& 0.73& 0.99& 1.27 & 1.10  \\
WAFT & FlyingThings3D & 24084 & 0.61 & 0.63& 0.72 & 0.68\\
WAFT& TartanAir + C &329140 & 0.70 & 1.16 & 0.99 & 0.96\\
WAFT & TartanAir + C + T &353224 & 0.57 & 0.63 & \textbf{0.62} & 0.62 \\
WAFT & \textbf{DancingThings} & 7128 & \textbf{0.54} & \textbf{0.58}& \underline{0.64} & \textbf{0.61} \\
\hline
\end{tabular}
}
\label{tab:dot_categories}
\end{table}

On the DOT dataset, we evaluate both  SEA-RAFT~\citep{searaft} and WAFT~\citep{wang2025waft}   trained on different datasets across 3 categories: cloth, paper and  ropes. As shown in \cref{tab:dot_categories}, \projectname outperforms TartanAir, FlyingChairs and FlyingThings combined. We also report  the results across some individual sequences in \cref{supp:additional_experiments}.

\paragraph{Performance on Rigid-Motion Benchmarks}

Despite being deformation-based, \projectname does not hurt performance on rigid-motion benchmarks. In fact, it performs better than rigid-motion-based datasets on Spring rigid (test) and  KITTI (train)~\citep{kitti_2015} as shown in \cref{tab:spring_kitti_merged}. We provide also results in Spring all (test)~\citep{Mehl2023_Spring}.

\begin{table*}[t]
\centering

\caption{\textbf{Rigid Motion Benchmarks:} Despite being deformation-based, \projectname surprisingly performs better than rigid-motion datasets on rigid motion benchmarks.}
{
\setlength{\tabcolsep}{5.0pt}     
\renewcommand{\arraystretch}{0.88} 
\small                           

\begin{tabular}{@{}ccccccccccc@{}}
\hline
Model & Trained & \# Image Pairs & \multicolumn{2}{c}{Spring test  (rigid)~\cite{Mehl2023_Spring}} & \multicolumn{2}{c}{Spring test (all)~\cite{Mehl2023_Spring}} & \multicolumn{2}{c}{KITTI~\cite{kitti_2015}} & \multicolumn{2}{c}{} \\
\cline{4-5}\cline{6-7}\cline{8-9}\addlinespace[0.3ex]
& & & EPE$\downarrow$ & 1px $\downarrow$& EPE$\downarrow$ & 1px$\downarrow$ & EPE$\downarrow$ & Fl-all $\downarrow$ & & \\
\hline\addlinespace[0.3ex]
SEA-RAFT & FlyingChairs  & 22872 & 0.37 & 3.67 & 0.66 & 7.52 & 12.98   & 31.7 & & \\
SEA-RAFT & FlyingThings3D  & 24084&0.21 & \textbf{1.39} & 0.38 & \textbf{3.32} &  5.20  & 16.7 & & \\
SEA-RAFT & TartanAir~\cite{9341801}+C\cite{flyingchairs}  &329140& 0.31 &4.59  & 0.69 & 9.93 & 9.44  & 34.5  &  &  \\
SEA-RAFT & \textbf{DancingThings} & \textbf{7128}& \textbf{ 0.20} & \underline{1.47} & \textbf{0.35} & \underline{3.44} & \textbf{5.01} & \textbf{14.4} & & \\
[-1pt]

\multicolumn{11}{c}{\scriptsize\dotfill} \\[-1pt]

WAFT & FlyingChairs &22872 & 0.37 & 7.26 & 0.81 & 14.09 & 27.47 & 64.9 &  &  \\
WAFT & FlyingThings3D  &24084& 0.20 &1.10  &0.35  & 3.28 & 4.27 & 12.2 &  &  \\
WAFT & TartanAir+C &329140 & 0.33 & 5.48 & 0.85 & 12.37 & 29.91 &  68.3  & & \\
WAFT & \textbf{DancingThings}  &\textbf{7128} & \textbf{0.18} & \textbf{0.86} & \textbf{0.32} & \textbf{2.89} & \textbf{ 4.18} & \textbf{12.2} &  &  \\
\hline
\end{tabular}
}
\label{tab:spring_kitti_merged}
\end{table*}

\paragraph{Comparison to Deformation-based Datasets}

We further compare DancingThings with other deformation-based training datasets DeformingThings4D~\citep{li20214dcomplete} and AutoFlow ~\citep{sun2021autoflow} on Spring (test), KITTI (train) ~\citep{kitti_2015}, Sintel (train)~\citep{Butler:ECCV:2012} and DOT(train)~\citep{10684001}. Table \ref{tab:cross_dataset_results} shows that DancingThings significantly outperforms both DeformingThings4D (122336 pairs) and AutoFlow (40K pairs), even though it is significantly smaller in size and has only 7128 pairs.

\begin{table*}[t]
\centering
\caption{\textbf{Deformation Datasets:} \projectname, despite smaller in size, performs better than other deformation-based datasets with significantly lower EPE across Spring Non Rigid (test)~\citep{Mehl2023_Spring}, Sintel(train)~\citep{Butler:ECCV:2012}, and DOT(train)~\citep{10684001} and lower Fl for KITTI(train)~\citep{kitti_2015}.}
\resizebox{\linewidth}{!}{
\begin{tabular}{cccccccccccc}
\hline
Model & Trained & \# Image Pairs & \multicolumn{3}{c}{Spring}   & \multicolumn{2}{c}{KITTI} & \multicolumn{2}{c}{Sintel} & DOT(all) EPE $\downarrow$ \\
\cmidrule(lr){4-6} \cmidrule(lr){7-8} \cmidrule(lr){9-10} 
 &   && (Non Rigid) EPE $\downarrow$ & (Rigid) EPE$\downarrow$ & (All) EPE $\downarrow$ & EPE$\downarrow$ & F1-all $\downarrow$ & (Clean) EPE$\downarrow$ & (Final) EPE $\downarrow$ &  \\
\hline
SEA-RAFT & Autoflow~\citep{sun2021autoflow} & 40000 &3.41 & 0.24 & 0.45 & 12.55 & 22.8 & 2.41 & 2.12 & 0.68 \\
SEA-RAFT & DeformingThings4D~\citep{li20214dcomplete}& 122365 &6.20 & 1.49 & 1.83 & 34.3 & 72.7 & 6.76 & 6.16 & 1.09 \\
SEA-RAFT & \textbf{DancingThings}  & \textbf{7128}& \textbf{2.67} & \textbf{0.20} &  \textbf{0.35} & \textbf{5.01} & \textbf{14.4} & \textbf{0.81} & \textbf{1.49} & \textbf{0.65} \\
\hline
\end{tabular}
}
\label{tab:cross_dataset_results}
\end{table*}

\begin{table*}[!t]
\centering
\caption{\textbf{Dataset Scaling:} Doubling \projectname's size to 14K frames reduces further EPE in Spring and KITTI. Increasing the dataset size further to 28K frames achieves further improvements across all datasets.
Despite having smaller amount of data, \projectname performs better than TartanAir +C+T.  T stands for FlyingThings3D~\citep{FlyingThings3D} and C for FlyingChairs~\citep{flyingchairs} .  }
\resizebox{\linewidth}{!}{
\begin{tabular}{cccccccccccc}
\hline
Model & Trained & \# Image Pairs & \multicolumn{3}{c}{Spring}   & \multicolumn{2}{c}{KITTI} & \multicolumn{2}{c}{Sintel} & DOT(all) EPE $\downarrow$ \\
\cmidrule(lr){4-6} \cmidrule(lr){7-8} \cmidrule(lr){9-10} 
 &   & & (Non Rigid) EPE $\downarrow$ & (Rigid) EPE$\downarrow$ & (All) EPE $\downarrow$ & EPE$\downarrow$ & F1-all $\downarrow$ & (Clean) EPE$\downarrow$ & (Final) EPE $\downarrow$ &   \\
\hline
SEA-RAFT & TartanAir + C + T & 353224 & 2.73 & 0.18 & 0.36 & 4.60 &15.1 & \textbf{0.74}& 2.12 & 0.71\\
SEA-RAFT & \projectname & 7128 & 2.67 & 0.20 &  0.35 & 5.01& 14.4 & 0.81 & 1.49 & 0.65 \\
SEA-RAFT & \projectname &14256 & \textbf{2.57} & 0.20 &0.34 & 4.63 & 13.7 & 0.80 & 1.51 & 0.67 \\
SEA-RAFT & \textbf{\projectname}  & 28512 & \underline{2.61}  & \textbf{0.17} & \textbf{0.31} & \textbf{4.33} & \textbf{13.2} & \underline{0.76} & \textbf{1.48} & \textbf{0.60} \\
\hline
\end{tabular}
}
\label{tab:scaling_dataset_results}
\end{table*}

\paragraph{Dataset Scaling}
\projectname performs better than existing datasets with a much smaller amount of data, which demonstrates its sample efficiency. An interesting question to ask is whether the gains in accuracy continue as we increase the size of the dataset. \cref{tab:scaling_dataset_results} shows that this is true for Spring \cite{Mehl2023_Spring} and KITTI \cite{kitti_2012} where doubling the dataset size to 14K frames results in further reduction in EPE. Doubling the dataset size again to 28K frames achieves further improvements across all datasets. We also see in  \cref{tab:scaling_dataset_results} that in general \projectname performs better than Tartan+C+T in all the datasets.

\paragraph{Ablation Study}

In order to analyze the impact of our design choices, we perform an ablation study. We show in \cref{tab:ablation} that \method deformations perform better than both static scenes of Infinigen Indoors ~\citep{infinigen2024indoors} and rigid-motion. Also, rasterizing-based Eevee rendering engine performs better than ray-tracing based Cycles engine.  

Specifically, we generate a set of 8217 frame pairs, we train SEA-RAFT~\citep{searaft} on 9 different versions of the same scenes evaluate its results on the Spring non-rigid validation set. In the first case \emph{static}, all the assets are either static. In the second one, \emph{rigid motion}, the assets are translated and rotated around the room. In the final two cases, render in both Eevee, and Cycles. The first two cases are rendered with Eevee.  As we can see from the \cref{tab:ablation}, the lowest EPE is achieved when we deform the objects using \method and render the frames with Eevee. Applying rigid motion to the objects also has a positive effect on the results.  A further ablation can be found in \cref{supp:ablation_extra}.

\begin{table}[h]
\centering
\caption{Ablation study on  8217 frame pairs evaluating on Spring Non Rigid (val)~\citep{Mehl2023_Spring} different rendering techniques and motion applied to the scene. All rows use the SEA-RAFT~\citep{searaft} model.}
\begin{tabular}{c c c c c c}
\toprule
Renderer & Category & $A$ & $n_t$ & $n_{uvw}$ & EPE $\downarrow$ \\
\midrule
Eevee  & Static & - & -  & - &  4.18   \\
Eevee  & Rigid Motion & - & -  & - & 3.86  \\
Eevee  & \method  & 0.1 & 10 & (4,4,4) &  3.99  \\
Eevee  & \method & 0.5 & 10& (4,4,4)&  3.83  \\
Eevee  & \method  & 0.3 &10 &(4,4,4) &  3.72  \\
Cycles & \method  & 0.3 &10 &(4,4,4) &  3.78  \\
Eevee & \method  & 0.3 &10 &(6,6,6) &  3.98  \\
Eevee & \method  & 0.3 &4 &(4,4,4) &  3.81  \\
Eevee & \textbf{\method}  & \textbf{0.3} &\textbf{40} &\textbf{(4,4,4)} &  \textbf{3.70}  \\
\bottomrule
\end{tabular}
\label{tab:ablation}
\end{table}

We also compare our SPD directly against physical simulation-based deformations. SPD outperforms Blender soft-body simulation, reducing EPE from 4.62 to 3.73. See  \cref{supp:spd_physically_plausible} for  details.

\section{Acknowledgments}

This work was partially supported by the National Science Foundation and the Onassis Foundation.

{
    \small
    \bibliographystyle{ieeenat_fullname}
    \bibliography{main}

@String(CVPR= {IEEE Conf. Comput. Vis. Pattern Recog.})

@String(ICCV= {Int. Conf. Comput. Vis.})

@String(ECCV= {Eur. Conf. Comput. Vis.})

@String(ICLR = {Int. Conf. Learn. Represent.})

@String(IJCAI = {IJCAI})

@String(CVPR  = {CVPR})

@String(ICCV  = {ICCV})

@String(ECCV  = {ECCV})

@String(ICLR  = {ICLR})

@article{10684001,
  author       = {Xinyuan Li and
                  Yu Guo and
                  Yubei Tu and
                  Yu Ji and
                  Yanchen Liu and
                  Jinwei Ye and
                  Changxi Zheng},
  title        = {Textureless Deformable Object Tracking With Invisible Markers},
  journal      = {{IEEE} Trans. Pattern Anal. Mach. Intell.},
  volume       = {47},
  number       = {9},
  pages        = {7243--7254},
  year         = {2025},
  url          = {https://doi.org/10.1109/TPAMI.2024.3463422},
  doi          = {10.1109/TPAMI.2024.3463422},
  bibsource    = {dblp computer science bibliography, https://dblp.org}
}

@inproceedings{Mehl2023_Spring,
  author       = {Lukas Mehl and
                  Jenny Schmalfuss and
                  Azin Jahedi and
                  Yaroslava Nalivayko and
                  Andr{\'{e}}s Bruhn},
  title        = {Spring: {A} High-Resolution High-Detail Dataset and Benchmark for
                  Scene Flow, Optical Flow and Stereo},
  booktitle    = {{IEEE/CVF} Conference on Computer Vision and Pattern Recognition,
                  {CVPR} 2023, Vancouver, BC, Canada, June 17-24, 2023},
  pages        = {4981--4991},
  publisher    = {{IEEE}},
  year         = {2023},
  url          = {https://doi.org/10.1109/CVPR52729.2023.00482},
  doi          = {10.1109/CVPR52729.2023.00482},
  bibsource    = {dblp computer science bibliography, https://dblp.org}
}

@inproceedings{li20214dcomplete,
  author       = {Yang Li and
                  Hikari Takehara and
                  Takafumi Taketomi and
                  Bo Zheng and
                  Matthias Nie{\ss}ner},
  title        = {4DComplete: Non-Rigid Motion Estimation Beyond the Observable Surface},
  booktitle    = {2021 {IEEE/CVF} International Conference on Computer Vision, {ICCV}
                  2021, Montreal, QC, Canada, October 10-17, 2021},
  pages        = {12686--12696},
  publisher    = {{IEEE}},
  year         = {2021},
  url          = {https://doi.org/10.1109/ICCV48922.2021.01247},
  doi          = {10.1109/ICCV48922.2021.01247},
  bibsource    = {dblp computer science bibliography, https://dblp.org}
}

@book{nurbs_book,
  author       = {Les A. Piegl and
                  Wayne Tiller},
  title        = {The {NURBS} Book, Second Edition},
  series       = {Monographs in Visual Communication},
  publisher    = {Springer},
  year         = {1997},
  url          = {https://doi.org/10.1007/978-3-642-59223-2},
  doi          = {10.1007/978-3-642-59223-2},
  isbn         = {978-3-540-61545-3},
  bibsource    = {dblp computer science bibliography, https://dblp.org}
}

@inproceedings{flyingchairs,
  author       = {Alexey Dosovitskiy and
                  Philipp Fischer and
                  Eddy Ilg and
                  Philip H{\"{a}}usser and
                  Caner Hazirbas and
                  Vladimir Golkov and
                  Patrick van der Smagt and
                  Daniel Cremers and
                  Thomas Brox},
  title        = {FlowNet: Learning Optical Flow with Convolutional Networks},
  booktitle    = {2015 {IEEE} International Conference on Computer Vision, {ICCV} 2015,
                  Santiago, Chile, December 7-13, 2015},
  pages        = {2758--2766},
  publisher    = {{IEEE} Computer Society},
  year         = {2015},
  url          = {https://doi.org/10.1109/ICCV.2015.316},
  doi          = {10.1109/ICCV.2015.316},
  bibsource    = {dblp computer science bibliography, https://dblp.org}
}

@inproceedings{FlyingThings3D,
  author       = {Nikolaus Mayer and
                  Eddy Ilg and
                  Philip H{\"{a}}usser and
                  Philipp Fischer and
                  Daniel Cremers and
                  Alexey Dosovitskiy and
                  Thomas Brox},
  title        = {A Large Dataset to Train Convolutional Networks for Disparity, Optical
                  Flow, and Scene Flow Estimation},
  booktitle    = {2016 {IEEE} Conference on Computer Vision and Pattern Recognition,
                  {CVPR} 2016, Las Vegas, NV, USA, June 27-30, 2016},
  pages        = {4040--4048},
  publisher    = {{IEEE} Computer Society},
  year         = {2016},
  url          = {https://doi.org/10.1109/CVPR.2016.438},
  doi          = {10.1109/CVPR.2016.438},
  bibsource    = {dblp computer science bibliography, https://dblp.org}
}

@inproceedings{9341801,
  author       = {Wenshan Wang and
                  Delong Zhu and
                  Xiangwei Wang and
                  Yaoyu Hu and
                  Yuheng Qiu and
                  Chen Wang and
                  Yafei Hu and
                  Ashish Kapoor and
                  Sebastian A. Scherer},
  title        = {TartanAir: {A} Dataset to Push the Limits of Visual {SLAM}},
  booktitle    = {{IEEE/RSJ} International Conference on Intelligent Robots and Systems,
                  {IROS} 2020, Las Vegas, NV, USA, October 24, 2020 - January 24, 2021},
  pages        = {4909--4916},
  publisher    = {{IEEE}},
  year         = {2020},
  url          = {https://doi.org/10.1109/IROS45743.2020.9341801},
  doi          = {10.1109/IROS45743.2020.9341801},
  bibsource    = {dblp computer science bibliography, https://dblp.org}
}

@inproceedings{Sintel,
  author       = {Daniel J. Butler and
                  Jonas Wulff and
                  Garrett B. Stanley and
                  Michael J. Black},
  editor       = {Andrew W. Fitzgibbon and
                  Svetlana Lazebnik and
                  Pietro Perona and
                  Yoichi Sato and
                  Cordelia Schmid},
  title        = {A Naturalistic Open Source Movie for Optical Flow Evaluation},
  booktitle    = {Computer Vision - {ECCV} 2012 - 12th European Conference on Computer
                  Vision, Florence, Italy, October 7-13, 2012, Proceedings, Part {VI}},
  series       = {Lecture Notes in Computer Science},
  volume       = {7577},
  pages        = {611--625},
  publisher    = {Springer},
  year         = {2012},
  url          = {https://doi.org/10.1007/978-3-642-33783-3\_44},
  doi          = {10.1007/978-3-642-33783-3\_44},
  bibsource    = {dblp computer science bibliography, https://dblp.org}
}

@inproceedings{kitti_2012,
  author       = {Andreas Geiger and
                  Philip Lenz and
                  Raquel Urtasun},
  title        = {Are we ready for autonomous driving? The {KITTI} vision benchmark
                  suite},
  booktitle    = {2012 {IEEE} Conference on Computer Vision and Pattern Recognition,
                  Providence, RI, USA, June 16-21, 2012},
  pages        = {3354--3361},
  publisher    = {{IEEE} Computer Society},
  year         = {2012},
  url          = {https://doi.org/10.1109/CVPR.2012.6248074},
  doi          = {10.1109/CVPR.2012.6248074},
  bibsource    = {dblp computer science bibliography, https://dblp.org}
}

@misc{cabon2020virtualkitti2,
      title={Virtual KITTI 2}, 
      author={Yohann Cabon and Naila Murray and Martin Humenberger},
      year={2020},
      eprint={2001.10773},
      archivePrefix={arXiv},
      primaryClass={cs.CV},
      url={https://arxiv.org/abs/2001.10773}, 
}

@inproceedings{hd1k,
  author       = {Daniel Kondermann and
                  Rahul Nair and
                  Katrin Honauer and
                  Karsten Krispin and
                  Jonas Andrulis and
                  Alexander Brock and
                  Burkhard G{\"{u}}ssefeld and
                  Mohsen Rahimimoghaddam and
                  Sabine Hofmann and
                  Claus Brenner and
                  Bernd J{\"{a}}hne},
  title        = {The {HCI} Benchmark Suite: Stereo and Flow Ground Truth with Uncertainties
                  for Urban Autonomous Driving},
  booktitle    = {2016 {IEEE} Conference on Computer Vision and Pattern Recognition
                  Workshops, {CVPR} Workshops 2016, Las Vegas, NV, USA, June 26 - July
                  1, 2016},
  pages        = {19--28},
  publisher    = {{IEEE} Computer Society},
  year         = {2016},
  url          = {https://doi.org/10.1109/CVPRW.2016.10},
  doi          = {10.1109/CVPRW.2016.10},
  bibsource    = {dblp computer science bibliography, https://dblp.org}
}

@inproceedings{viper,
  author       = {Stephan R. Richter and
                  Zeeshan Hayder and
                  Vladlen Koltun},
  title        = {Playing for Benchmarks},
  booktitle    = {{IEEE} International Conference on Computer Vision, {ICCV} 2017, Venice,
                  Italy, October 22-29, 2017},
  pages        = {2232--2241},
  publisher    = {{IEEE} Computer Society},
  year         = {2017},
  url          = {https://doi.org/10.1109/ICCV.2017.243},
  doi          = {10.1109/ICCV.2017.243},
  bibsource    = {dblp computer science bibliography, https://dblp.org}
}

@inproceedings{kitti_2015,
  author       = {Moritz Menze and
                  Andreas Geiger},
  title        = {Object scene flow for autonomous vehicles},
  booktitle    = {{IEEE} Conference on Computer Vision and Pattern Recognition, {CVPR}
                  2015, Boston, MA, USA, June 7-12, 2015},
  pages        = {3061--3070},
  publisher    = {{IEEE} Computer Society},
  year         = {2015},
  url          = {https://doi.org/10.1109/CVPR.2015.7298925},
  doi          = {10.1109/CVPR.2015.7298925},
  bibsource    = {dblp computer science bibliography, https://dblp.org}
}

@inproceedings{middlebury,
  author       = {Simon Baker and
                  Daniel Scharstein and
                  J. P. Lewis and
                  Stefan Roth and
                  Michael J. Black and
                  Richard Szeliski},
  title        = {A Database and Evaluation Methodology for Optical Flow},
  booktitle    = {{IEEE} 11th International Conference on Computer Vision, {ICCV} 2007,
                  Rio de Janeiro, Brazil, October 14-20, 2007},
  pages        = {1--8},
  publisher    = {{IEEE} Computer Society},
  year         = {2007},
  url          = {https://doi.org/10.1109/ICCV.2007.4408903},
  doi          = {10.1109/ICCV.2007.4408903},
  bibsource    = {dblp computer science bibliography, https://dblp.org}
}

@article{humanOF,
  author       = {Anurag Ranjan and
                  David T. Hoffmann and
                  Dimitrios Tzionas and
                  Siyu Tang and
                  Javier Romero and
                  Michael J. Black},
  title        = {Learning Multi-human Optical Flow},
  journal      = {Int. J. Comput. Vis.},
  volume       = {128},
  number       = {4},
  pages        = {873--890},
  year         = {2020},
  url          = {https://doi.org/10.1007/s11263-019-01279-w},
  doi          = {10.1007/S11263-019-01279-W},
  bibsource    = {dblp computer science bibliography, https://dblp.org}
}

@inproceedings{sun2021autoflow,
  author       = {Deqing Sun and
                  Daniel Vlasic and
                  Charles Herrmann and
                  Varun Jampani and
                  Michael Krainin and
                  Huiwen Chang and
                  Ramin Zabih and
                  William T. Freeman and
                  Ce Liu},
  title        = {AutoFlow: Learning a Better Training Set for Optical Flow},
  booktitle    = {{IEEE} Conference on Computer Vision and Pattern Recognition, {CVPR}
                  2021, virtual, June 19-25, 2021},
  pages        = {10093--10102},
  publisher    = {Computer Vision Foundation / {IEEE}},
  year         = {2021},
  url          = {https://openaccess.thecvf.com/content/CVPR2021/html/Sun\_AutoFlow\_Learning\_a\_Better\_Training\_Set\_for\_Optical\_Flow\_CVPR\_2021\_paper.html},
  doi          = {10.1109/CVPR46437.2021.00996},
  bibsource    = {dblp computer science bibliography, https://dblp.org}
}

@inproceedings{vkitti,
  author       = {Adrien Gaidon and
                  Qiao Wang and
                  Yohann Cabon and
                  Eleonora Vig},
  title        = {VirtualWorlds as Proxy for Multi-object Tracking Analysis},
  booktitle    = {2016 {IEEE} Conference on Computer Vision and Pattern Recognition,
                  {CVPR} 2016, Las Vegas, NV, USA, June 27-30, 2016},
  pages        = {4340--4349},
  publisher    = {{IEEE} Computer Society},
  year         = {2016},
  url          = {https://doi.org/10.1109/CVPR.2016.470},
  doi          = {10.1109/CVPR.2016.470},
  bibsource    = {dblp computer science bibliography, https://dblp.org}
}

@inproceedings{dpvo,
  author       = {Zachary Teed and
                  Lahav Lipson and
                  Jia Deng},
  editor       = {Alice Oh and
                  Tristan Naumann and
                  Amir Globerson and
                  Kate Saenko and
                  Moritz Hardt and
                  Sergey Levine},
  title        = {Deep Patch Visual Odometry},
  booktitle    = {Advances in Neural Information Processing Systems 36: Annual Conference
                  on Neural Information Processing Systems 2023, NeurIPS 2023, New Orleans,
                  LA, USA, December 10 - 16, 2023},
  year         = {2023},
  url          = {http://papers.nips.cc/paper\_files/paper/2023/hash/7ac484b0f1a1719ad5be9aa8c8455fbb-Abstract-Conference.html},
  bibsource    = {dblp computer science bibliography, https://dblp.org}
}

@inproceedings{teed2021droid,
  author       = {Zachary Teed and
                  Jia Deng},
  editor       = {Marc'Aurelio Ranzato and
                  Alina Beygelzimer and
                  Yann N. Dauphin and
                  Percy Liang and
                  Jennifer Wortman Vaughan},
  title        = {{DROID-SLAM:} Deep Visual {SLAM} for Monocular, Stereo, and {RGB-D}
                  Cameras},
  booktitle    = {Advances in Neural Information Processing Systems 34: Annual Conference
                  on Neural Information Processing Systems 2021, NeurIPS 2021, December
                  6-14, 2021, virtual},
  pages        = {16558--16569},
  year         = {2021},
  url          = {https://proceedings.neurips.cc/paper/2021/hash/89fcd07f20b6785b92134bd6c1d0fa42-Abstract.html},
  bibsource    = {dblp computer science bibliography, https://dblp.org}
}

@inproceedings{princeton365,
  author       = {Karhan Kayan and
                  Stamatis Alexandropoulos and
                  Rishabh Jain and
                  Yiming Zuo and
                  Erich Liang and
                  Jia Deng},
  title        = {Princeton365: {A} Diverse Dataset with Accurate Camera Pose},
  booktitle    = {{IEEE/CVF} International Conference on Computer Vision, {ICCV} 2025,
                  Honolulu, HI, USA, October 19-25, 2025},
  pages        = {1--10},
  publisher    = {{IEEE}},
  year         = {2025},
  url          = {https://doi.org/10.1109/ICCV51701.2025.00717},
  doi          = {10.1109/ICCV51701.2025.00717},
  bibsource    = {dblp computer science bibliography, https://dblp.org}
}

@inproceedings{wimbauer2025anycam,
  author       = {Felix Wimbauer and
                  Weirong Chen and
                  Dominik Muhle and
                  Christian Rupprecht and
                  Daniel Cremers},
  title        = {AnyCam: Learning to Recover Camera Poses and Intrinsics from Casual
                  Videos},
  booktitle    = {{IEEE/CVF} Conference on Computer Vision and Pattern Recognition,
                  {CVPR} 2025, Nashville, TN, USA, June 11-15, 2025},
  pages        = {16717--16727},
  publisher    = {Computer Vision Foundation / {IEEE}},
  year         = {2025},
  url          = {https://openaccess.thecvf.com/content/CVPR2025/html/Wimbauer\_AnyCam\_Learning\_to\_Recover\_Camera\_Poses\_and\_Intrinsics\_from\_Casual\_CVPR\_2025\_paper.html},
  doi          = {10.1109/CVPR52734.2025.01558},
  bibsource    = {dblp computer science bibliography, https://dblp.org}
}

@inproceedings{teed2021raft3d,
  author       = {Zachary Teed and
                  Jia Deng},
  title        = {{RAFT-3D:} Scene Flow Using Rigid-Motion Embeddings},
  booktitle    = {{IEEE} Conference on Computer Vision and Pattern Recognition, {CVPR}
                  2021, virtual, June 19-25, 2021},
  pages        = {8375--8384},
  publisher    = {Computer Vision Foundation / {IEEE}},
  year         = {2021},
  url          = {https://openaccess.thecvf.com/content/CVPR2021/html/Teed\_RAFT-3D\_Scene\_Flow\_Using\_Rigid-Motion\_Embeddings\_CVPR\_2021\_paper.html},
  doi          = {10.1109/CVPR46437.2021.00827},
  bibsource    = {dblp computer science bibliography, https://dblp.org}
}

@inproceedings{raftstereo,
  author       = {Lahav Lipson and
                  Zachary Teed and
                  Jia Deng},
  title        = {RAFT-Stereo: Multilevel Recurrent Field Transforms for Stereo Matching},
  booktitle    = {International Conference on 3D Vision, 3DV 2021, London, United Kingdom,
                  December 1-3, 2021},
  pages        = {218--227},
  publisher    = {{IEEE}},
  year         = {2021},
  url          = {https://doi.org/10.1109/3DV53792.2021.00032},
  doi          = {10.1109/3DV53792.2021.00032},
  bibsource    = {dblp computer science bibliography, https://dblp.org}
}

@inproceedings{searaft,
  author       = {Yihan Wang and
                  Lahav Lipson and
                  Jia Deng},
  editor       = {Ales Leonardis and
                  Elisa Ricci and
                  Stefan Roth and
                  Olga Russakovsky and
                  Torsten Sattler and
                  G{\"{u}}l Varol},
  title        = {{SEA-RAFT:} Simple, Efficient, Accurate {RAFT} for Optical Flow},
  booktitle    = {Computer Vision - {ECCV} 2024 - 18th European Conference, Milan, Italy,
                  September 29-October 4, 2024, Proceedings, Part {VII}},
  series       = {Lecture Notes in Computer Science},
  volume       = {15065},
  pages        = {36--54},
  publisher    = {Springer},
  year         = {2024},
  url          = {https://doi.org/10.1007/978-3-031-72667-5\_3},
  doi          = {10.1007/978-3-031-72667-5\_3},
  bibsource    = {dblp computer science bibliography, https://dblp.org}
}

@inproceedings{huang2022rife,
  author       = {Zhewei Huang and
                  Tianyuan Zhang and
                  Wen Heng and
                  Boxin Shi and
                  Shuchang Zhou},
  editor       = {Shai Avidan and
                  Gabriel J. Brostow and
                  Moustapha Ciss{\'{e}} and
                  Giovanni Maria Farinella and
                  Tal Hassner},
  title        = {Real-Time Intermediate Flow Estimation for Video Frame Interpolation},
  booktitle    = {Computer Vision - {ECCV} 2022 - 17th European Conference, Tel Aviv,
                  Israel, October 23-27, 2022, Proceedings, Part {XIV}},
  series       = {Lecture Notes in Computer Science},
  volume       = {13674},
  pages        = {624--642},
  publisher    = {Springer},
  year         = {2022},
  url          = {https://doi.org/10.1007/978-3-031-19781-9\_36},
  doi          = {10.1007/978-3-031-19781-9\_36},
  bibsource    = {dblp computer science bibliography, https://dblp.org}
}

@inproceedings{zhang2022flow,
  author       = {Kaidong Zhang and
                  Jingjing Fu and
                  Dong Liu},
  editor       = {Shai Avidan and
                  Gabriel J. Brostow and
                  Moustapha Ciss{\'{e}} and
                  Giovanni Maria Farinella and
                  Tal Hassner},
  title        = {Flow-Guided Transformer for Video Inpainting},
  booktitle    = {Computer Vision - {ECCV} 2022 - 17th European Conference, Tel Aviv,
                  Israel, October 23-27, 2022, Proceedings, Part {XVIII}},
  series       = {Lecture Notes in Computer Science},
  volume       = {13678},
  pages        = {74--90},
  publisher    = {Springer},
  year         = {2022},
  url          = {https://doi.org/10.1007/978-3-031-19797-0\_5},
  doi          = {10.1007/978-3-031-19797-0\_5},
  bibsource    = {dblp computer science bibliography, https://dblp.org}
}

@inproceedings{NVDS,
  author       = {Yiran Wang and
                  Min Shi and
                  Jiaqi Li and
                  Zihao Huang and
                  Zhiguo Cao and
                  Jianming Zhang and
                  Ke Xian and
                  Guosheng Lin},
  title        = {Neural Video Depth Stabilizer},
  booktitle    = {{IEEE/CVF} International Conference on Computer Vision, {ICCV} 2023,
                  Paris, France, October 1-6, 2023},
  pages        = {9432--9442},
  publisher    = {{IEEE}},
  year         = {2023},
  url          = {https://doi.org/10.1109/ICCV51070.2023.00868},
  doi          = {10.1109/ICCV51070.2023.00868},
  bibsource    = {dblp computer science bibliography, https://dblp.org}
}

@inproceedings{mamo,
  author       = {Rajeev Yasarla and
                  Hong Cai and
                  Jisoo Jeong and
                  Yunxiao Shi and
                  Risheek Garrepalli and
                  Fatih Porikli},
  title        = {MAMo: Leveraging Memory and Attention for Monocular Video Depth Estimation},
  booktitle    = {{IEEE/CVF} International Conference on Computer Vision, {ICCV} 2023,
                  Paris, France, October 1-6, 2023},
  pages        = {8720--8730},
  publisher    = {{IEEE}},
  year         = {2023},
  url          = {https://doi.org/10.1109/ICCV51070.2023.00804},
  doi          = {10.1109/ICCV51070.2023.00804},
  bibsource    = {dblp computer science bibliography, https://dblp.org}
}

@inproceedings{infinigen2023infinite,
  author       = {Alexander Raistrick and
                  Lahav Lipson and
                  Zeyu Ma and
                  Lingjie Mei and
                  Mingzhe Wang and
                  Yiming Zuo and
                  Karhan Kayan and
                  Hongyu Wen and
                  Beining Han and
                  Yihan Wang and
                  Alejandro Newell and
                  Hei Law and
                  Ankit Goyal and
                  Kaiyu Yang and
                  Jia Deng},
  title        = {Infinite Photorealistic Worlds Using Procedural Generation},
  booktitle    = {{IEEE/CVF} Conference on Computer Vision and Pattern Recognition,
                  {CVPR} 2023, Vancouver, BC, Canada, June 17-24, 2023},
  pages        = {12630--12641},
  publisher    = {{IEEE}},
  year         = {2023},
  url          = {https://doi.org/10.1109/CVPR52729.2023.01215},
  doi          = {10.1109/CVPR52729.2023.01215},
  bibsource    = {dblp computer science bibliography, https://dblp.org}
}

@inproceedings{infinigen2024indoors,
  author       = {Alexander Raistrick and
                  Lingjie Mei and
                  Karhan Kayan and
                  David Yan and
                  Yiming Zuo and
                  Beining Han and
                  Hongyu Wen and
                  Meenal Parakh and
                  Stamatis Alexandropoulos and
                  Lahav Lipson and
                  Zeyu Ma and
                  Jia Deng},
  title        = {Infinigen Indoors: Photorealistic Indoor Scenes using Procedural Generation},
  booktitle    = {{IEEE/CVF} Conference on Computer Vision and Pattern Recognition,
                  {CVPR} 2024, Seattle, WA, USA, June 16-22, 2024},
  pages        = {21783--21794},
  publisher    = {{IEEE}},
  year         = {2024},
  url          = {https://doi.org/10.1109/CVPR52733.2024.02058},
  doi          = {10.1109/CVPR52733.2024.02058},
  bibsource    = {dblp computer science bibliography, https://dblp.org}
}

@inproceedings{Kiefhaber:2025:recover,
  author       = {Simon Kiefhaber and
                  Stefan Roth and
                  Simone Schaub{-}Meyer},
  title        = {Removing Cost Volumes from Optical Flow Estimators},
  booktitle    = {{IEEE/CVF} International Conference on Computer Vision, {ICCV} 2025,
                  Honolulu, HI, USA, October 19-25, 2025},
  pages        = {79--89},
  publisher    = {{IEEE}},
  year         = {2025},
  url          = {https://doi.org/10.1109/ICCV51701.2025.00015},
  doi          = {10.1109/ICCV51701.2025.00015},
  bibsource    = {dblp computer science bibliography, https://dblp.org}
}

@inproceedings{ffd,
  author       = {Thomas W. Sederberg and
                  Scott R. Parry},
  editor       = {David C. Evans and
                  Russell J. Athay},
  title        = {Free-form deformation of solid geometric models},
  booktitle    = {Proceedings of the 13th Annual Conference on Computer Graphics and
                  Interactive Techniques, {SIGGRAPH} 1986, Dallas, Texas, USA, August
                  18-22, 1986},
  pages        = {151--160},
  publisher    = {{ACM}},
  year         = {1986},
  url          = {https://doi.org/10.1145/15922.15903},
  doi          = {10.1145/15922.15903},
  bibsource    = {dblp computer science bibliography, https://dblp.org}
}

@article{tvl1,
  author       = {Javier S{\'{a}}nchez P{\'{e}}rez and
                  Enric Meinhardt{-}Llopis and
                  Gabriele Facciolo},
  title        = {{TV-L1} Optical Flow Estimation},
  journal      = {Image Process. Line},
  volume       = {3},
  pages        = {137--150},
  year         = {2013},
  url          = {https://doi.org/10.5201/ipol.2013.26},
  doi          = {10.5201/IPOL.2013.26},
  bibsource    = {dblp computer science bibliography, https://dblp.org}
}

@inproceedings{zach_duality_2007,
  author       = {Christopher Zach and
                  Thomas Pock and
                  Horst Bischof},
  editor       = {Fred A. Hamprecht and
                  Christoph Schn{\"{o}}rr and
                  Bernd J{\"{a}}hne},
  title        = {A Duality Based Approach for Realtime TV-\emph{L}\({}^{\mbox{1}}\)
                  Optical Flow},
  booktitle    = {Pattern Recognition, 29th {DAGM} Symposium, Heidelberg, Germany, September
                  12-14, 2007, Proceedings},
  series       = {Lecture Notes in Computer Science},
  volume       = {4713},
  pages        = {214--223},
  publisher    = {Springer},
  year         = {2007},
  url          = {https://doi.org/10.1007/978-3-540-74936-3\_22},
  doi          = {10.1007/978-3-540-74936-3\_22},
  bibsource    = {dblp computer science bibliography, https://dblp.org}
}

@article{horn_determining_1981,
  author       = {Berthold K. P. Horn and
                  Brian G. Schunck},
  title        = {Determining Optical Flow},
  journal      = {Artif. Intell.},
  volume       = {17},
  number       = {1-3},
  pages        = {185--203},
  year         = {1981},
  url          = {https://doi.org/10.1016/0004-3702(81)90024-2},
  doi          = {10.1016/0004-3702(81)90024-2},
  bibsource    = {dblp computer science bibliography, https://dblp.org}
}

@inproceedings{lucaskanade,
  author       = {Bruce D. Lucas and
                  Takeo Kanade},
  editor       = {Patrick J. Hayes},
  title        = {An Iterative Image Registration Technique with an Application to Stereo
                  Vision},
  booktitle    = {Proceedings of the 7th International Joint Conference on Artificial
                  Intelligence, {IJCAI} '81, Vancouver, BC, Canada, August 24-28, 1981},
  pages        = {674--679},
  publisher    = {William Kaufmann},
  year         = {1981},
  bibsource    = {dblp computer science bibliography, https://dblp.org}
}

@inproceedings{teed_raft_2020,
  author       = {Zachary Teed and
                  Jia Deng},
  editor       = {Andrea Vedaldi and
                  Horst Bischof and
                  Thomas Brox and
                  Jan{-}Michael Frahm},
  title        = {{RAFT:} Recurrent All-Pairs Field Transforms for Optical Flow},
  booktitle    = {Computer Vision - {ECCV} 2020 - 16th European Conference, Glasgow,
                  UK, August 23-28, 2020, Proceedings, Part {II}},
  series       = {Lecture Notes in Computer Science},
  volume       = {12347},
  pages        = {402--419},
  publisher    = {Springer},
  year         = {2020},
  url          = {https://doi.org/10.1007/978-3-030-58536-5\_24},
  doi          = {10.1007/978-3-030-58536-5\_24},
  bibsource    = {dblp computer science bibliography, https://dblp.org}
}

@misc{wang2025waft,
      title={WAFT: Warping-Alone Field Transforms for Optical Flow}, 
      author={Yihan Wang and Jia Deng},
      year={2026},
      eprint={2506.21526},
      archivePrefix={arXiv},
      primaryClass={cs.CV},
      url={https://arxiv.org/abs/2506.21526}, 
}

@inproceedings{10376633,
  author       = {Changxing Deng and
                  Ao Luo and
                  Haibin Huang and
                  Shaodan Ma and
                  Jiangyu Liu and
                  Shuaicheng Liu},
  title        = {Explicit Motion Disentangling for Efficient Optical Flow Estimation},
  booktitle    = {{IEEE/CVF} International Conference on Computer Vision, {ICCV} 2023,
                  Paris, France, October 1-6, 2023},
  pages        = {9487--9496},
  publisher    = {{IEEE}},
  year         = {2023},
  url          = {https://doi.org/10.1109/ICCV51070.2023.00873},
  doi          = {10.1109/ICCV51070.2023.00873},
  bibsource    = {dblp computer science bibliography, https://dblp.org}
}

@inproceedings{jahedi2024ccmr,
  author       = {Azin Jahedi and
                  Maximilian Luz and
                  Marc Rivinius and
                  Andr{\'{e}}s Bruhn},
  title        = {{CCMR:} High Resolution Optical Flow Estimation via Coarse-to-Fine
                  Context-Guided Motion Reasoning},
  booktitle    = {{IEEE/CVF} Winter Conference on Applications of Computer Vision, {WACV}
                  2024, Waikoloa, HI, USA, January 3-8, 2024},
  pages        = {6885--6894},
  publisher    = {{IEEE}},
  year         = {2024},
  url          = {https://doi.org/10.1109/WACV57701.2024.00675},
  doi          = {10.1109/WACV57701.2024.00675},
  bibsource    = {dblp computer science bibliography, https://dblp.org}
}

@article{jahedi_ms-raft_2024,
  author       = {Azin Jahedi and
                  Maximilian Luz and
                  Marc Rivinius and
                  Lukas Mehl and
                  Andr{\'{e}}s Bruhn},
  title        = {{MS-RAFT+:} High Resolution Multi-Scale {RAFT}},
  journal      = {Int. J. Comput. Vis.},
  volume       = {132},
  number       = {5},
  pages        = {1835--1856},
  year         = {2024},
  url          = {https://doi.org/10.1007/s11263-023-01930-7},
  doi          = {10.1007/S11263-023-01930-7},
  bibsource    = {dblp computer science bibliography, https://dblp.org}
}

@inproceedings{ilg_flownet_2016,
  author       = {Eddy Ilg and
                  Nikolaus Mayer and
                  Tonmoy Saikia and
                  Margret Keuper and
                  Alexey Dosovitskiy and
                  Thomas Brox},
  title        = {FlowNet 2.0: Evolution of Optical Flow Estimation with Deep Networks},
  booktitle    = {2017 {IEEE} Conference on Computer Vision and Pattern Recognition,
                  {CVPR} 2017, Honolulu, HI, USA, July 21-26, 2017},
  pages        = {1647--1655},
  publisher    = {{IEEE} Computer Society},
  year         = {2017},
  url          = {https://doi.org/10.1109/CVPR.2017.179},
  doi          = {10.1109/CVPR.2017.179},
  bibsource    = {dblp computer science bibliography, https://dblp.org}
}

@inproceedings{hui18liteflownet,
  author       = {Tak{-}Wai Hui and
                  Xiaoou Tang and
                  Chen Change Loy},
  title        = {LiteFlowNet: {A} Lightweight Convolutional Neural Network for Optical
                  Flow Estimation},
  booktitle    = {2018 {IEEE} Conference on Computer Vision and Pattern Recognition,
                  {CVPR} 2018, Salt Lake City, UT, USA, June 18-22, 2018},
  pages        = {8981--8989},
  publisher    = {Computer Vision Foundation / {IEEE} Computer Society},
  year         = {2018},
  url          = {http://openaccess.thecvf.com/content\_cvpr\_2018/html/Hui\_LiteFlowNet\_A\_Lightweight\_CVPR\_2018\_paper.html},
  doi          = {10.1109/CVPR.2018.00936},
  bibsource    = {dblp computer science bibliography, https://dblp.org}
}

@inproceedings{Leroy2023WinWinTH,
  author       = {Vincent Leroy and
                  J{\'{e}}r{\^{o}}me Revaud and
                  Thomas Lucas and
                  Philippe Weinzaepfel},
  title        = {Win-Win: Training High-Resolution Vision Transformers from Two Windows},
  booktitle    = {The Twelfth International Conference on Learning Representations,
                  {ICLR} 2024, Vienna, Austria, May 7-11, 2024},
  publisher    = {OpenReview.net},
  year         = {2024},
  url          = {https://openreview.net/forum?id=N23A4ybMJr},
  bibsource    = {dblp computer science bibliography, https://dblp.org}
}

@inproceedings{10.5555/3666122.3667835,
  author       = {Saurabh Saxena and
                  Charles Herrmann and
                  Junhwa Hur and
                  Abhishek Kar and
                  Mohammad Norouzi and
                  Deqing Sun and
                  David J. Fleet},
  editor       = {Alice Oh and
                  Tristan Naumann and
                  Amir Globerson and
                  Kate Saenko and
                  Moritz Hardt and
                  Sergey Levine},
  title        = {The Surprising Effectiveness of Diffusion Models for Optical Flow
                  and Monocular Depth Estimation},
  booktitle    = {Advances in Neural Information Processing Systems 36: Annual Conference
                  on Neural Information Processing Systems 2023, NeurIPS 2023, New Orleans,
                  LA, USA, December 10 - 16, 2023},
  year         = {2023},
  url          = {http://papers.nips.cc/paper\_files/paper/2023/hash/7c119415672ae2186e17d492e1d5da2f-Abstract-Conference.html},
  bibsource    = {dblp computer science bibliography, https://dblp.org}
}

@inproceedings{Luo2023GAFlowIG,
  author       = {Ao Luo and
                  Fan Yang and
                  Xin Li and
                  Lang Nie and
                  Chunyu Lin and
                  Haoqiang Fan and
                  Shuaicheng Liu},
  title        = {GAFlow: Incorporating Gaussian Attention into Optical Flow},
  booktitle    = {{IEEE/CVF} International Conference on Computer Vision, {ICCV} 2023,
                  Paris, France, October 1-6, 2023},
  pages        = {9608--9617},
  publisher    = {{IEEE}},
  year         = {2023},
  url          = {https://doi.org/10.1109/ICCV51070.2023.00884},
  doi          = {10.1109/ICCV51070.2023.00884},
  bibsource    = {dblp computer science bibliography, https://dblp.org}
}

@inproceedings{shi2023flowformer++,
  author       = {Xiaoyu Shi and
                  Zhaoyang Huang and
                  Dasong Li and
                  Manyuan Zhang and
                  Ka Chun Cheung and
                  Simon See and
                  Hongwei Qin and
                  Jifeng Dai and
                  Hongsheng Li},
  title        = {FlowFormer++: Masked Cost Volume Autoencoding for Pretraining Optical
                  Flow Estimation},
  booktitle    = {{IEEE/CVF} Conference on Computer Vision and Pattern Recognition,
                  {CVPR} 2023, Vancouver, BC, Canada, June 17-24, 2023},
  pages        = {1599--1610},
  publisher    = {{IEEE}},
  year         = {2023},
  url          = {https://doi.org/10.1109/CVPR52729.2023.00160},
  doi          = {10.1109/CVPR52729.2023.00160},
  bibsource    = {dblp computer science bibliography, https://dblp.org}
}

@inproceedings{craft,
  author       = {Xiuchao Sui and
                  Shaohua Li and
                  Xue Geng and
                  Yan Wu and
                  Xinxing Xu and
                  Yong Liu and
                  Rick Siow Mong Goh and
                  Hongyuan Zhu},
  title        = {{CRAFT:} Cross-Attentional Flow Transformer for Robust Optical Flow},
  booktitle    = {{IEEE/CVF} Conference on Computer Vision and Pattern Recognition,
                  {CVPR} 2022, New Orleans, LA, USA, June 18-24, 2022},
  pages        = {17581--17590},
  publisher    = {{IEEE}},
  year         = {2022},
  url          = {https://doi.org/10.1109/CVPR52688.2022.01708},
  doi          = {10.1109/CVPR52688.2022.01708},
  bibsource    = {dblp computer science bibliography, https://dblp.org}
}

@inproceedings{Sun2018PWC-Net,
  author       = {Deqing Sun and
                  Xiaodong Yang and
                  Ming{-}Yu Liu and
                  Jan Kautz},
  title        = {PWC-Net: CNNs for Optical Flow Using Pyramid, Warping, and Cost Volume},
  booktitle    = {2018 {IEEE} Conference on Computer Vision and Pattern Recognition,
                  {CVPR} 2018, Salt Lake City, UT, USA, June 18-22, 2018},
  pages        = {8934--8943},
  publisher    = {Computer Vision Foundation / {IEEE} Computer Society},
  year         = {2018},
  url          = {http://openaccess.thecvf.com/content\_cvpr\_2018/html/Sun\_PWC-Net\_CNNs\_for\_CVPR\_2018\_paper.html},
  doi          = {10.1109/CVPR.2018.00931},
  bibsource    = {dblp computer science bibliography, https://dblp.org}
}

@inproceedings{xu2022gmflow,
  author       = {Haofei Xu and
                  Jing Zhang and
                  Jianfei Cai and
                  Hamid Rezatofighi and
                  Dacheng Tao},
  title        = {GMFlow: Learning Optical Flow via Global Matching},
  booktitle    = {{IEEE/CVF} Conference on Computer Vision and Pattern Recognition,
                  {CVPR} 2022, New Orleans, LA, USA, June 18-24, 2022},
  pages        = {8111--8120},
  publisher    = {{IEEE}},
  year         = {2022},
  url          = {https://doi.org/10.1109/CVPR52688.2022.00795},
  doi          = {10.1109/CVPR52688.2022.00795},
  bibsource    = {dblp computer science bibliography, https://dblp.org}
}

@article{10.1145/1015706.1015736,
  author       = {Robert W. Sumner and
                  Jovan Popovic},
  title        = {Deformation transfer for triangle meshes},
  journal      = {{ACM} Trans. Graph.},
  volume       = {23},
  number       = {3},
  pages        = {399--405},
  year         = {2004},
  url          = {https://doi.org/10.1145/1015706.1015736},
  doi          = {10.1145/1015706.1015736},
  bibsource    = {dblp computer science bibliography, https://dblp.org}
}

@inproceedings{ARAP_modeling:2007,
  author       = {Olga Sorkine and
                  Marc Alexa},
  editor       = {Alexander G. Belyaev and
                  Michael Garland},
  title        = {As-rigid-as-possible surface modeling},
  booktitle    = {Proceedings of the Fifth Eurographics Symposium on Geometry Processing,
                  Barcelona, Spain, July 4-6, 2007},
  series       = {{ACM} International Conference Proceeding Series},
  volume       = {257},
  pages        = {109--116},
  publisher    = {Eurographics Association},
  year         = {2007},
  url          = {https://doi.org/10.2312/SGP/SGP07/109-116},
  doi          = {10.2312/SGP/SGP07/109-116},
  bibsource    = {dblp computer science bibliography, https://dblp.org}
}

@inproceedings{Butler:ECCV:2012,
  author       = {Daniel J. Butler and
                  Jonas Wulff and
                  Garrett B. Stanley and
                  Michael J. Black},
  editor       = {Andrew W. Fitzgibbon and
                  Svetlana Lazebnik and
                  Pietro Perona and
                  Yoichi Sato and
                  Cordelia Schmid},
  title        = {A Naturalistic Open Source Movie for Optical Flow Evaluation},
  booktitle    = {Computer Vision - {ECCV} 2012 - 12th European Conference on Computer
                  Vision, Florence, Italy, October 7-13, 2012, Proceedings, Part {VI}},
  series       = {Lecture Notes in Computer Science},
  volume       = {7577},
  pages        = {611--625},
  publisher    = {Springer},
  year         = {2012},
  url          = {https://doi.org/10.1007/978-3-642-33783-3\_44},
  doi          = {10.1007/978-3-642-33783-3\_44},
  bibsource    = {dblp computer science bibliography, https://dblp.org}
}

@inproceedings{spacetime_constraints,
  author       = {Andrew P. Witkin and
                  Michael Kass},
  editor       = {Richard J. Beach},
  title        = {Spacetime constraints},
  booktitle    = {Proceedings of the 15th Annual Conference on Computer Graphics and
                  Interactive Techniques, {SIGGRAPH} 1988, Atlanta, Georgia, USA, August
                  1-5, 1988},
  pages        = {159--168},
  publisher    = {{ACM}},
  year         = {1988},
  url          = {https://doi.org/10.1145/54852.378507},
  doi          = {10.1145/54852.378507},
  bibsource    = {dblp computer science bibliography, https://dblp.org}
}

@article{dnurbs,
  author       = {Demetri Terzopoulos and
                  Hong Qin},
  title        = {Dynamic {NURBS} with geometric constraints for interactive sculpting},
  journal      = {{ACM} Trans. Graph.},
  volume       = {13},
  number       = {2},
  pages        = {103--136},
  year         = {1994},
  url          = {https://doi.org/10.1145/176579.176580},
  doi          = {10.1145/176579.176580},
  bibsource    = {dblp computer science bibliography, https://dblp.org}
}

@article{qin_triangular_1997,
  author       = {Hong Qin and
                  Demetri Terzopoulos},
  title        = {Triangular {NURBS} and their dynamic generalizations},
  journal      = {Comput. Aided Geom. Des.},
  volume       = {14},
  number       = {4},
  pages        = {325--347},
  year         = {1997},
  url          = {https://doi.org/10.1016/S0167-8396(96)00062-3},
  doi          = {10.1016/S0167-8396(96)00062-3},
  bibsource    = {dblp computer science bibliography, https://dblp.org}
}

@misc{blender,
  title = {Blender},
  howpublished = {\url{https://blender.org}},
}

@article{karaman_sampling-based_2011,
  author       = {Sertac Karaman and
                  Emilio Frazzoli},
  title        = {Sampling-based algorithms for optimal motion planning},
  journal      = {Int. J. Robotics Res.},
  volume       = {30},
  number       = {7},
  pages        = {846--894},
  year         = {2011},
  url          = {https://doi.org/10.1177/0278364911406761},
  doi          = {10.1177/0278364911406761},
  bibsource    = {dblp computer science bibliography, https://dblp.org}
}

@inproceedings{bozic2020deepdeform,
  author       = {Aljaz Bozic and
                  Michael Zollh{\"{o}}fer and
                  Christian Theobalt and
                  Matthias Nie{\ss}ner},
  title        = {DeepDeform: Learning Non-Rigid {RGB-D} Reconstruction With Semi-Supervised
                  Data},
  booktitle    = {2020 {IEEE/CVF} Conference on Computer Vision and Pattern Recognition,
                  {CVPR} 2020, Seattle, WA, USA, June 13-19, 2020},
  pages        = {7000--7010},
  publisher    = {Computer Vision Foundation / {IEEE}},
  year         = {2020},
  url          = {https://openaccess.thecvf.com/content\_CVPR\_2020/html/Bozic\_DeepDeform\_Learning\_Non-Rigid\_RGB-D\_Reconstruction\_With\_Semi-Supervised\_Data\_CVPR\_2020\_paper.html},
  doi          = {10.1109/CVPR42600.2020.00703},
  bibsource    = {dblp computer science bibliography, https://dblp.org}
}

@inproceedings{dtd,
  author       = {Mircea Cimpoi and
                  Subhransu Maji and
                  Iasonas Kokkinos and
                  Sammy Mohamed and
                  Andrea Vedaldi},
  title        = {Describing Textures in the Wild},
  booktitle    = {2014 {IEEE} Conference on Computer Vision and Pattern Recognition,
                  {CVPR} 2014, Columbus, OH, USA, June 23-28, 2014},
  pages        = {3606--3613},
  publisher    = {{IEEE} Computer Society},
  year         = {2014},
  url          = {https://doi.org/10.1109/CVPR.2014.461},
  doi          = {10.1109/CVPR.2014.461},
  bibsource    = {dblp computer science bibliography, https://dblp.org}
}

@book{rudinprinciples,
  title={Principles of Mathematical Analysis},
  author={Rudin, Walter},
  year={1953},
  publisher={McGraw-Hill}
}

@misc{ma2026simpleprocfullyproceduralsynthetic,
      title={SimpleProc: Fully Procedural Synthetic Data from Simple Rules for Multi-View Stereo}, 
      author={Zeyu Ma and Alexander Raistrick and Jia Deng},
      year={2026},
      eprint={2604.04925},
      archivePrefix={arXiv},
      primaryClass={cs.CV},
      url={https://arxiv.org/abs/2604.04925}, 
}

@misc{procfunc,
      title={ProcFunc: Function-Oriented Abstractions for Procedural 3D Generation in Python}, 
      author={Alexander Raistrick and Karhan Kayan and Jack Nugent and David Yan and Lingjie Mei and Meenal Parakh and Hongyu Wen and Dylan Li and Yiming Zuo and Erich Liang and Jia Deng},
      year={2026},
      eprint={2604.26943},
      archivePrefix={arXiv},
      primaryClass={cs.CV},
      url={https://arxiv.org/abs/2604.26943}, 
}

@misc{polyhaven,
    title = {Poly Haven},
    howpublished = {\url{https://polyhaven.com/}},
}
}

\clearpage
\setcounter{section}{0}
\renewcommand{\thesection}{\Alph{section}}

\phantomsection
\addcontentsline{toc}{section}{Appendix}
\section*{Appendix}
\label{sec:appendix}

\appendix
\section{Proof of the SPD Approximation Theorems}
\label{supp:proof_spd}
In \cref{theorem1}, we stated that \method can approximate any physically plausible deformation arbitrarily well, and thus can be thought of as a generalization of physically plausible deformations. In this section, we give a proof of this theorem and discuss its assumptions.

Our strategy will be to prove that any continuous function $f: \mathbf{K} \to \mathbb{R}^3$ can be approximated by \method, where $\mathbf{K} = I_1 \times I_2 \times I_3 \times I_4$ is a product of closed intervals in $\mathbb{R}^4$. Note that this is a necessary, but not sufficient condition for most types of physically-realistic deformations. For instance, a continuous function can shrink the volume of an object to zero, which is not possible with physically realistic deformations. Moreover, physically-realistic deformations are subject to Newton's laws, but the set of continuous functions are not. However, this is not an issue for our result because if any physically-realistic deformation is necessarily a continuous function $f: \mathbf{K} \to \mathbb{R}^3$ and SPD can approximate any continuous function, then SPD can approximate any physically-realistic deformation.

To see the necessity, first note that the domain of physically-plausible functions can be formulated as a product of closed intervals $\mathbf{K} = I_x \times I_y \times I_z \times I_t$. The reason is that any physical object is spatially-finite and can be embedded in a finite box. Furthermore, we are interested in deformations that last a finite amount of time and do not contain ``skips,'' which can be thought of as being defined on a closed interval. Then, what a deformation $f: \mathbf{K} \to \mathbb{R}^3$ means is that we place the object in a box $I_x \times I_y \times I_z$ at $t=0$ and the point $\mathbf{X} \in \mathbb{R}^3$ on the object maps (i.e. deforms) to the point $f(\mathbf{X},t) \in \mathbb{R}^3$ at time $t$.  

Secondly, spatial continuity is necessary for the types of deformations we are interested in. Suppose $f_t(\mathbf{X}) = f(\mathbf{X}, t)$ is discontinuous at point $\mathbf{X}_0$. Then, there exists $\varepsilon > 0$ such that for all $\delta > 0$, there exists an $\mathbf{X}$ such that $||\mathbf{X} - \mathbf{X}_0||_2 < \delta$, but $||f_t(\mathbf{X}) - f_t(\mathbf{X}_0)||_2 > \varepsilon$. This corresponds to a tearing at $\mathbf{X}_0$, which we assume that the physically-realistic deformation does not have. Note that topology-preserving physically-realistic deformations do not have tearing, since by definition topology-preserving means that $f_t(\mathbf{X})$ is a homeomorphism, i.e. a continuous bijection with continuous inverse. 

Thirdly, temporal continuity is necessary for physically-plausible deformations since $f_\mathbf{X}(t) = f(\mathbf{X}, t)$ being discontinuous would mean that point $\mathbf{X}$ teleports in space at the time of discontinuity, which is impossible because it would imply infinite velocity, and thus infinite energy. 

Given these assumptions, we will now prove \cref{theorem1}. We will need the following well-known theorem from analysis:  

\begin{theorem*}[\textbf{Stone-Weierstrass Approximation Theorem}]
    Let $\mathcal{A}$ be an algebra of real continuous functions on a compact set $\mathbf{K}$. If $\mathcal{A}$ separates points on $\mathbf{K}$ and if $\mathcal{A}$ vanishes at no point of $\mathbf{K}$, then the uniform closure of $\mathcal{A}$ consists of all real continuous functions on $\mathbf{K}$ ~\citep{rudinprinciples}. 
\end{theorem*}

\noindent The Stone-Weierstrass Approximation Theorem has the following corollary:

\begin{corollary*}
    Let $\mathbf{K}$ be a compact set and let $g : \mathbf{K} \to \mathbb{R}$ be a continuous function on $\mathbf{K}$. Then for any $\varepsilon > 0$, there exists a polynomial $P$ such that $\|g - P\|_\infty < \varepsilon$. 
\end{corollary*}

\noindent Now we restate our theorem more formally. 

\begin{thm1restated}
\label{theorem1_supp}
Let $\mathbf{K} = I_x \times I_y \times I_z \times I_t$ be a product of closed intervals in $\mathbb{R}^4$. Given any continuous function $f: \mathbf{K} \to \mathbb{R}^3$ and any $\varepsilon > 0$, there exists an SPD
$\mathbf{S} : \mathbf{K} \to \mathbb{R}^3$
such that $\|f - S\|_\infty < \varepsilon$ holds.
\end{thm1restated}
\begin{proof}
Let $\varepsilon > 0$. Since $f(\mathbf{X}, t) = \allowbreak(f_1(\mathbf{X},   t), \allowbreak f_2(\mathbf{X}, t), \allowbreak f_3(\mathbf{X}, t))$ is continuous, $f_i$ is continuous for each $i \in \{1,2,3\}$. Furthermore, Heine-Borel theorem implies that $\mathbf{K}$ is compact. Therefore, the Stone–Weierstrass approximation theorem implies that polynomials uniformly approximate each component $f_i$. That is, there is a polynomial $P_i$ such that $\norm{f_i - P_i}_\infty < \varepsilon/\sqrt3$. Define $P = (P_1, P_2, P_3)$. Now, we get 
\begin{equation}
    \label{poly_approx}
\begin{aligned}
    \norm{f - P}_\infty &= \sup_x \norm{f(x)-P(x)}_2 \\
    &= \sup_x \sqrt{\sum_i |f_i(x)-P_i(x)|^2} \\
    &\leq \sup_x \sqrt{\sum_i \norm{f_i - P_i}^2_\infty} \\ 
&< \sqrt{\sum_i \varepsilon^2/3} \\ 
&= \varepsilon
\end{aligned}
\end{equation}

Therefore, we can approximate $f$ arbitrarily well with a multivariate polynomial. Thus, the space of polynomials is dense with respect to the uniform norm in the space of physically plausible functions. At a high level, the result follows because the following hierarchy holds: Polynomials $\subset$ B-Splines $\subset$ NURBS. And if a set is dense in another space, a superset of that set is also dense in that space. 

More precisely, we need to show that the polynomial $P$ can be written as an SPD. Write each $P_i$ in the same B-Spline basis as 
\begin{equation}
    P_i(x,y,z,t) = \sum_{jkls} w^i_{jkls}N_j(x)N_k(y)N_l(z)N_s(t)
\end{equation}
Then, we can write 
\begin{align}
\label{poly_in_basis}
    &P(x) = \Bigg (\sum_{jkls} w^1_{jkls}B_{jkls}(x,y,z,t),\notag\\ &\sum_{jkls} w^2_{jkls}B_{jkls}(x,y,z,t),\notag\\ &\sum_{jkls} w^3_{jkls}B_{jkls}(x,y,z,t) \Bigg) \\
    &= \sum_{jkls} \mathbf{W}_{jkls} B_{jkls}(x,y,z,t)
\end{align}

\noindent where $\mathbf{W}_{jkls} = (w^1_{jkls}, w^2_{jkls}, w^3_{jkls})$, and $$B_{jkls}(x,y,z,t) := N_j(x)N_k(y)N_l(z)N_s(t).$$ 
Now, note the similarity between our formulation of SPD in \cref{eq:ffd-4d-basis} and this formulation. Thus, we define the following SPD with weights taken to be equal to 1:
\begin{equation}
\label{spd_formula}
\mathbf{S}(x,y,z,t)
:=
\sum_{jkls}
R_{jkls}(x,y,z,t)\,\,
\mathbf{W}_{jkls},
\end{equation}
Where we took $\mathbf{W}_{jkls}$ to be our control points and 
\begin{equation}
\label{rational_basis}
R_{jkls}(x,y,z,t) = \frac{N_{j}(x)\,N_{k}(y)\,N_{l}(z)N_{s}(t)}
{\sum_{jkls}
N_j(x)N_k(y)N_l(z)N_s(t)}
\end{equation}

\noindent to be our rational basis functions. Now, observe that the denominator of the rational basis function equals 1 since the weights are 1: 
\begin{equation}
\begin{gathered}
    \sum_{jkls} N_j(x)N_k(y)N_l(z)N_s(t)\\
    = \underbrace{\sum_{j} N_j(x)}_{=1}\underbrace{\sum_{k}N_k(y)}_{=1}
    \underbrace{\sum_{l}N_l(z)}_{=1}\underbrace{\sum_{s}N_s(t)}_{=1} \\
    = 1,
\end{gathered}
\label{sum_1}
\end{equation}

\noindent which follows from the fact that B-Spline bases constitute partitions of unity. Substituting \cref{sum_1} into \cref{rational_basis} and \cref{spd_formula}, we see that our SPD is equal to the polynomial $P(x,y,z,t)$ in the B-Spline basis form given in \cref{poly_in_basis}:
\begin{align}
    \mathbf{S}(x,y,z,t) &= \sum_{jkls} N_{j}(x)\,N_{k}(y)\,N_{l}(z)N_{s}(t)
\mathbf{W}_{jkls} \\
&= P(x,y,z,t)
\end{align}
Thus, substituting $\mathbf{S}(x,y,z,t)$ into the polynomial approximation we proved in \cref{poly_approx}, we get 
\begin{equation}
    \norm{f - \mathbf{S}}_\infty < \varepsilon
\end{equation}
which means that there is an SPD deformation that is within $\varepsilon$ of $f$. 
\end{proof}

\cref{theorem1_supp} shows that \method can approximate physically plausible functions that do not contain tearing arbitrarily well. We now present a second theorem which shows that \method can approximate physically plausible functions that do contain tearing as long as 1) The function is continuous almost everywhere. 2) The function is bounded. 

The second condition is always the case for physically plausible deformations. The first condition is the case when, for example, an object is torn along a finite number of planes like cutting food with a knife. 

\begin{thm2restated}
    Let $\mathbf{K} = I_x \times I_y \times I_z \times I_t$ be a product of closed intervals in $\mathbb{R}^4$ and $1 \leq p < \infty$. Suppose $f: \mathbf{K} \to \mathbb{R}^3$ is bounded and continuous almost everywhere. Then, for any $\varepsilon > 0$, there exists an \method
$S : \mathbf{K} \to \mathbb{R}^3$
such that $\|f - S\|_p < \varepsilon$ holds.
\end{thm2restated}

\begin{figure*}[!t]
  \centering
  \setlength{\tabcolsep}{1pt}     
  \renewcommand{\arraystretch}{0} 

  \begin{tabular}{cccc}
    \includegraphics[width=0.24\textwidth]{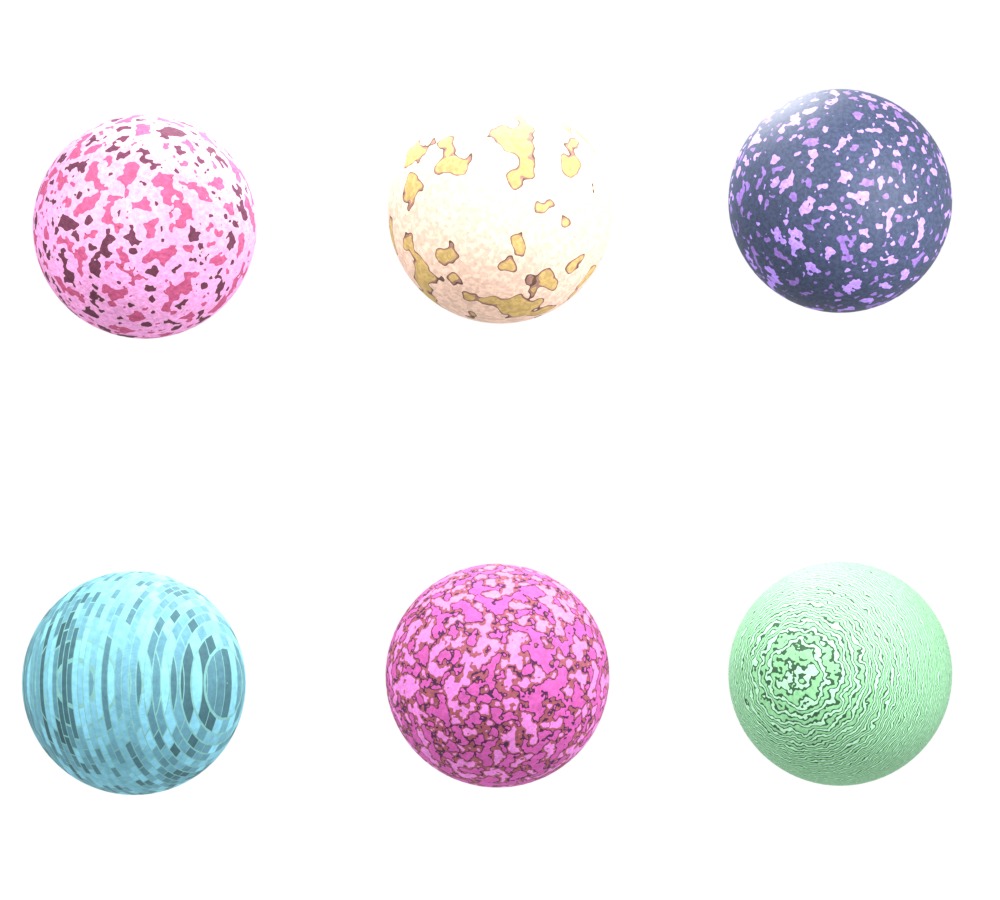} &
    \includegraphics[width=0.24\textwidth]{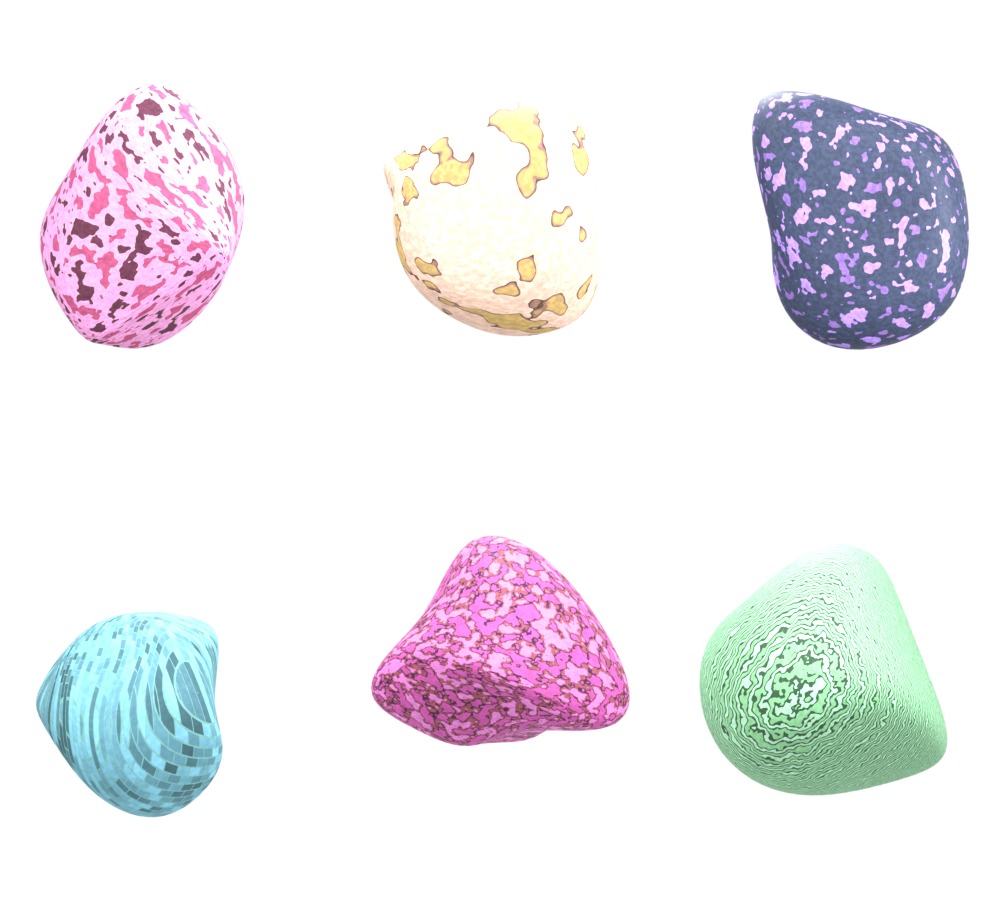} &
    \includegraphics[width=0.24\textwidth]{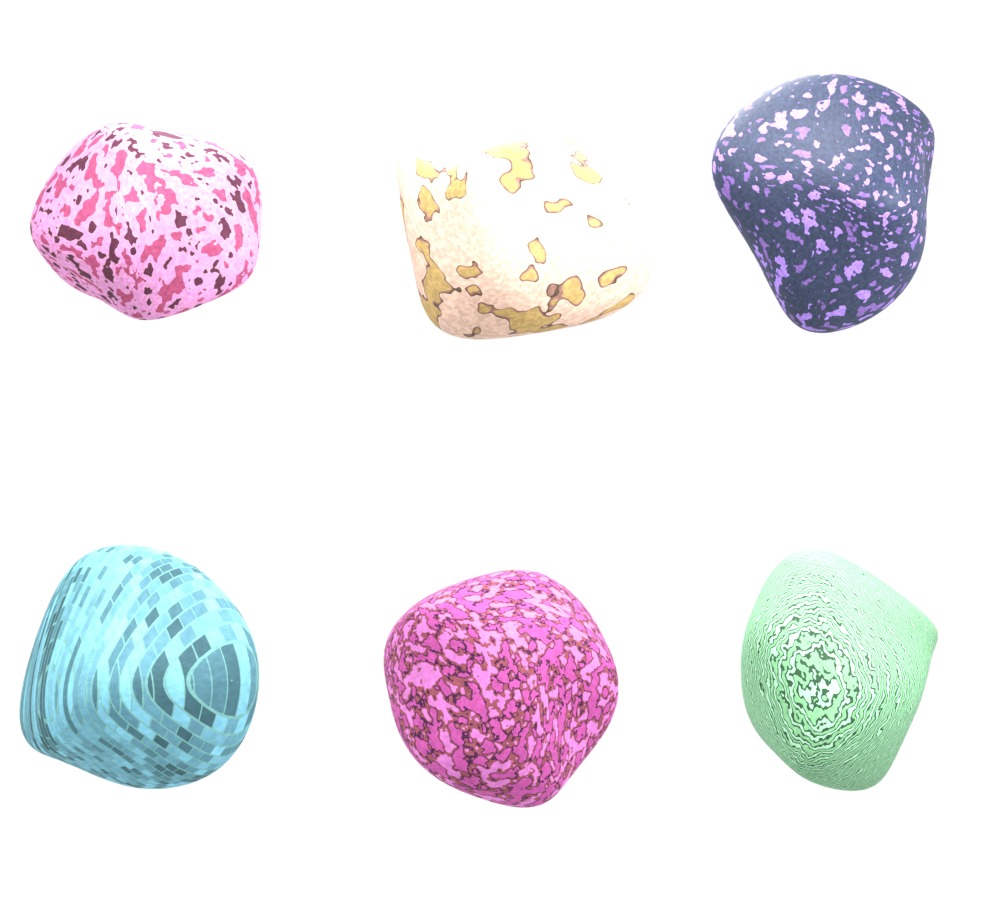} &
    \includegraphics[width=0.24\textwidth]{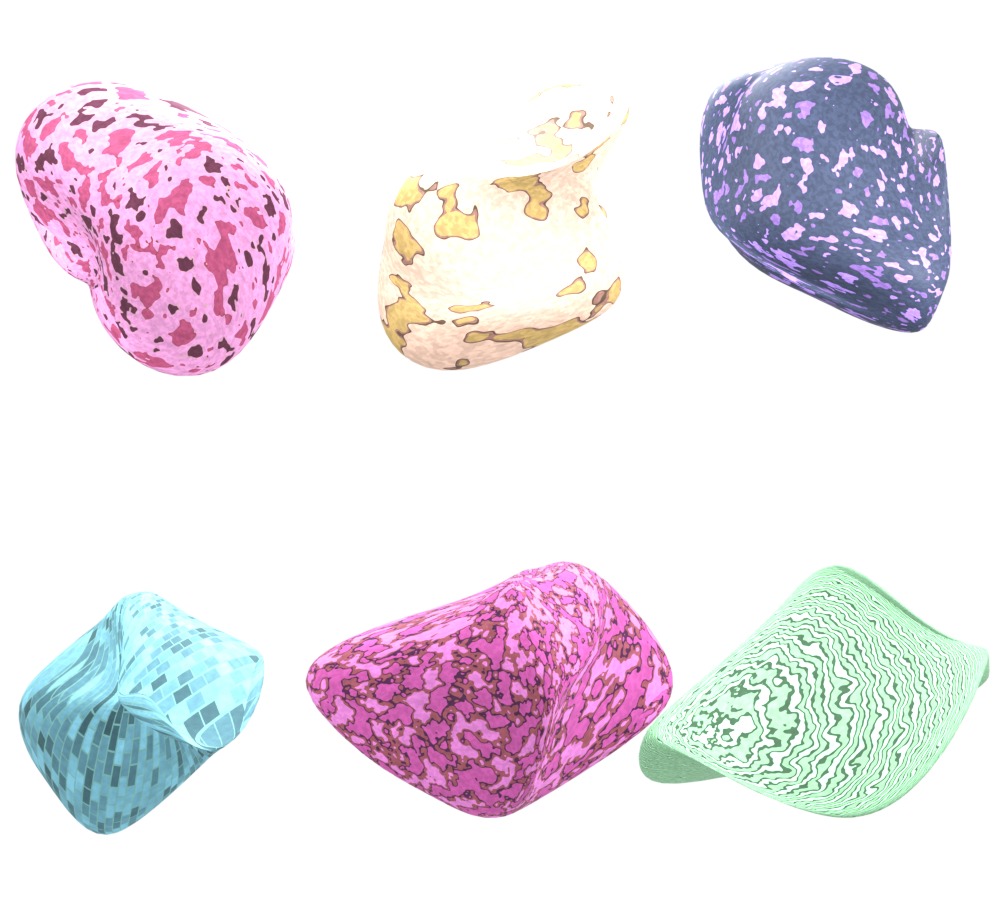} \\
  \end{tabular}

  \caption{The textures of the objects stay consistent across time as the mesh is deformed by \method. We modify the textures of SimpleProc~\citep{ma2026simpleprocfullyproceduralsynthetic}-style patterns to ensure this is the case. }
  \label{fig:texture}
\end{figure*}

\begin{proof}
    Let $\varepsilon > 0$. Since $f$ is almost everywhere continuous, it is a measurable function. Since $\mathbf{K}$ is a compact subset of $\mathbb{R}^4$, it has finite measure. It is a standard result in measure theory that a measurable and bounded function defined on a finite measure space is in $\mathcal{L}^p$. Therefore, we have $f \in \mathcal{L}^p(\mathbf{K}, \mathbb{R}^3)$. Another standard result in real analysis is that the set of continuous functions forms a dense subset in $\mathcal{L}^p(\mathbf{K}, \mathbb{R}^3)$. Then, $f \in \mathcal{L}^p(\mathbf{K}, \mathbb{R}^3)$ implies that we can find a continuous function $g$ that is arbitrarily close to $f$, in particular
    \begin{equation}
    \label{eq:fg_close}
        \norm{f - g}_p < \frac{\varepsilon}{2}.
    \end{equation}
    Since $g$ is a continuous function on a compact set, it satisfies the assumptions of \cref{theorem1}. Hence, we can find $S \in \mathrm{SPD}$ that is arbitrarily close to $g$ in the sup-norm, in particular: 
    \begin{equation}
    \label{eq:gs_close}
        \norm{g - S}_\infty < \frac{\varepsilon}{2\mu(\mathbf{K})^{1/p}}.
    \end{equation}
    We can also bound the $\mathcal{L}^p$ distance between $g$ and $S$ with their sup-distance:
    \begin{equation}
    \label{eq:lp_sup}
        \begin{aligned}
            \norm{g - S}_p &= \left( \int_{\mathbf{K}} |g-S|^p d\mu \right)^{1/p} \\
            &\leq \left( \int_{\mathbf{K}} \norm{g-S}_\infty^p d\mu \right)^{1/p} \\
            &= \left( \norm{g-S}_\infty^p \int_{\mathbf{K}} d\mu \right)^{1/p} \\
            &= \norm{g-S}_\infty \mu(\mathbf{K})^{1/p}
        \end{aligned}
    \end{equation}
    Using the triangle inequality and the inequalities \cref{eq:fg_close}, \cref{eq:gs_close}, \cref{eq:lp_sup} we get, 
    \begin{equation}
        \begin{aligned}
            \norm{f-S}_p &\leq \norm{f-g}_p + \norm{g-S}_p \\
            &< \frac{\varepsilon}{2} + \norm{g-S}_\infty \mu(\mathbf{K})^{1/p} \\
            &\leq \frac{\varepsilon}{2} + \frac{\varepsilon}{2} \\
            &= \varepsilon
        \end{aligned}
    \end{equation}
    which means that there is an SPD arbitrarily close to $f$ in the $\mathcal{L}^p$ norm. 
\end{proof}

\section{More Details about the Dataset}
\label{supp:more_details}

\projectname consists of 72 scenes, each with 100 frames per scene, having in a total of \datasetsize pairs. Some extra dataset statistics can be seen in Table \ref{tab:statistics}. Note that although the median optical flow is around 33 for valid pixels, the average optical flow is around 56, which means that the distribution of motion has high variation across the scenes, providing an appropriately challenging setting for optical flow methods. 

\begin{table}[H]
    \centering
    \caption{Dataset statistics for \projectname.}
    \label{tab:statistics}
    \small
    \begin{tabular}{l c}
        \hline
        \textbf{Category} & \textbf{Number} \\
        \hline
        Number of image pairs & \datasetsize \\
        Avg number of deformed objects per scene & 36 \\
        Frames per scene & 100 \\
        Total number of scenes & 72 \\
        Avg optical flow per scene (all) & 58.18
         \\
        Median optical flow per scene (all) &33.39  \\
        Avg optical flow per scene (valid) & 55.50
         \\
        Median optical flow per scene (valid) &33.30  \\
        \hline
    \end{tabular}
\end{table}

 \projectname starts from a pre-existing scene generated from Infinigen Indoors~\citep{infinigen2024indoors}, then animates and procedurally deforms its objects using our \method method. As we analyze in \cref{supp:ablation_extra} we apply SimpleProc~\citep{ma2026simpleprocfullyproceduralsynthetic}-style patterns as materials on the assets. Fig. \ref{fig:texture} shows that \method leaves SimpleProc~\citep{ma2026simpleprocfullyproceduralsynthetic}-style patterns consistent through the deformation process.

\begin{figure*}[!tt]
    \centering
    \begin{subfigure}[b]{0.24\textwidth}
        \centering
        \includegraphics[width=\linewidth]{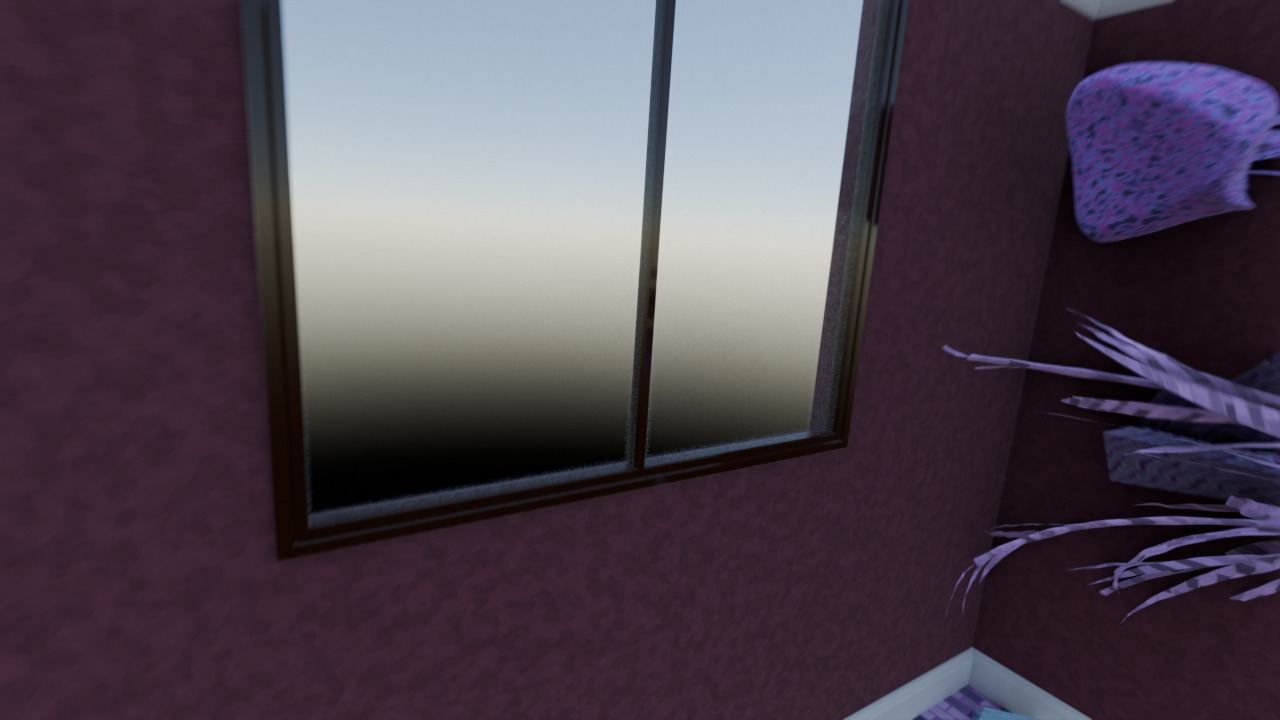}
    \end{subfigure}
    \begin{subfigure}[b]{0.24\textwidth}
        \centering
        \includegraphics[width=\linewidth]{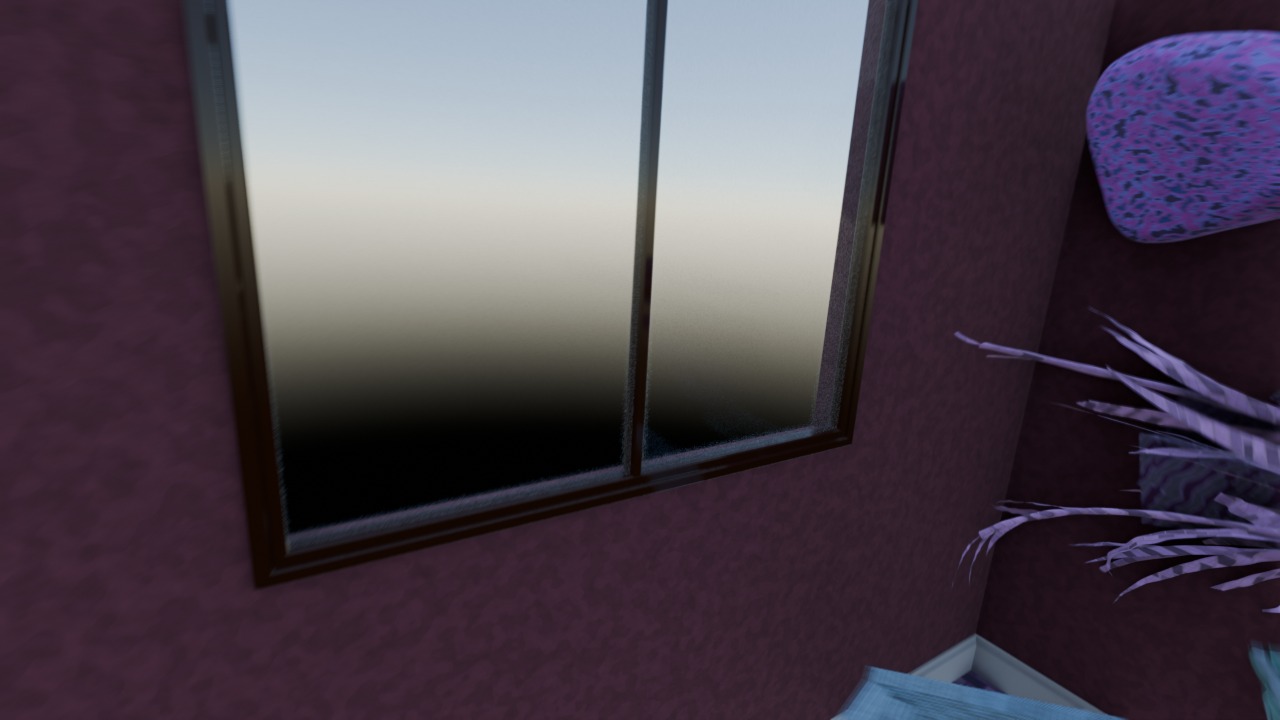}
    \end{subfigure}
    \begin{subfigure}[b]{0.24\textwidth}
        \centering
        \includegraphics[width=\linewidth]{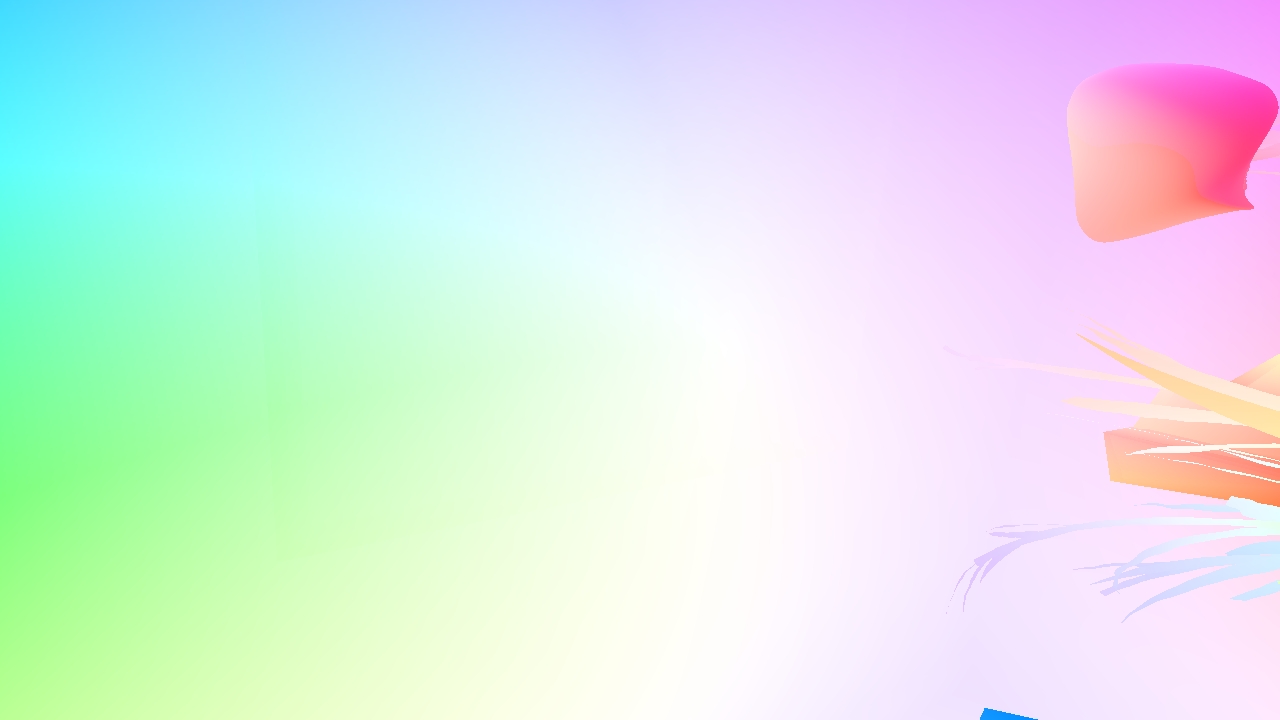}
    \end{subfigure}
    \begin{subfigure}[b]{0.24\textwidth}
        \centering
        \includegraphics[width=\linewidth]{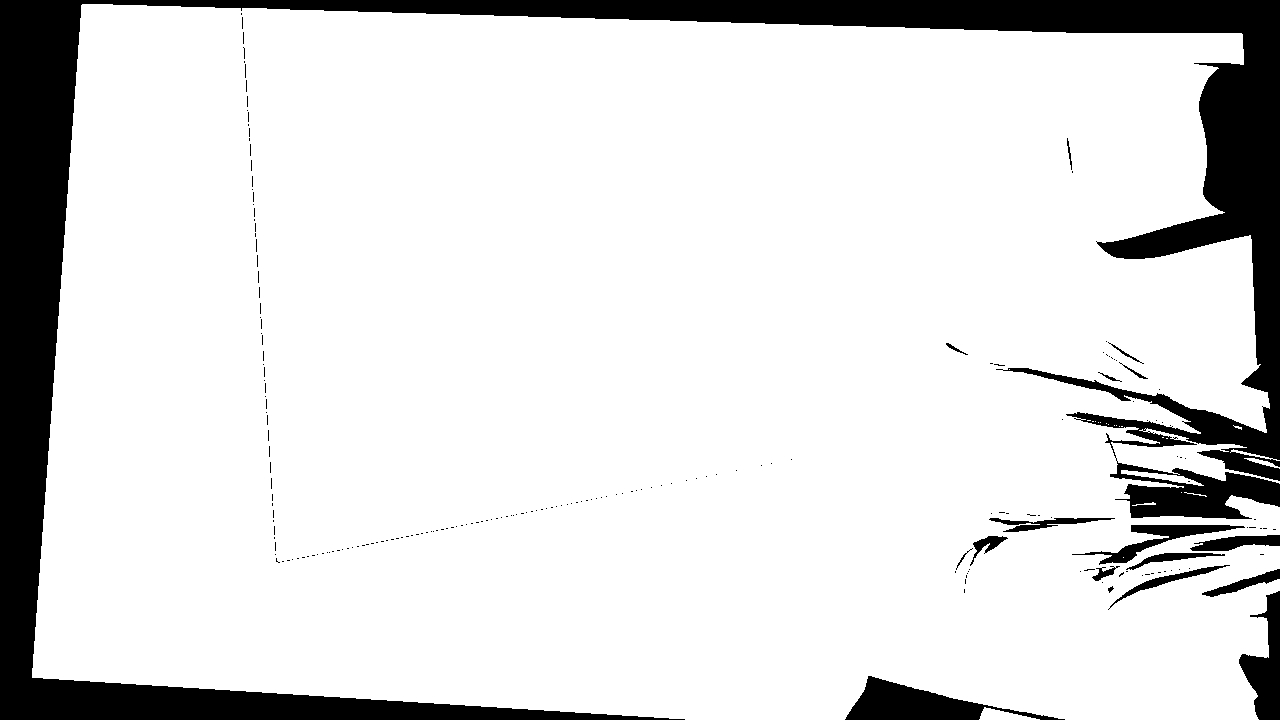}
    \end{subfigure}

    \begin{subfigure}[b]{0.24\textwidth}
        \centering
        \includegraphics[width=\linewidth]{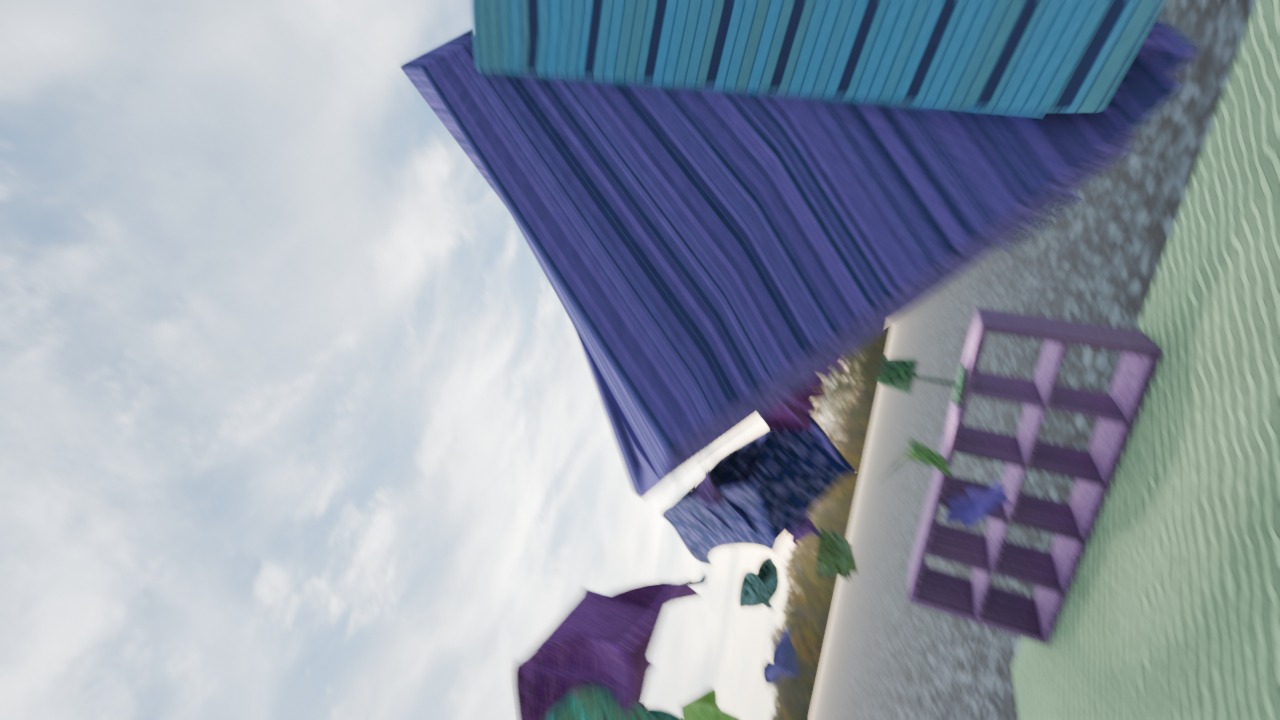}
    \end{subfigure}
    \begin{subfigure}[b]{0.24\textwidth}
        \centering
        \includegraphics[width=\linewidth]{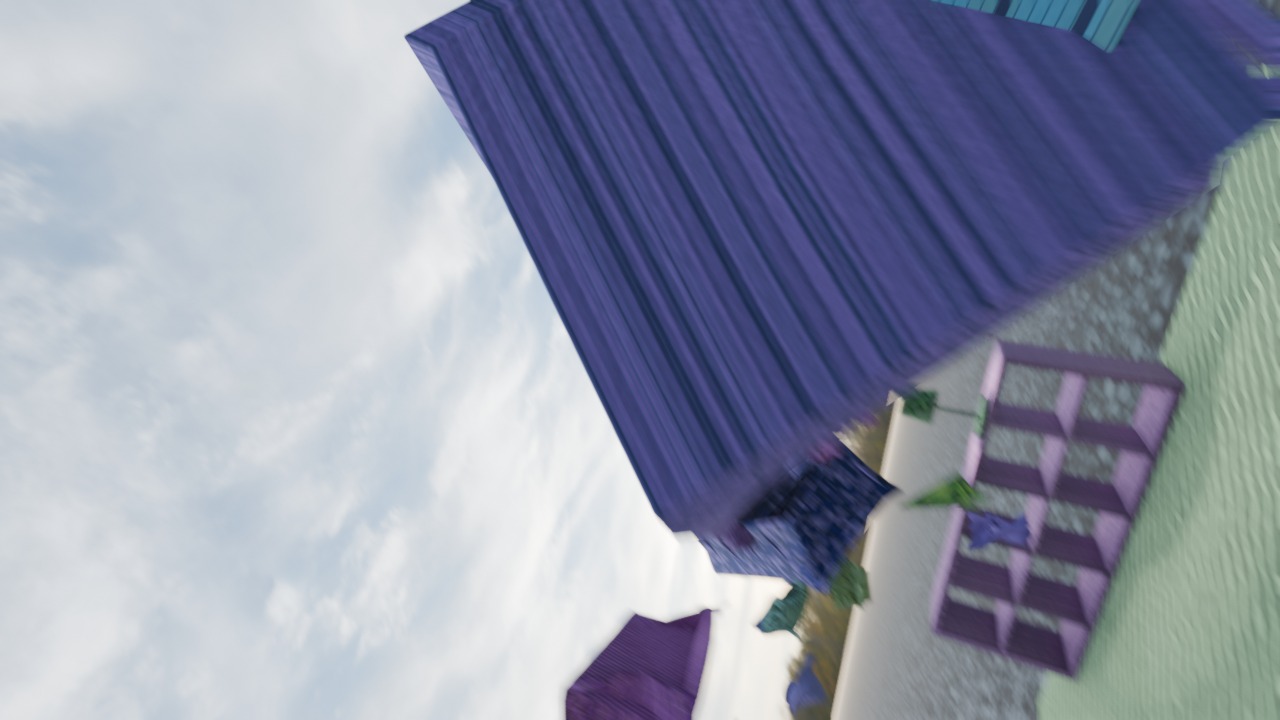}
    \end{subfigure}
    \begin{subfigure}[b]{0.24\textwidth}
        \centering
        \includegraphics[width=\linewidth]{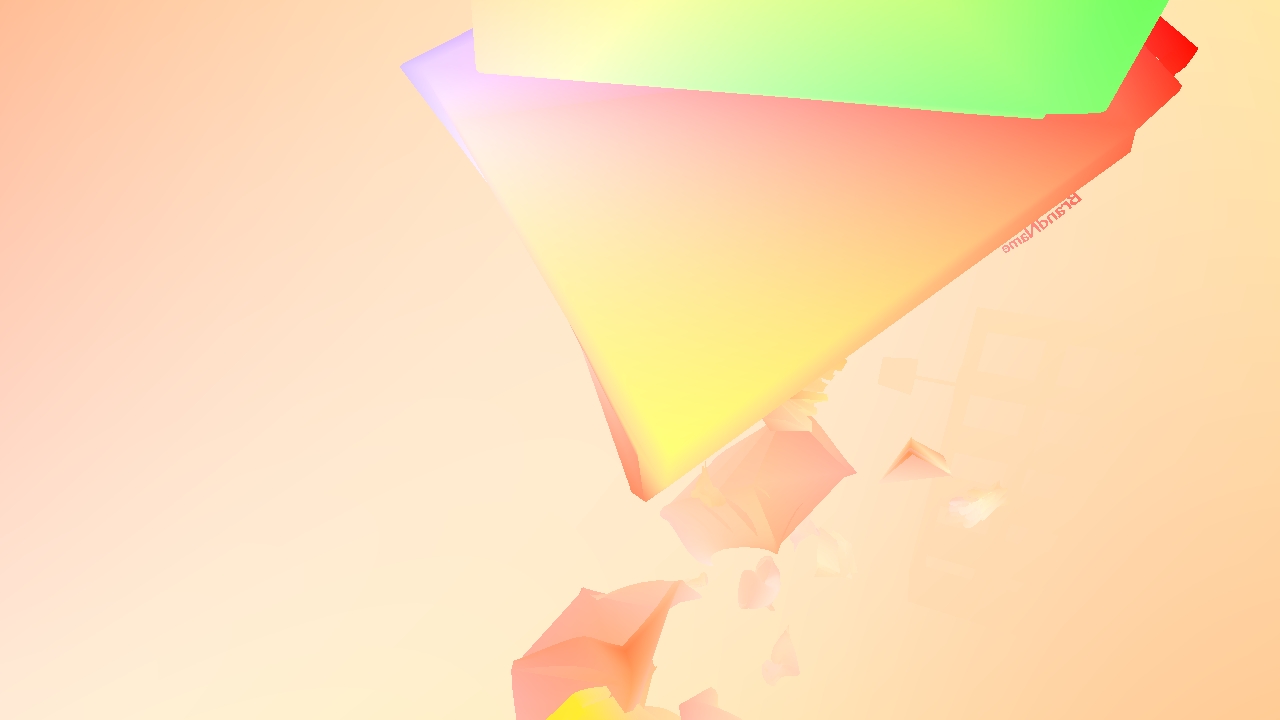}
    \end{subfigure}
    \begin{subfigure}[b]{0.24\textwidth}
        \centering
        \includegraphics[width=\linewidth]{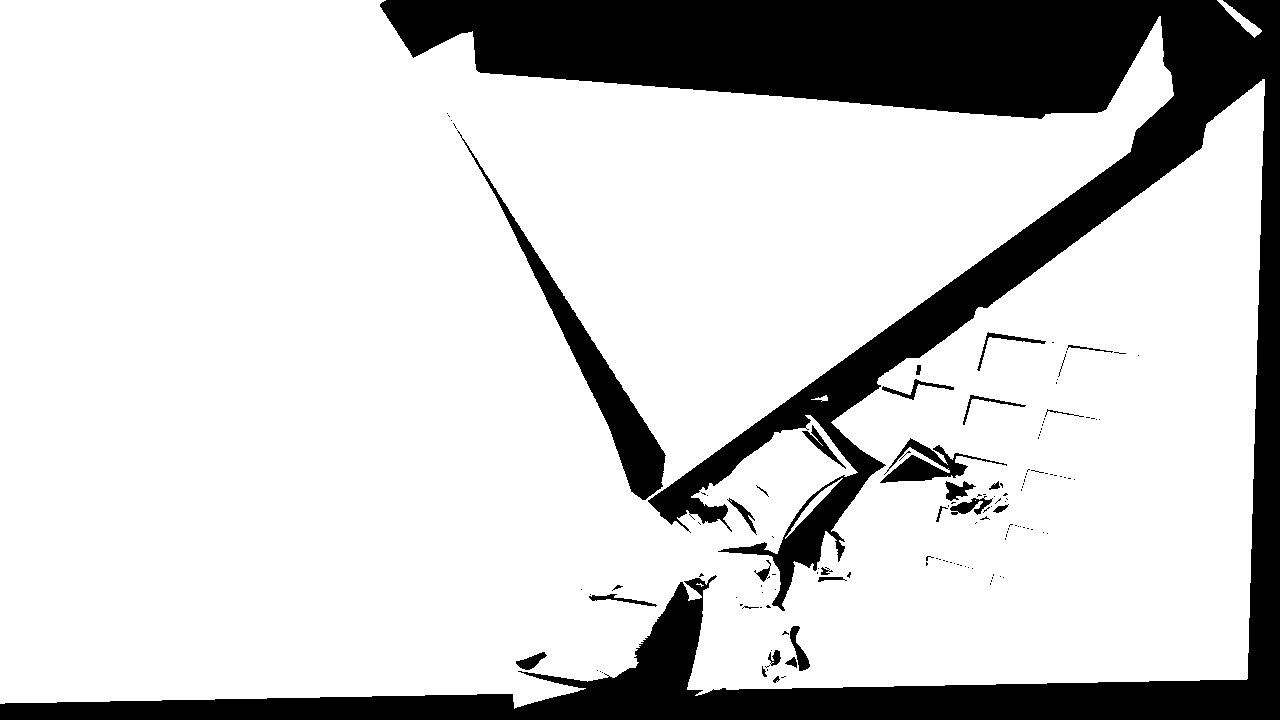}
    \end{subfigure}

    \caption{An illustration of our ground truth. Each row from left to right shows: image at frame $t$, image at frame $t+1$, optical flow for all the pixels, and occlusion masks. Note that the occlusion masks include pixels that disappear from $t$ to $t+1$. Both pixels that move out of the field-of-view as well as pixels that go behind an object are masked. }
    \label{fig:occlusions_}
    \vspace{-1em}
\end{figure*}

\section{Additional Experiments}
\label{supp:additional_experiments}

In the main paper we showed that models when trained on \projectname perform better on both rigid benchmarks like KITTI~\citep{kitti_2015} and non rigid motion benchmarks like Spring Non Rigid~\citep{Mehl2023_Spring}, Sintel~\citep{Butler:ECCV:2012} and DOT~\citep{10684001}.

The DOT dataset is a real-world benchmark for tracking deformable objects. It contains deformations from four main categories: rope, cloth, paper and hands. For each category, the authors provide multiple sequences together with ground truth 2D and 3D correspondences. Specifically, they provide 20 scenes for paper, 30 scenes for cloth, 70 scenes for rope and 90 scenes for hands ~\citep{10684001}.

MPI Sintel Flow Dataset and  Spring dataset are two high resolution synthetic datasets commonly used for optical flow evaluation ~\citep{ Butler:ECCV:2012, Mehl2023_Spring}. For Spring~\citep{Mehl2023_Spring}, in addition to ground truth optical flow, the authors provide a rigidity map, which splits each frame to rigid and non rigid pixels. By converting this rigid map into a boolean mask and applying it to the optical flow ground truth, we obtain a non rigid validation set. 

For our experiments we split randomly the official training scenes of KITTI~\citep{kitti_2015}, Sintel~\citep{Butler:ECCV:2012}, Spring~\citep{Mehl2023_Spring} and DOT~\citep{10684001} on a train, validation, and test set. Specifically the official 200 training scenes KITTI are randomly split into  120 train, 40 val and 40 test and the 23 official training scenes of Sintel are split into 13 train, 5 val and 5 test scenes. For Spring the 37 official training scenes are split into 25 train, 6 val and 6 test. Lastly, the DOT official 120 scenes are split into 69 train scenes, 26 val and 25 test.

 For all the experiments,  the models were trained on 8 NVIDIA RTX 3090 GPUs with a batch size of 32, using the training protocol of TartanAir as in SEA-RAFT~\citep{searaft} and WAFT~\citep{wang2025waft}. For the WAFT and SEA-RAFT experiments we used the released models of Things,  FlyingChairs, TartanAir+C, TartnanAir+C+T when applicalbe. If they were not availble we trained them with the exact configs they had initially. 

We provide some additional results on the DOT dataset~\citep{10684001}. As we mentioned above DOT dataset~\citep{10684001} consists of  30 Cloth, 20 Paper and 70 Rope deformable real-world scenes with different texture. We trained SEA-RAFT~\citep{searaft}   on three datasets seperately: TartanAir~\citep{9341801}   + FlyingChairs~\citep{flyingchairs}  , TartanAir~\citep{9341801}   + FlyingThings3D~\citep{FlyingThings3D} + FlyingChairs~\citep{flyingchairs}  and \projectname. We compare the performance of SEA-RAFT~\citep{searaft} trained on each of these three datasets by evaluating the EPE on DOT~\citep{10684001} train scenes. 

 The results on some randomly-chosen Paper scenes from DOT~\citep{10684001} train, including those reported in the DOT paper~\citep{10684001}, are shown in Table \ref{tab:dt1_p_wins}. In the majority of the scenes, when SEA-RAFT~\citep{searaft}   is trained on \projectname it achieves superior performance. In addition, since the number of deformable Rope scenes is larger than both Cloth and Paper scenes, we show more random results in Tables \ref{tab:dt1_r_wins_1}, \ref{tab:dt1_r_wins_2}, \ref{tab:dt1_r_wins_3}, \ref{tab:dt1_r_wins_4}, including the Rope scenes reported in the DOT paper~\citep{10684001}. In these examples we can see that \projectname gives also  reductions in the EPE. Specifically, compared to TartanAir~\citep{9341801} + FlyingThings3D~\citep{FlyingThings3D} + FlyingChairs~\citep{flyingchairs}, \projectname, despite 50 $\times$ smaller in size,  achieves up to a 11.4\% reduction in EPE depending on the sequence, while compared to TartanAir~\citep{9341801} + FlyingChairs~\citep{flyingchairs} it achieves up to 63.0\% reduction in EPE, with the best performance on R17.

We also show results on some randomly-chosen Cloth scenes from DOT~\citep{10684001}, including those reported in the DOT paper~\citep{10684001}, in Table \ref{tab:dt1_c_combined}. We see that \projectname outperforms both TartanAir~\citep{9341801} + FlyingThings3D~\citep{FlyingThings3D}  and TartanAir~\citep{9341801} + FlyingThings3D~\citep{FlyingThings3D} + FlyingChairs~\citep{flyingchairs} in some of the scenes, while in most scenes the results are tied with TartanAir + T + C. 

Overall, as we showed in the main paper the average performance on the DOT dataset is higher for \projectname than both TartanAir~\citep{9341801} + FlyingChairs~\citep{flyingchairs} and TartanAir~\citep{9341801} + FlyingThings3D~\citep{FlyingThings3D} + FlyingChairs~\citep{flyingchairs} showing that
optical flow models trained on \projectname generalize better to complex real-world deformable scenes.

\begin{table*}[ht]
\centering
\caption{Per-scene EPE ($\downarrow$) on the following Paper scenes from DOT dataset~\citep{10684001}: P02, P04, P05, P06, P07, P08, P10, P11, P12, P13, P14, P16, P17. T and C in the ``Trained'' column denote FlyingThings3D~\citep{FlyingThings3D} and FlyingChairs~\citep{flyingchairs} respectively.}
\label{tab:dt1_p_wins}
\resizebox{\textwidth}{!}{
\begin{tabular}{llcccccccccccccccc}
\hline
Model & Trained & \# Image Pairs &P02 & P04 & P05 & P06 & P07 & P08 & P10 & P11 & P12 & P13 & P14  & P16 & P17 \\
\hline

SEA-RAFT & TartanAir + C & 329140
& 0.66 & 0.63 & 0.56 & 0.62 & 0.55& 0.60 & 0.54&  0.65& 0.70 & 0.82 & 0.69 & 0.61  & 0.58 \\

SEA-RAFT & TartanAir + T + C& 353224
& 0.92 & 0.55 & 0.51 & 0.51 &0.47 &0.51  & 1.20& 1.28 & 0.75 & 1.87 & 1.17 & 2.30  &0.55  \\

SEA-RAFT & \projectname & 7128
& \textbf{0.51} & \textbf{0.48} & \textbf{0.47} & \textbf{0.47} & \textbf{0.44}& \textbf{0.50} & \textbf{0.51}& \textbf{0.53} & \textbf{0.64}  & \textbf{0.72} & \textbf{0.53} &  \textbf{0.52} &\textbf{0.52}  \\

\hline
\end{tabular}
}
\end{table*}

\begin{table*}[ht]
\centering
\caption{Per-scene EPE ($\downarrow$) on the following Rope scenes from DOT dataset~\citep{10684001}: R01, R03, R05, R06, R09, R11, R12, R14. T and C in the ``Trained'' column denote FlyingThings3D~\citep{FlyingThings3D} and FlyingChairs~\citep{flyingchairs} respectively. \textbf{Bold} denotes the best, \underline{underlined} denotes the second best results.}
\label{tab:dt1_r_wins_1}
\resizebox{\textwidth}{!}{
\begin{tabular}{llccccccccc}
\hline
Model & Trained &\# Image Pairs & R01 & R03 & R05 & R06  & R09 & R11 & R12 & R14 \\
\hline

SEA-RAFT & TartanAir + C & 329140 & 0.95& 0.96 & 1.86 & 1.18 & 2.22 & 1.41 & 1.53 & 1.14 \\
SEA-RAFT & TartanAir + T + C & 353224 & \textbf{0.61} & \textbf{0.68} & \textbf{0.88} & \textbf{0.65}  & \textbf{0.83} & \textbf{0.77} & \textbf{0.63} & 0.70 \\
SEA-RAFT & \projectname & 7128 & \underline{0.63} & \underline{0.71} & \underline{0.90} &\underline{0.77}  &\underline{0.99} & \underline{0.79} & \underline{0.69}&  \textbf{0.69}  \\

\hline
\end{tabular}
}
\end{table*}

\begin{table*}[!t]
\centering
\caption{Per-scene EPE ($\downarrow$) on the following Rope scenes from DOT dataset~\citep{10684001}: R15, R16, R17, R18, R19, R23, R24, R25, R26. T and C in the ``Trained'' column denote FlyingThings3D~\citep{FlyingThings3D} and FlyingChairs~\citep{flyingchairs} respectively. \textbf{Bold} denotes the best, \underline{underlined} denotes the second best results.}
\label{tab:dt1_r_wins_2}
\resizebox{\textwidth}{!}{
\begin{tabular}{llcccccccccccc}
\hline
Model & Trained& \# Image Pairs & R15 & R16 & R17 & R18 & R19 & R23 & R24 & R25 & R26 \\
\hline

SEA-RAFT & TartanAir + C & 329140
& 1.10 & 0.89  & 2.35 & 0.58 & 1.37 & 1.07 & 0.79 & 0.75 & 0.90  \\

SEA-RAFT & TartanAir + T + C &353224
& \textbf{0.69} & \textbf{0.68} & \textbf{0.79} & 0.79  & \textbf{0.78} & \textbf{0.62} & 0.61 & 0.68 & 0.71 \\

SEA-RAFT & \projectname & 7128
&  \underline{0.74}& \underline{0.73} & \underline{0.87}& \textbf{0.79} & \underline{0.80} & \underline{0.65} & \textbf{0.59}  & \textbf{0.65}  & \textbf{0.65}  \\

\hline
\end{tabular}
}
\end{table*}

\begin{table*}[!t]
\centering
\caption{Per-scene EPE ($\downarrow$) on the following Rope scenes from DOT dataset~\citep{10684001}: R27, R29, R33, R34, R35, R36, R37, R38, R40. T and C in the ``Trained'' column denote FlyingThings3D~\citep{FlyingThings3D} and FlyingChairs~\citep{flyingchairs} respectively.}
\label{tab:dt1_r_wins_3}
\resizebox{\textwidth}{!}{
\begin{tabular}{llcccccccccc}
\hline
Model & Trained &\# Image Pairs& R27 & R29 & R33 & R34 & R35 & R36 & R37 & R38 & R40  \\
\hline

SEA-RAFT & TartanAir + C & 329140 &  0.84 & 1.03 & 0.88 &0.88 & 1.13 & 1.18 & 0.57  & 0.99 & 1.10  \\
SEA-RAFT & TartanAir + T + C & 353224&  0.65 & 0.72 &0.64  &0.70 & 0.78 & 0.88& \textbf{0.45}  & \textbf{0.60}  & \textbf{0.66}  \\
SEA-RAFT & \projectname & 7128 & \textbf{0.63} & \textbf{0.70} & \textbf{0.61} & \textbf{0.62} & \textbf{0.74} & \textbf{0.80}  & \underline{0.46} & \underline{0.64} & \underline{0.73} \\

\hline
\end{tabular}
}
\end{table*}

\begin{table*}[!t]
\centering
\caption{Per-scene EPE ($\downarrow$) on the following Rope scenes from DOT dataset~\citep{10684001}: R45, R49,  R52, R54, R55, R62, R63, R64, R65. T and C in the ``Trained'' column denote FlyingThings3D~\citep{FlyingThings3D} and FlyingChairs~\citep{flyingchairs} respectively.}
\label{tab:dt1_r_wins_4}
\resizebox{\textwidth}{!}{
\begin{tabular}{llcccccccccc}
\hline
Model & Trained &\# Image Pairs&  R45 & R49  & R52 & R54 & R55 & R62 & R63 & R64 & R65 \\
\hline

SEA-RAFT & TartanAir + C & 329140 &  1.46 & 0.84 & 1.18 & 1.02 & 0.80 & 0.75 & 0.64& 1.09 & 0.88 \\
SEA-RAFT & TartanAir + T + C & 353224 & \textbf{0.69} &  \textbf{0.61} &  \textbf{0.78} & \textbf{0.57} & 0.61 & 0.56 & 0.52& \textbf{0.66} &  0.64\\
SEA-RAFT & \projectname & 7128& \underline{0.81} & \underline{0.62} &  \underline{0.86}&  \underline{0.62}& \textbf{0.59} & \textbf{0.56} & \textbf{0.52}& \underline{ 0.71}& \textbf{0.60}  \\

\hline
\end{tabular}
}
\end{table*}

\begin{table*}[!t]
\centering
\caption{Per-scene EPE ($\downarrow$) on the following Cloth scenes from DOT dataset~\citep{10684001}: C02, C03, C04, C05, C06, C09, C10, C16, C20, C25, C30. T and C in the ``Trained'' column denote FlyingThings3D~\citep{FlyingThings3D} and FlyingChairs~\citep{flyingchairs} respectively. \textbf{Bold} denotes the best, \underline{underlined} denotes the second best results.}
\label{tab:dt1_c_combined}
\resizebox{\textwidth}{!}{
\begin{tabular}{llccccccccccccc}
\hline
Model & Trained &\# Image Pairs&  C02 & C03 & C04 & C05 & C06 & C09 & C10 & C16 & C20 & C25 & C30  \\
\hline
SEA-RAFT & TartanAir + C & 329140
&  0.52&  0.55 & 0.62 & 0.63 &  0.76 & 0.48 & 0.68& 0.51 & 0.50 & 0.53  &  0.51   \\

SEA-RAFT & TartanAir + T + C & 353224
& \textbf{0.49} & 0.66 & 0.65 & 0.67  & 0.67 & 0.47 & \textbf{0.64} & 0.48 &  0.47 & \textbf{0.49}  & 0.48    \\

SEA-RAFT & \projectname & 7128
&  \underline{0.50}&  \textbf{0.54} &  \textbf{0.60} & \textbf{0.63} & \textbf{0.67} & \textbf{0.47} &\underline{0.71} & \textbf{0.48}  &  \textbf{0.47} & \underline{0.50}  &   \textbf{0.48}  \\

\hline
\end{tabular}
}
\end{table*}

\section{Occlusion Masks}
\label{supp:occlusion}
We compute the occlusion masks using the ground truth depth and 3D flow for every pixel generated from the Infinigen-Indoors~\citep{infinigen2024indoors}. For each  pixel $(x,y)$ in frame $t$, we have its depth value $d_t(x,y)$ and its 3D flow from $t$ to $t+1$ 
\begin{equation}
  \hfill
  \text{flow}_{3D} = [u, v, \Delta z]
  \hfill
  \label{eq:flow3d}
\end{equation}
We also have the depth map $d_{t+1}$ for all pixels in frame $t+1$. We project each point from frame $t$ to $t+1$ using \ref{eq:flow3d}: $x_2 = x + u, y_2 = y + v$

If the projected pixel $(x_2, y_2)$ is outside the image, then this pixel is considered invalid, and as a result it is masked.
For the rest, we get the depth value $z(x_2,y_2)$ by interpolating neighboring values using the $d_{t+1}$ .  We then compare $z(x_2,y_2)$ with the estimated depth of the source pixel in $t+1$  
\begin{equation}
    \hfill
    z_{est} = d_t(x,y) + \Delta z
    \hfill
\end{equation}

If  $z(x_2,y_2) \geq z_{est} $  then that pixel is visible in $t+1$ and it is considered valid. On the other hand, if $z(x_2,y_2) < z_{est} $, then another object is in front of that pixel and as a result the pixel is invalid and is marked as occluded.
An illustration of the occlusion masks can be seen in Fig. \ref{fig:occlusions_} where we can see examples from two different scenes. As shown, both pixels that go  outside the field of view and the pixels that get occluded are masked as invalid. Newly visible pixels in frame $t+1$ that do not exist in frame $t$ are not labeled.

\begin{figure*}[!t]
  \centering
  \setlength{\tabcolsep}{1pt}     
  \renewcommand{\arraystretch}{0} 

  \begin{tabular}{cccc}
    \includegraphics[width=0.24\textwidth]{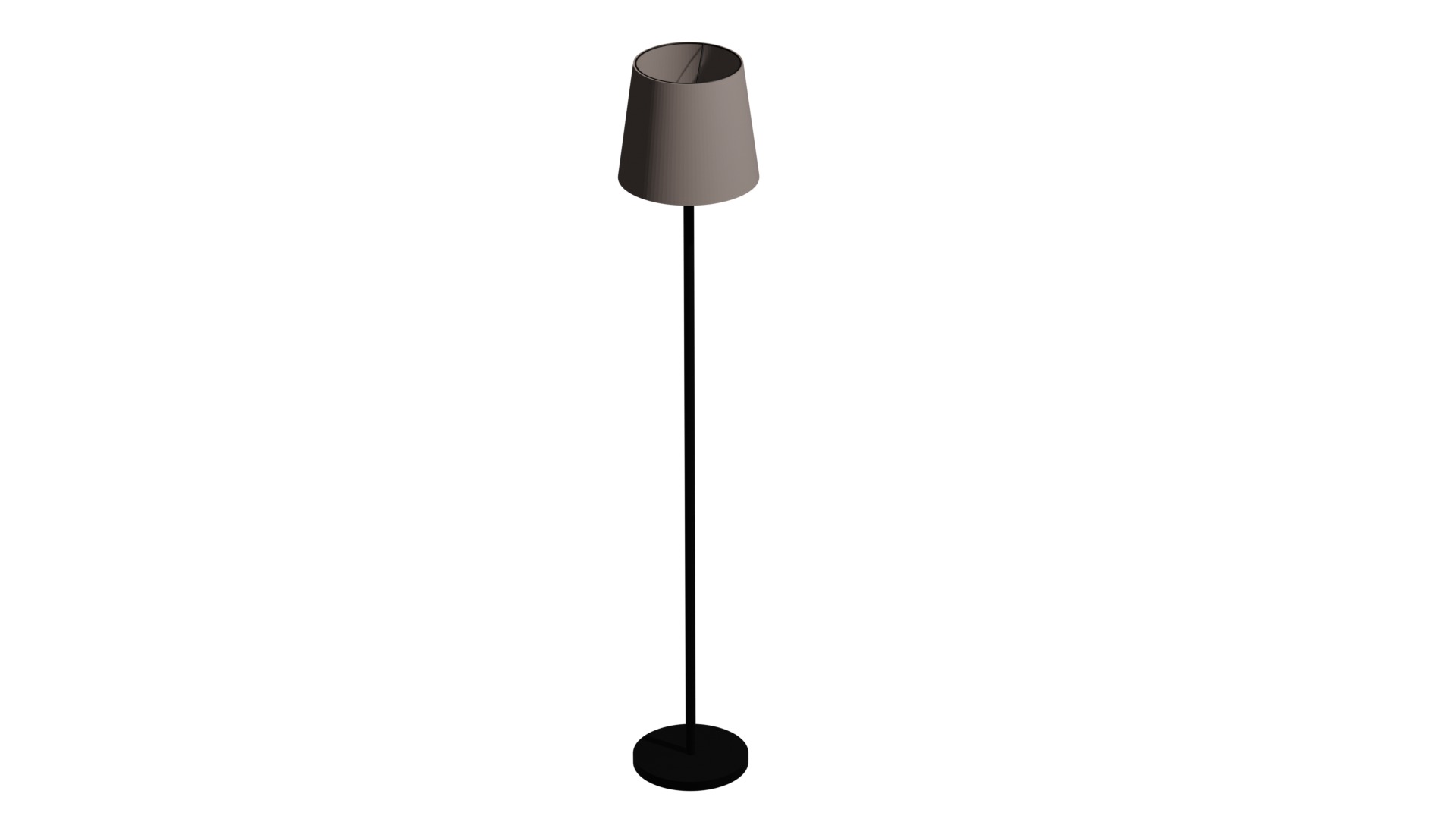} &
    \includegraphics[width=0.24\textwidth]{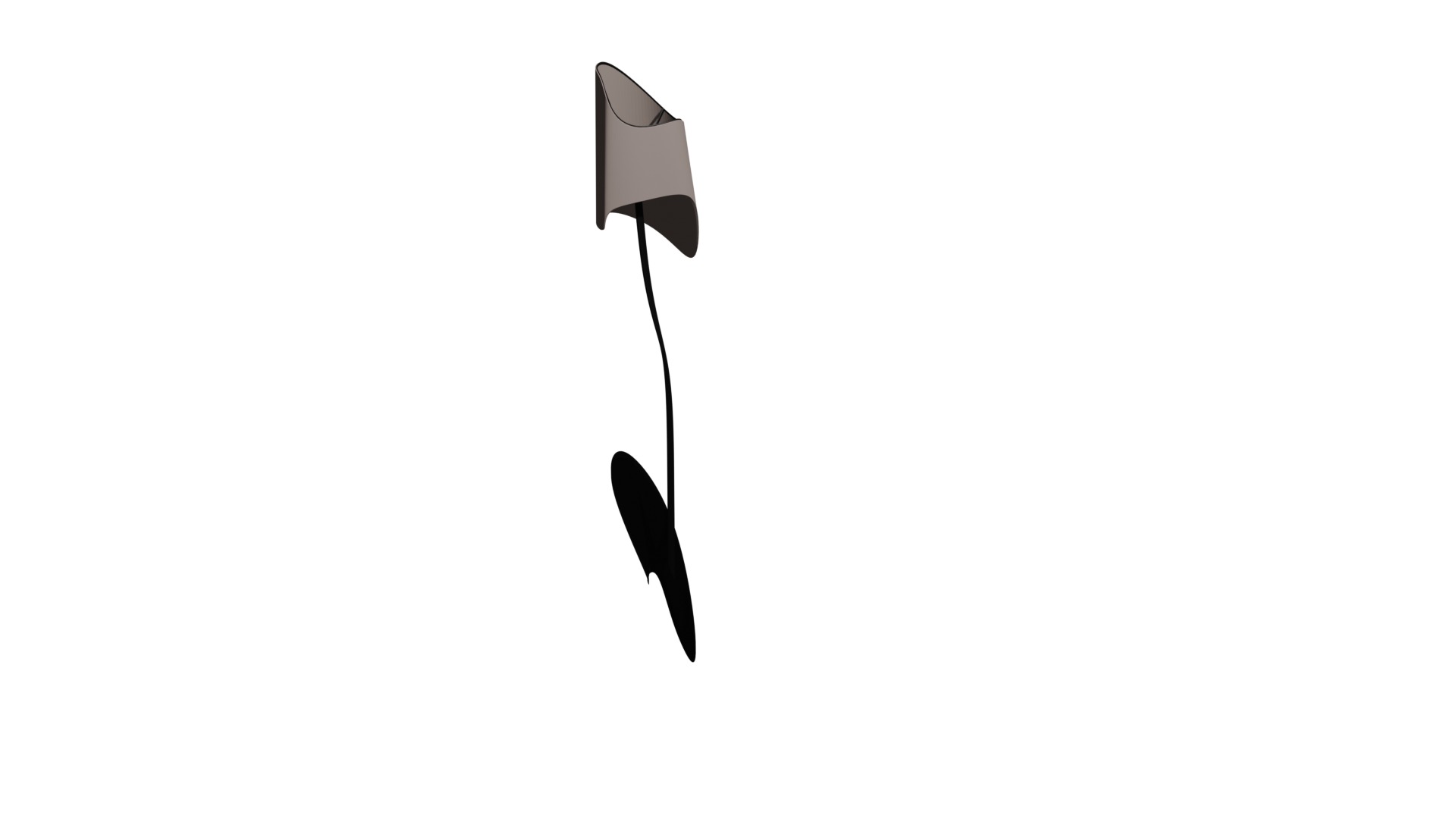} &
    \includegraphics[width=0.24\textwidth]{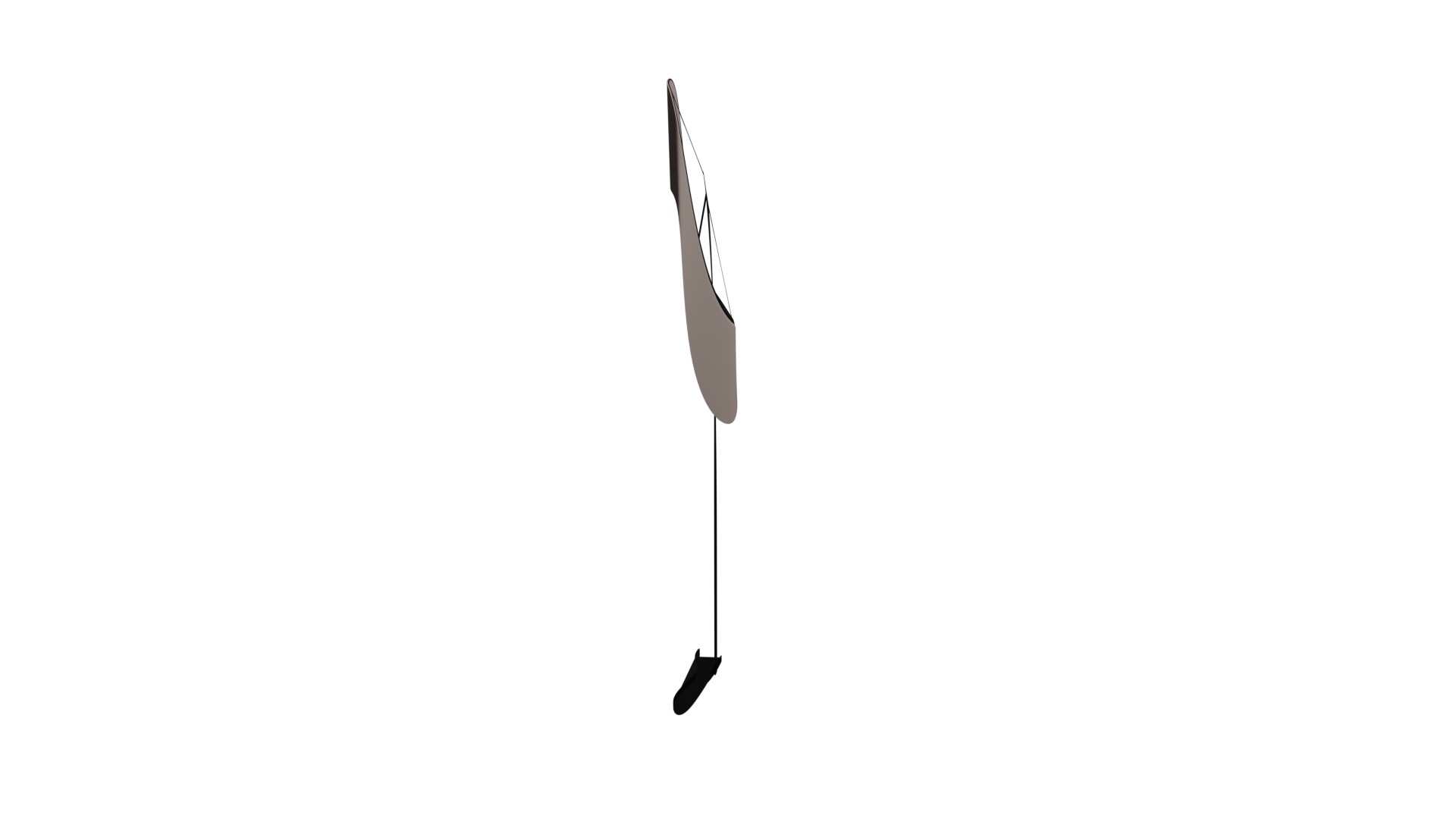} &
    \includegraphics[width=0.24\textwidth]{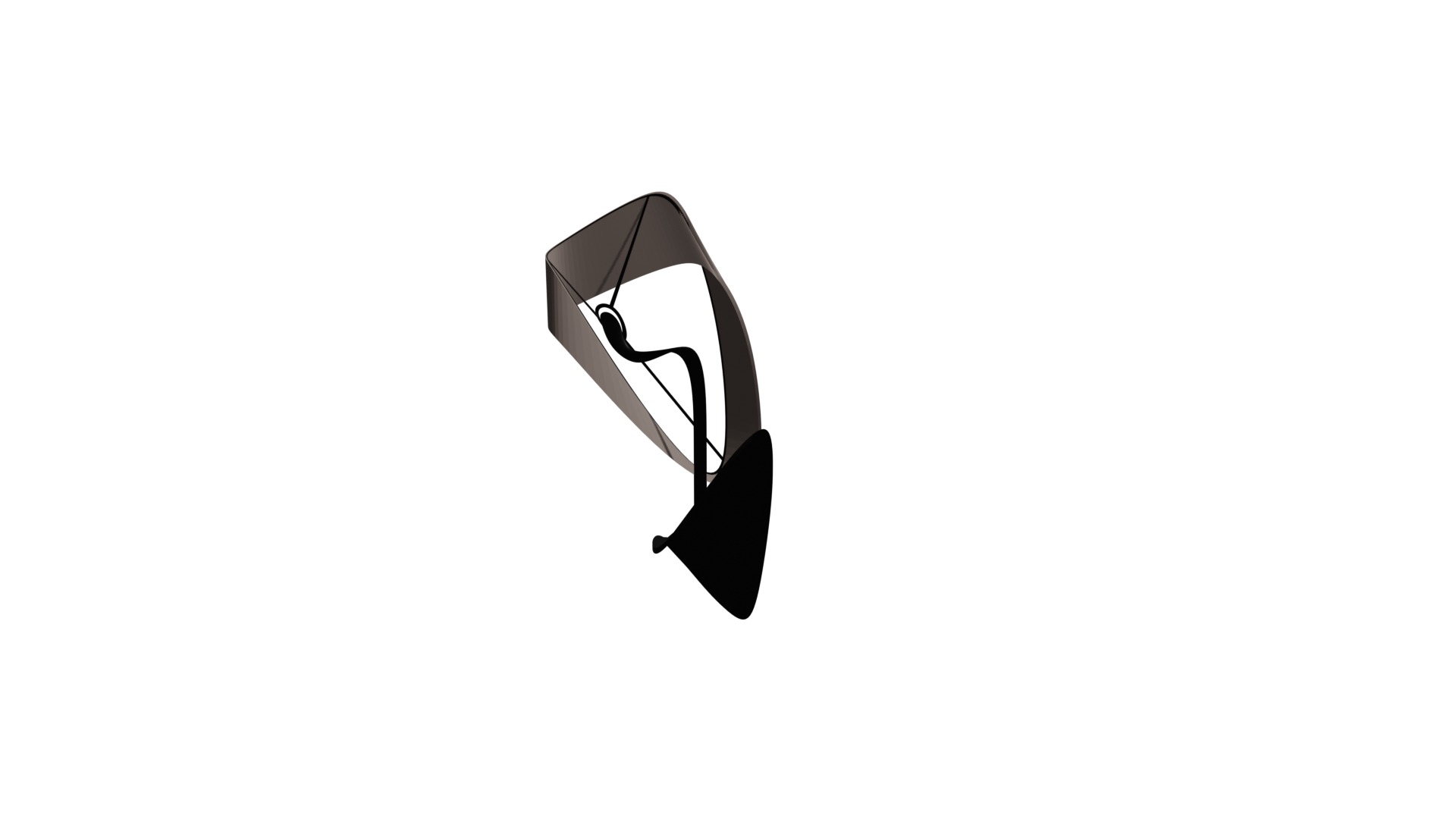} \\
        \includegraphics[width=0.24\textwidth]{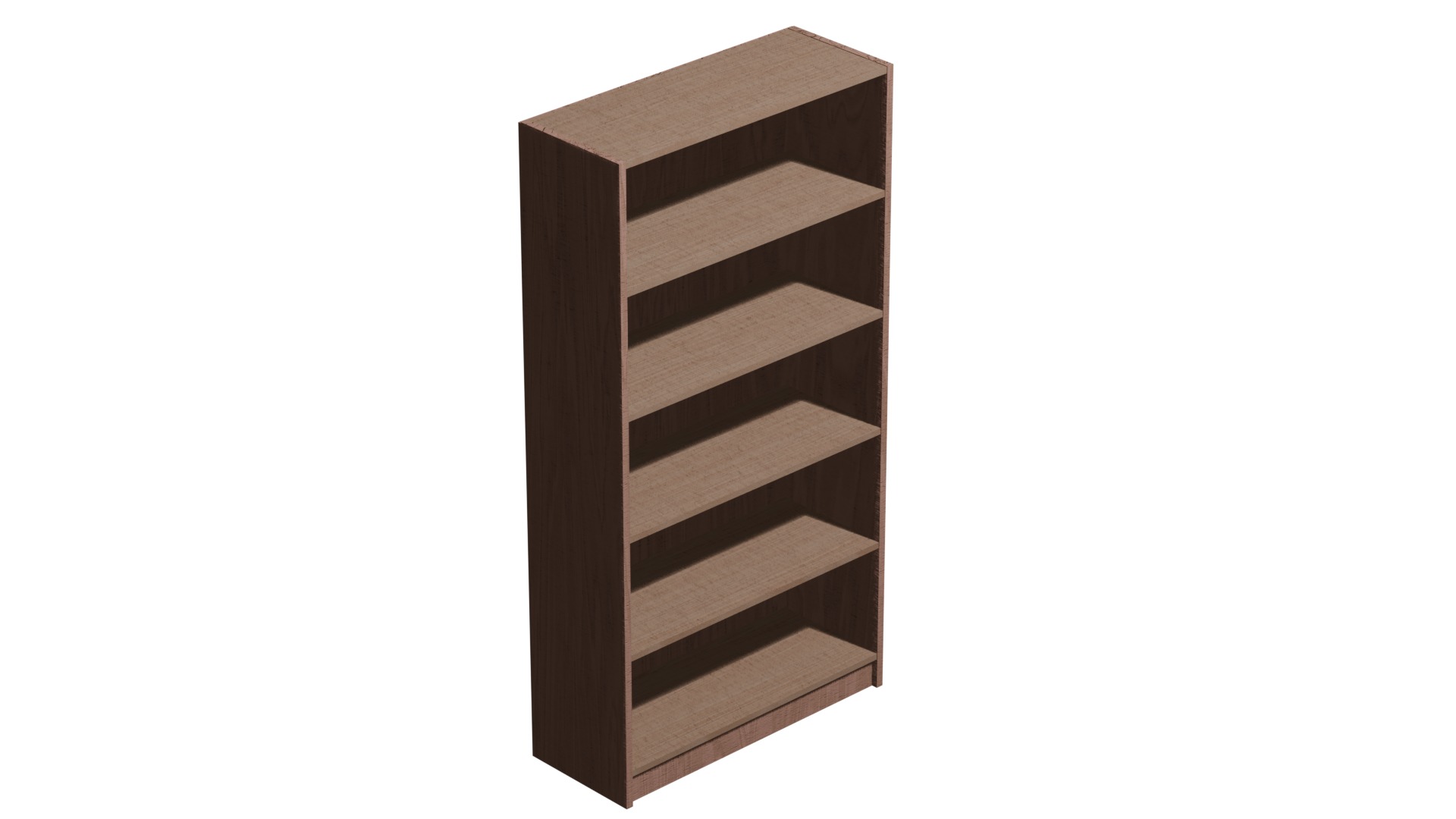} &
    \includegraphics[width=0.24\textwidth]{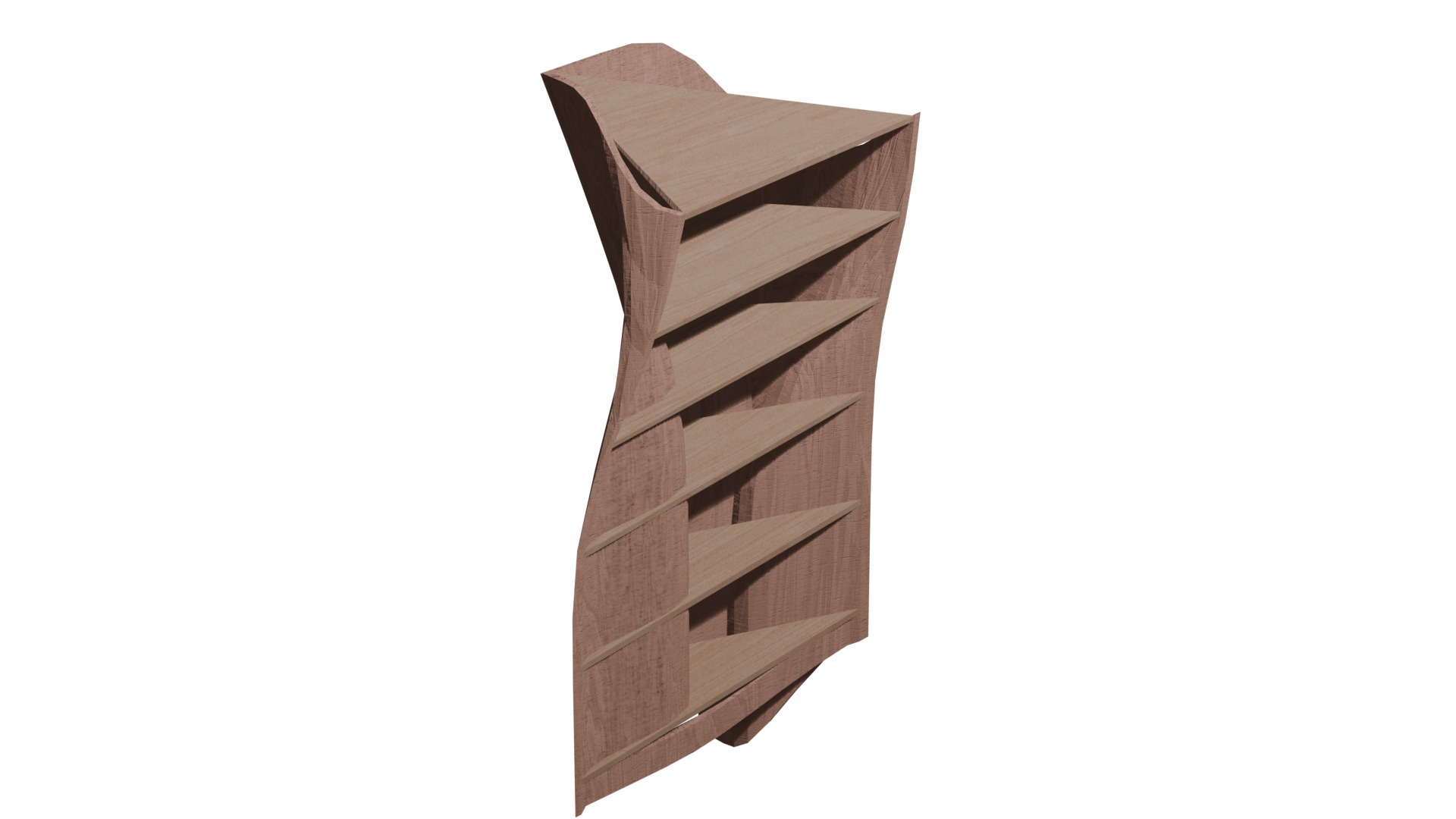} &
    \includegraphics[width=0.24\textwidth]{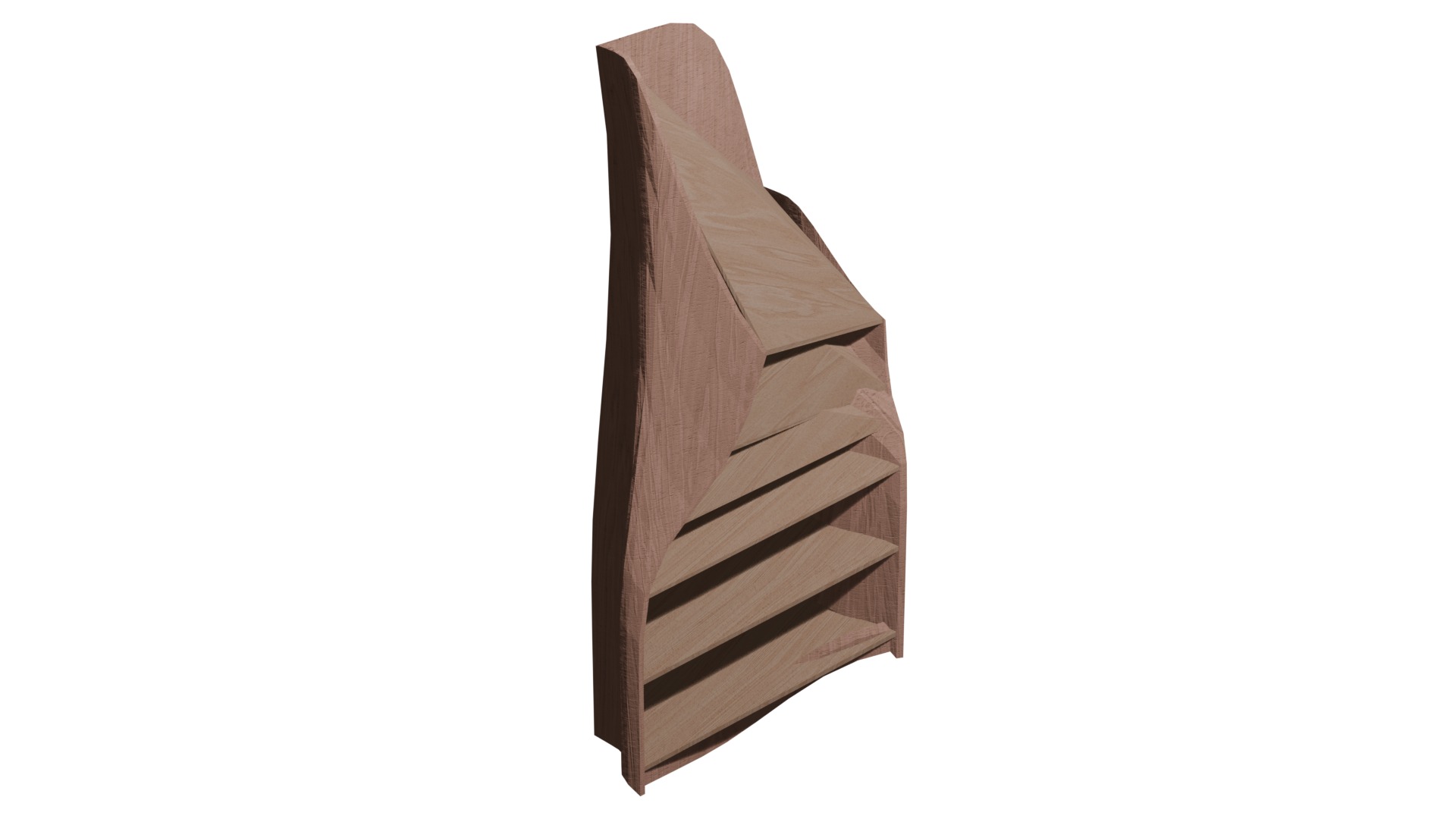} &
    \includegraphics[width=0.24\textwidth]{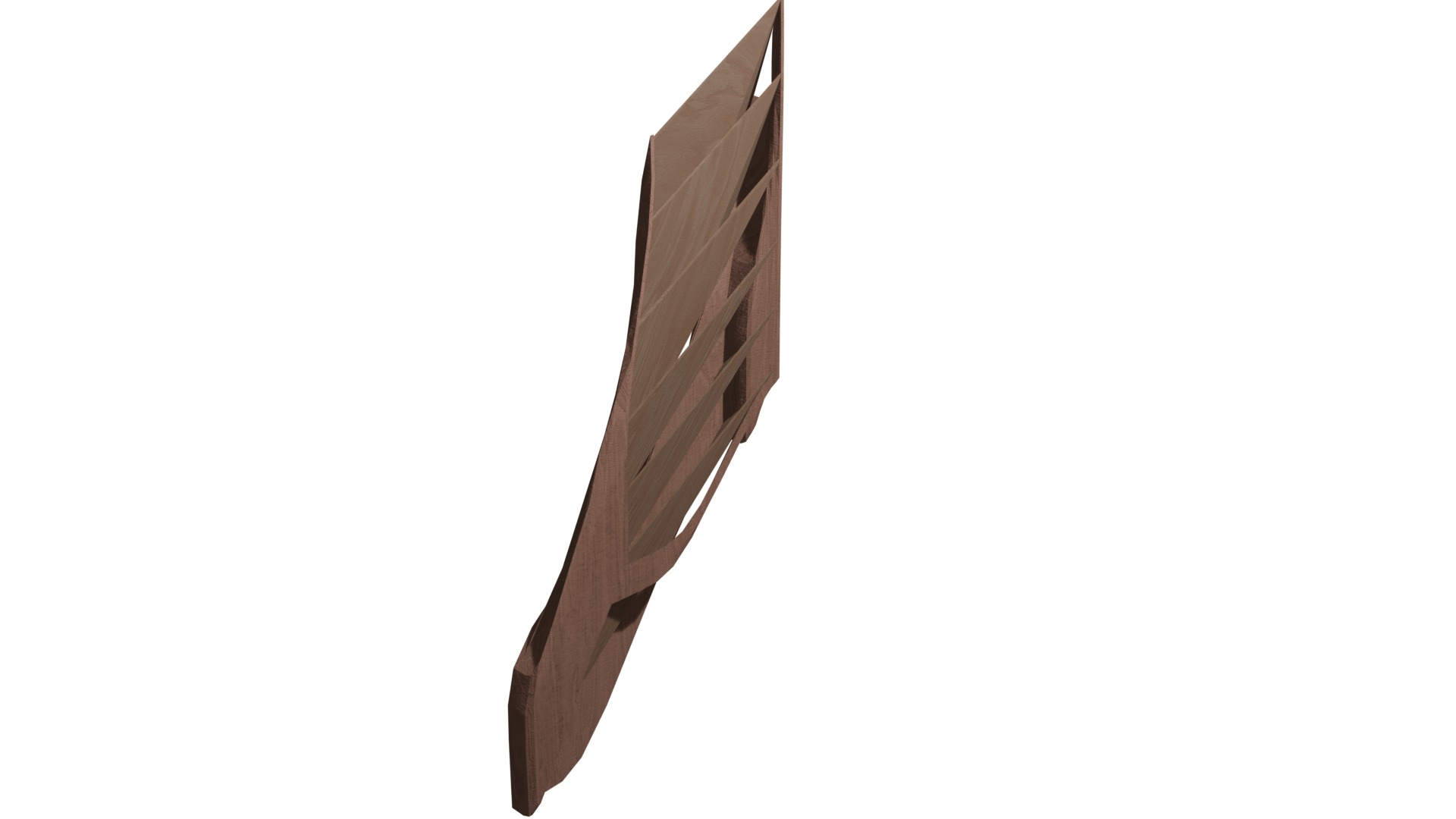} \\

  \end{tabular}

  \caption{Gradual deformation of different objects by \method. Each row: rest pose at $t_0$ $\rightarrow$ deformation at $t_1$ $\rightarrow$ deformation at $t_2$ $\rightarrow$ deformation at $t_3$.}
  \label{fig:gradual_deform_lamp}
\end{figure*}

\section{Additional Information about Ablation Study}
\label{supp:ablation_extra}
In the main paper we performed an ablation study in order to analyze the paramaters of SPD.  Apart from that ablation for the SPD parameters, we conduct an additional  one, in order to analyze the design choices of \projectname. We generate 2376 pairs and we ablate the significance of motion blur, texture on the objects and camera motion. Each version of the same scenes is trained on SEA-RAFT and evaluated on Spring Non Rigid (val) set. Initially the generated scenes have no motion blur at all. As we can see from Table \ref{tab:ablation_2}, when we render scenes with motion blur the EPE drops with the best perfromance happening when shutter is equal to $0.3$ . Keeping shutter value at 0.3, we then double the speed of the camera. As we can see the result is slightly worse but still close to the initial one. However, the optical flow datasets in general have different camera motion speeds. In order to cover both slow and fast camera motion cases we generalize our formula and instead of a uniform distribution we use logUniform. Also not all the datasets include scenes with motion blur. In order to cover also here all the cases,  half of our scenes are rendered with no motion blur at all and the rest with a shutter value in the range $(0,0.3]$. We chose $0.3$ since when we increased it to $0.5$ the results became worse. 

 We also check the importance of texture. We ablate two different types of textures. In the first case, we apply on the walls, floor, ceiling and objects texture from SimpleProc~\citep{ma2026simpleprocfullyproceduralsynthetic} and in the second case from the Describable Textures Dataset (DTD)~\citep{dtd}. As we can see when we apply texture the EPE significantly drops. In Spring non rigid val the performance of DTD and SimpleProc~\citep{ma2026simpleprocfullyproceduralsynthetic}-style pattern is similar, but in Spring rigid val from Table \ref{tab:ablation_3}, DTD is a clear winner. Ideally we would like to have procedural texture in the assets so we pick SimpleProc-style patterns. We add a few modifications though in order to make it perform better than DTD. Initially we tried SimpleProc~\citep{ma2026simpleprocfullyproceduralsynthetic}-style pattern without its own bump shader and changed only the base color in order to make it comparable with DTD. After adding its own bump shader, EPE dropped from 3.00 to 2.95. SimpleProc~\citep{ma2026simpleprocfullyproceduralsynthetic} generates in 25\% of the cases a pattern of a plain color. In v2 we reduced this number to 7.5\% in order to have more variety in the patterns and we added shades with different brightness and fine detail. This reduced further the EPE from 2.95 to 2.91 in Spring non rigid val and from 0.64 to 0.56 in Spring rigid val. As a result, in the generated scenes we apply as material to the assets the SimpleProc~\citep{ma2026simpleprocfullyproceduralsynthetic}-style pattern v2 + bump.

Lastly, we tried to check if removing the walls helps further the performance in Spring val, since Spring has mostly outdoor  scenes. We first removed the ceiling and 1 random wall and then all the walls along with the ceiling. In the second case, we added a flat surface in the same height as the room floor but in the outdoor area. In this surface, we added Infinigen~\cite{infinigen2023infinite} procedural terrain material in order to cover outdoor scenes. When we open the ceilings and the walls in the background, we have added a sky from Poly Haven HDRI~\cite{polyhaven}. We see that this helps Spring val rigid since EPE goes from 0.56 to 0.45 and 0.44,  while the performance in Spring non rigid stays almost the same around 2.91. In order to cover different cases, 1/3 of our scenes are generated without any opening (\emph{closed} scenes) , 1/3 has open ceiling and one open wall (\emph{sky\_onewall} scenes), while the rest 1/3 has both ceiling and all the walls open (\emph{sky\_allwalls} scenes) .

\begin{table*}[!t]
    \centering
    \caption{Ablation study on \projectname evaluating on Spring Non Rigid (val)~\citep{Mehl2023_Spring} different  techniques. All rows use the SEA-RAFT~\citep{searaft} model.}
       \resizebox{\textwidth}{!}{
        \begin{tabular}{ c c cccc}
        \toprule
        Blur & Texture & Camera Motion & Openings & Outside & EPE $\downarrow$ \\
        \midrule
         \xmark  & Original Infinigen Materials & U(1,2) & - &- & 4.04  \\
         Shutter 0.15  & Original Infinigen Materials & U(1,2) & - &- &3.66  \\
         Shutter 0.3  & Original Infinigen Materials & U(1,2) & - &- & 3.54  \\
         Shutter 0.5  & Original Infinigen Materials & U(1,2) & - &- & 3.73  \\
         Shutter 0.3  & Original Infinigen Materials & U(2,4) & - &- & 3.57  \\
         Clamp( N(0, 0.2), 0, 0.30)  & DTD~\citep{dtd} & logU(1,4) & - &- & 3.10  \\
         Clamp( N(0, 0.2), 0, 0.30) & DTD~\citep{dtd} & logU(1,6) & - &- & 3.01 \\

         Clamp( N(0, 0.2), 0, 0.30) & DTD~\citep{dtd} & logU(1,6) & ceiling + 1 wall & sky  &2.98 \\
         Clamp( N(0, 0.2), 0, 0.30) & DTD~\citep{dtd} & logU(1,6) &ceiling + all walls & sky + ground &3.02 \\
        Clamp( N(0, 0.2), 0, 0.30)  & SimpleProc~\citep{ma2026simpleprocfullyproceduralsynthetic}-style pattern & logU(1,6) & - &- & 3.00  \\

        Clamp( N(0, 0.2), 0, 0.30)  & SimpleProc~\citep{ma2026simpleprocfullyproceduralsynthetic}-style pattern+bump & logU(1,6) & - &- & 2.95  \\
        Clamp( N(0, 0.2), 0, 0.30)  & SimpleProc~\citep{ma2026simpleprocfullyproceduralsynthetic}-style pattern v2 + bump (ours) & logU(1,6) & - &- & 2.91  \\
        Clamp( N(0, 0.2), 0, 0.30)  & SimpleProc~\citep{ma2026simpleprocfullyproceduralsynthetic}-style pattern v2 + bump(ours) & logU(1,6) & ceiling + 1 wall & sky  & 2.91  \\ Clamp( N(0, 0.2), 0, 0.30)  & SimpleProc~\citep{ma2026simpleprocfullyproceduralsynthetic}-style pattern v2 + bump (ours) & logU(1,6) & ceiling + all walls & sky + ground  & 2.94  \\
         
        \bottomrule
        \end{tabular}
        }
        \label{tab:ablation_2}
        \end{table*}

\begin{table*}[!t]
    \centering
    \caption{Ablation study on \projectname evaluating on Spring Rigid (val)~\citep{Mehl2023_Spring} different  techniques. All rows use the SEA-RAFT~\citep{searaft} model.}
    \resizebox{\textwidth}{!}{
        \begin{tabular}{ c c cccc}
        \toprule
        Blur & Texture & Camera Motion &Openings & Outside & EPE $\downarrow$ \\
        \midrule
         Clamp( N(0, 0.2), 0, 0.30) & DTD~\citep{dtd} & logU(1,6) & - &- &0.60 \\

        Clamp( N(0, 0.2), 0, 0.30) & 
        SimpleProc~\citep{ma2026simpleprocfullyproceduralsynthetic}-style pattern & logU(1,6) & - &- &0.76 \\
        Clamp( N(0, 0.2), 0, 0.30) & SimpleProc~\citep{ma2026simpleprocfullyproceduralsynthetic}-style pattern + bump & logU(1,6) & - &- &0.64 \\

        Clamp( N(0, 0.2), 0, 0.30) & SimpleProc~\citep{ma2026simpleprocfullyproceduralsynthetic}-style pattern v2 + bump (ours) & logU(1,6) & - &- &0.56 \\

         Clamp( N(0, 0.2), 0, 0.30) & DTD~\citep{dtd} & logU(1,6) & ceiling + 1 wall & sky & 0.45 \\
         Clamp( N(0, 0.2), 0, 0.30) & DTD~\citep{dtd} & logU(1,6) &ceiling + all walls & sky + ground & 0.46 \\
        Clamp( N(0, 0.2), 0, 0.30)  & SimpleProc~\citep{ma2026simpleprocfullyproceduralsynthetic}-style pattern v2 + bump (ours) & logU(1,6) & ceiling + 1 wall & sky  & 0.45  \\
         Clamp( N(0, 0.2), 0, 0.30)  & SimpleProc~\citep{ma2026simpleprocfullyproceduralsynthetic} -style pattern v2+ bump (ours) & logU(1,6) & ceiling + all walls & sky + ground  & 0.44  \\
                 
        \bottomrule
        \end{tabular}
        }
        \label{tab:ablation_3}
        \end{table*}

\section{SPD vs Physically Plausible Simulation}
\label{supp:spd_physically_plausible}

We also compare our SPD directly against a physically plausible simulation. We generate a set of individual assets and we generate two datasets of $6K$ frames each, one with SPD and one with soft-body simulation in Blender~\citep{blender}. We train SEA-RAFT on these datasets and evaluate on Spring Non-Rigid (val). Tab. \ref{tab:soft_nurbs} shows that using SPD is better compared to soft-body simulation.

\begin{table}[H]
\centering

{
\caption{Comparison of Soft Body Simulation and SPD when applied to individually generated assets.}
\label{tab:soft_nurbs}
\begin{tabular}{@{}cccccc@{}}
\hline
Model & Trained & \multicolumn{4}{c}{Spring Non-Rigid (val)} \\
\cline{3-6}
& & EPE $\downarrow$ & 1 px  & 3 px & 5 px \\
\hline
SEA-RAFT & Soft Body & 4.62 & 47.80 & 24.56 & 17.03 \\
SEA-RAFT & \textbf{SPD} & \textbf{3.73} & \textbf{36.56} & \textbf{16.55} & \textbf{11.49}\\
\hline
\end{tabular}
}
\end{table}

\section{Additional Images}

Another example of a gradual deformation on different objects is shown in Fig. \ref{fig:gradual_deform_lamp}.

\begin{figure*}[!t]
  \centering
  \resizebox{0.8\textwidth}{!}{
  \includegraphics[width=\textwidth]{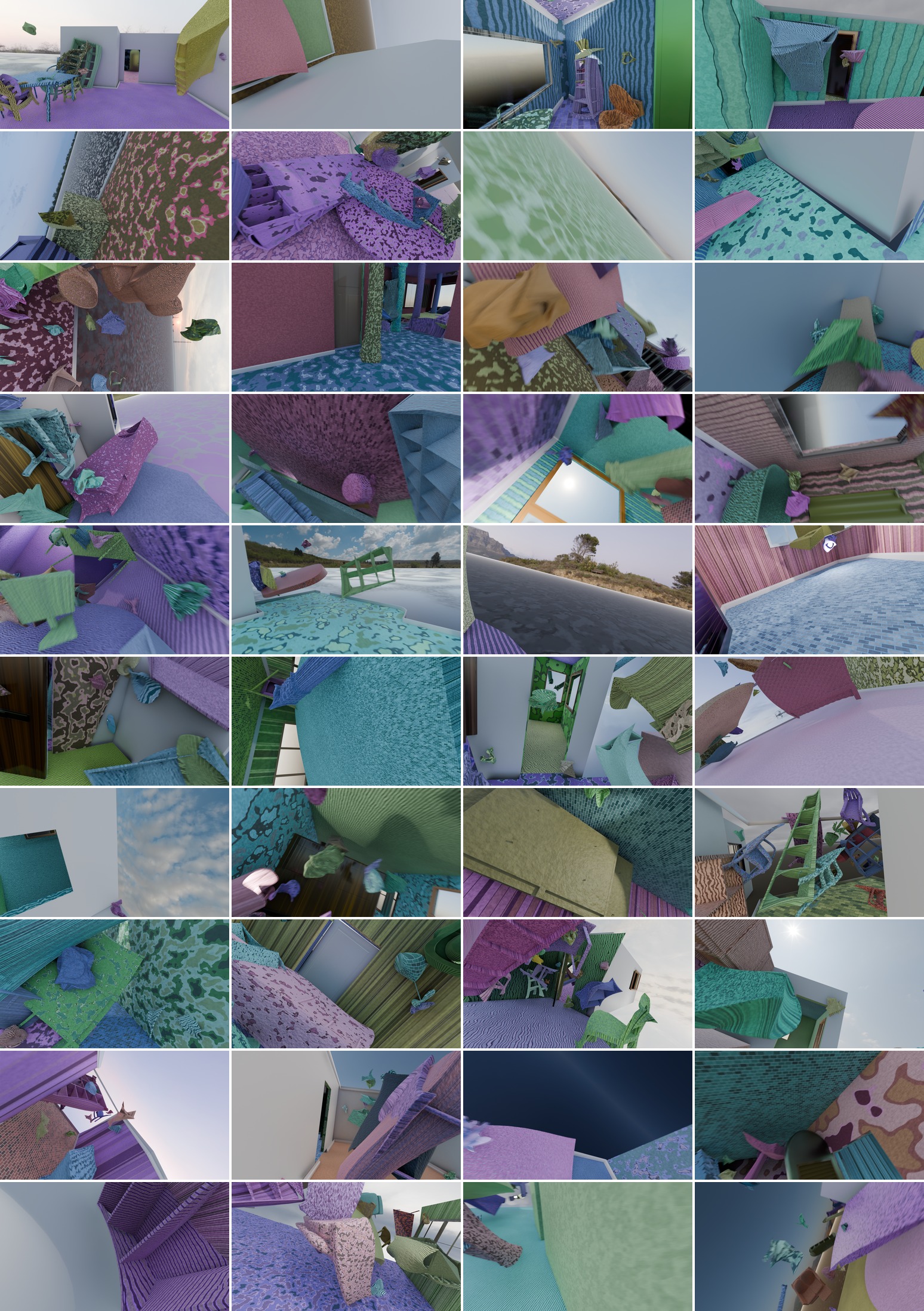}
  }
  \caption{Random images from  \projectname}
  \label{fig:additional_random_sample_images}
  
\end{figure*}

Some other random images from \projectname are depicted in Fig. \ref{fig:additional_random_sample_images}.

\section{Limitations}
Our dataset is currently limited to indoor scenes; however, our data generation method works with any collection of meshes, which means that one could generate outdoor scenes using our pipeline as well. Another limitation is that \method deformations are not guaranteed to be physically plausible as discussed in \cref{sec:physically_plausible}. This is not an issue for optical flow, but could be an issue for other tasks.

\end{document}